\documentclass[11pt]{spar}

\usepackage{etoc}
\usepackage{tabularx}
\usepackage{array}
\usepackage{xurl}
\usepackage{enumitem}
\usepackage{pifont}

\newcommand{\modelname}{SPAR}
\newcommand{\modelnine}{SPAR-9B}

\renewcommand{\floatpagefraction}{0.86}

\title{Scaling Native Robot Use in Foundation Models\\from Pre-Training to Real-Time Deployment}

\author[1,*,\dagger]{Manyuan Zhang}
\author[1]{Pingrui Zhang}
\author[1]{Jinjia Lin}
\author[1]{Guanglu Wan}
\author[1]{Jie Hu}

\affiliation[1]{Meituan}
\contribution[*]{Core contributor}

\fancypagestyle{firststyle}{%
    \fancyhf{}
    \fancyfoot[L]{\footnotesize\rule{0.36\textwidth}{0.4pt}\\[2pt]$^\dagger$Correspondence to: \email{zhangmanyuan97@gmail.com}.}

}

\abstract{Frontier models such as GPT-6 Astra have recently shown that vision-language models (VLMs) can use robots natively as \emph{robot-use agents} (RUAs): much like computer-use agents (CUAs), the model observes camera images and robot state and directly outputs end-effector pose targets in its native token space, without external tool harnesses or continuous action heads. However, existing open-weight RUAs apply reinforcement learning directly to base VLMs without embodied pre-training or multi-task supervised fine-tuning (SFT), limiting cross-task generalization while requiring slow, multi-second chain-of-thought (CoT) reasoning at every step. How to train native robot use across the full foundation-model lifecycle—without degrading general multimodal capabilities—remains an open question.

We present \textbf{\modelname{}} (\emph{Scaling Pre-training for native Agentic Robot-use}), a full-pipeline training paradigm and real-time inference system that scales native robot use across Continual Pre-Training (CPT), Multi-Task Multimodal Co-SFT, Multi-Turn Agentic RL, and Sub-100\,ms Edge Deployment. Our closed-loop physical data engine converts $\sim$500K real-robot trajectories across 7 hardware platforms ($\sim$16B unique robot tokens) and 7 simulation suites into replay-verified multi-turn action dialogues. Starting from Qwen3.5-9B, we train \modelname{} through two-stage embodied CPT over $\sim$45B joint robot--VLM tokens, 278K-context multi-source and VLM Co-SFT, and KL-regularized multi-turn RL with Frontier-Discounted Policy Optimization (FDPO). Across benchmarks, \modelnine{} reaches 99.55\% on LIBERO, 89.71\% on LIBERO-Plus, 80.25\% on OOD LIBERO-Pro (+27.0\,pp over $\pi_{0.5}$), and 12.27\% overall across 24/54 tasks on full dual-arm RoboDojo—nearly $3\times$ the overall score and over $3\times$ the active task coverage of $3\times$ larger RL-only RUAs (e.g., PEAR-27B)—while \emph{improving} 16-benchmark VLM accuracy by +5.09\,pp over the base model. Crucially, full-lifecycle training internalizes 3D spatial control from ``System~2'' reasoning into ``System~1'' weights: disabling thinking entirely (\texttt{0 CoT tokens}) edges out Think mode on LIBERO (99.55\% vs.\ 99.15\%) and LIBERO-Pro (80.25\% vs.\ 78.11\%), avoiding the severe degradation that RL-only RUAs suffer under reduced reasoning effort. Paired with our hybrid persistent-megakernel engine on a single consumer RTX~5090D GPU, \modelnine{} executes closed-loop control in 92.0\,ms per step ($>10$\,Hz, $12.3\times$ speedup), enabling real-time deployment in simulation and on physical dual-arm robots.
}

\colorlet{TemplateLinkColor}{sparaccent}
\checkdata[\raisebox{-1.8pt}{\includegraphics[height=10pt]{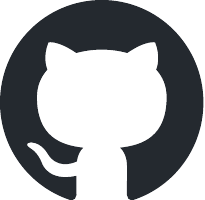}}\hspace{0.35em}Code]{\textcolor{TemplateLinkColor}{\url{https://github.com/manyuan97/spar}}}
\checkdata[\raisebox{-1.8pt}{\includegraphics[height=10pt]{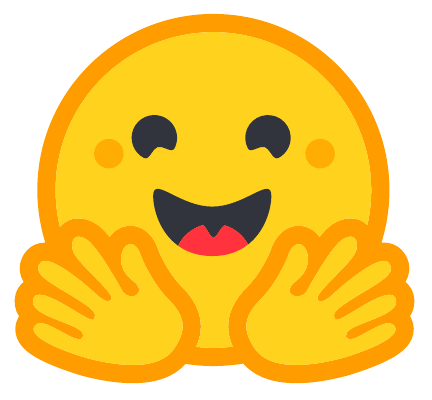}}\hspace{0.35em}Models]{\textcolor{TemplateLinkColor}{\url{https://huggingface.co/collections/manyuan97/spar}}}

\hypersetup{
  pdftitle={Scaling Native Robot Use in Foundation Models from Pre-Training to Real-Time Deployment},
  pdfauthor={Manyuan Zhang, Pingrui Zhang, Jinjia Lin, Guanglu Wan, Jie Hu}
}

\begin{document}
\etocdepthtag.toc{main}
\maketitle

\section{Introduction}
\label{sec:intro}

\begin{figure*}[t!]
    \centering
    \includegraphics[width=\textwidth]{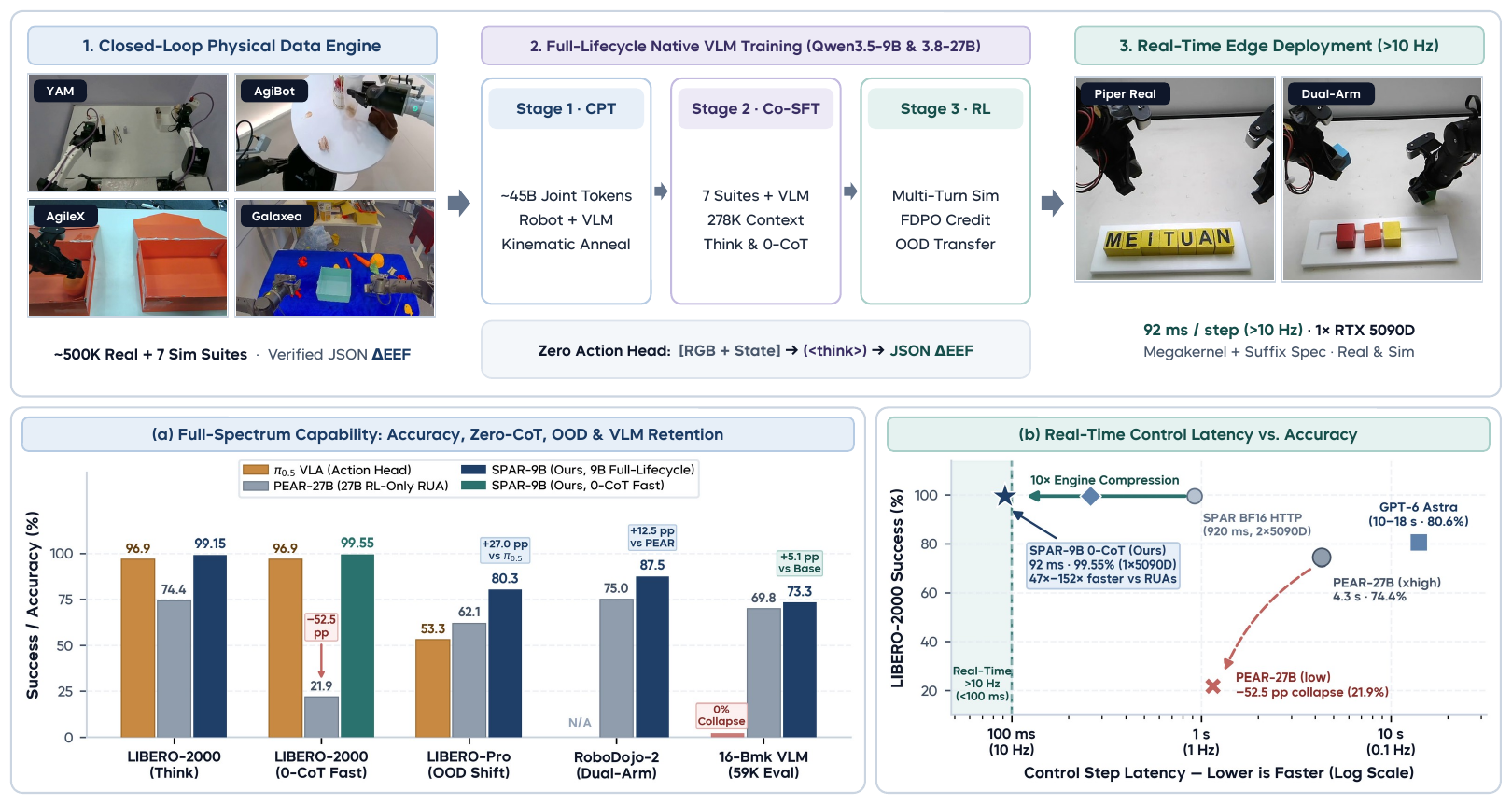}
    \caption{\textbf{Overview of \modelname{}: scaling native robot use across the full foundation-model pipeline.} \textbf{Top:} Without continuous action heads or external tool harnesses, \modelname{} converts trajectories from 7 real-robot platforms and 7 simulation suites into verified JSON $\Delta\text{EEF}$ dialogues (left), trains an unmodified Qwen3.5/3.8 backbone through Embodied CPT, Multi-Task + VLM Co-SFT, and Multi-Turn Agentic RL (center), and deploys in real time on simulated and physical dual-arm robots (right). \textbf{Bottom:} \modelnine{} reaches state-of-the-art accuracy on LIBERO in both zero-CoT Non-Think (99.55\%) and Think (99.15\%) modes, overcomes the OOD and VLM collapse of action-head VLAs and low-CoT collapse of RL-only RUAs, and runs at 92.0\,ms/step ($>10$\,Hz) on a single consumer RTX~5090D GPU.}
    \label{fig:teaser}
\end{figure*}

How should physical robot use be built into foundation models? Recent embodied AI research has largely followed three routes (Table~\ref{tab:paradigm}). First, \emph{Vision-Language-Action (VLA) policies} either overwrite rare vocabulary tokens with single-step quantized action bins (RT-2~\citep{zitkovich2023rt2}, OpenVLA~\citep{kim2025openvla}) or attach continuous flow-matching and diffusion action heads ($\pi_0$~\citep{black2025pi0}, $\pi_{0.5}$~\citep{black2025pi05}). While fast at execution, modifying the output head or vocabulary severs multi-turn language interaction and prevents direct LLM-style reinforcement learning. Moreover, demonstration fine-tuning often memorizes training layouts: on LIBERO-Pro~\citep{zhou2025liberopro}, a LIBERO-fine-tuned $\pi_{0.5}$ policy drops from $96.9\%$ to $0.75\%$ when given a re-specified task instruction in a familiar scene~\citep{zhou2025liberopro,tang2026pear}. Second, \emph{World Action Models (WAMs)}, such as Cosmos~\citep{nvidia2026cosmos3} and DreamZero~\citep{ye2026dreamzero}, adapt multi-view video diffusion models to jointly denoise future frames and robot actions. While expressive at capturing physical dynamics, multi-frame video generation incurs multi-second latency and lacks interactive language reasoning. Third, \emph{tool-harnessed robot agents}~\citep{yang2026ora,lu2026aspire,zhang2026harness,fan2026captain} wrap VLMs inside external perception modules (e.g., SAM~3~\citep{carion2026sam3}), grasp detectors, motion primitives, or code sandboxes, trading end-to-end dexterous precision for modular scaffolding.

A fourth, fully native paradigm has recently emerged around \emph{Robot-Use Agents} (RUAs)~\citep{isola2026rua,tang2026pear}, sparked by the zero-shot manipulation capabilities of frontier reasoning models such as GPT-6 Astra~\citep{openai2026astra,yang2026astranomy,zhang2026unexpected} and Claude Fable 5.2~\citep{anthropic2026fable}. Paralleling \emph{Computer-Use Agents} (CUAs)~\citep{openai2025cua,anthropic2024computeruse,wang2025uitars2} in digital environments, a native RUA observes multi-camera RGB images and measured robot states, optionally reasons in a chain of thought (CoT), and directly emits the next end-effector pose target as structured \texttt{JSON} tokens tracked by a standard inverse kinematics (IK) and impedance controller. Operating within an unmodified VLM architecture—with zero extra parameters and zero external tools—allows robot use to directly inherit the world knowledge, multi-turn context, 3D spatial reasoning, and online RL infrastructure of modern LLMs.

\begin{table*}[t!]
    \setlength{\abovecaptionskip}{3pt}
    \setlength{\belowcaptionskip}{2pt}
    \caption{\textbf{Comparison of generalist robot-use paradigms.} Unlike action-head VLAs, video-diffusion World Action Models (WAMs), or tool-harnessed agents, \modelname{} trains an unmodified VLM across the full foundation-model pipeline—preserving multimodal reasoning while enabling sub-100\,ms zero-CoT edge control.}
    \label{tab:paradigm}
    \centering
    \scriptsize
    \setlength{\tabcolsep}{4.3pt}
    \renewcommand{\arraystretch}{1.18}
    \resizebox{\textwidth}{!}{%
    \begin{tabular}{l cccccc c}
    \toprule
    \textbf{Paradigm / Representative System} & \textbf{Open} & \textbf{Unmodified} & \textbf{Zero Tool} & \textbf{Embodied} & \textbf{Multi-Turn Dial.} & \textbf{0-CoT Fast} & \textbf{Step} \\
     & \textbf{Weights} & \textbf{VLM Arch.} & \textbf{Harness} & \textbf{PT + SFT} & \textbf{\& VLM Retention} & \textbf{Control} & \textbf{Latency} \\
    \midrule
    VLA Policies (RT-2, OpenVLA, $\pi_0, \pi_{0.5}$) & $\checkmark/\times$ & $\times$ {\tiny(Bins/Flow Head)} & $\checkmark$ & $\checkmark$ {\tiny(Action PT+SFT)} & $\times$ {\tiny(VLM Forgetting)} & $\checkmark$ & $\sim$50--120\,ms \\
    World Action Models (DreamZero, Cosmos) & $\checkmark/\times$ & $\times$ {\tiny(Video Diff.)} & $\checkmark$ & $\checkmark$ {\tiny(Video PT+SFT)} & $\times$ {\tiny(No VLM QA)} & $\times$ {\tiny(Video Denoise)} & $\sim$1,000--5,000\,ms \\
    Tool-Harnessed Agents (ORA, ASPIRE, CaPtain) & $\checkmark/\times$ & $\checkmark$ & $\times$ {\tiny(SAM3/Skills)} & Partial & $\checkmark$ & $\times$ & 3,000--15,000\,ms \\
    Closed-Source Frontier RUAs (GPT-6 Astra) & $\times$ & $\checkmark$ & $\checkmark$ & Undisclosed & $\checkmark$ & $\times$ {\tiny(Long CoT)} & 10,000--18,000\,ms \\
    RL-Only Open RUAs (PEAR-27B) & $\checkmark$ & $\checkmark$ & $\checkmark$ & $\times$ {\tiny(RL Only)} & $\checkmark$ & $\times$ {\tiny(Low-CoT Drop)} & 4,300\,ms \\
    \midrule
    \rowcolor{tblours}
    \textbf{\modelname{} (Ours)} & \textbf{$\checkmark$} & \textbf{$\checkmark$} & \textbf{$\checkmark$} & \textbf{$\checkmark$ {\tiny(CPT+Co-SFT)}} & \textbf{$\checkmark$ {\tiny(VLM $+5.1$\,pp)}} & \textbf{$\checkmark$ {\tiny(No Drop)}} & \textbf{92.0--176.0\,ms {\tiny(1$\times$5090D)}} \\
    \bottomrule
    \end{tabular}%
    }
\end{table*}

Despite this promise, open-weight native RUAs face two structural bottlenecks that prevent them from matching specialized policies or executing in real time:
\begin{enumerate}[leftmargin=1.6em, itemsep=2pt, topsep=3pt]
    \item \textbf{An incomplete training lifecycle (omitting pre-training and SFT).} Unlike single-step VLA action chunks, a multi-turn RUA interacts through compact semantic \emph{macro setpoints} (10--30 turns per episode); feeding raw 15--30\,Hz teleoperation streams directly into a VLM floods the context with redundant images while introducing actuator lag and Euler discontinuities. Lacking a clean macro-setpoint corpus—and fearing SFT catastrophic forgetting—existing open-weight RUAs such as PEAR~\citep{tang2026pear} skip both continual pre-training (CPT) and SFT, applying simulation RL directly to a cold base VLM. Exploring purely from sparse terminal rewards starting near $1.6\%$ zero-shot competence severely constrains sample efficiency, multi-stage skill composition, and cross-embodiment transfer.
    \item \textbf{Dependence on multi-second test-time reasoning at every step.} Because unadapted base VLMs do not encode 3D hand--eye geometry in their weights, prior RUAs compensate at inference time by generating thousands of CoT tokens before each arm motion. GPT-6 Astra requires $10\text{--}18$\,s per step, while PEAR-27B emits $3.23\text{k}$ thinking tokens per turn ($4.3$\,s average per step even on a datacenter GB300 GPU, and $>30$\,s on tail steps; \citealt{tang2026pear}). Lowering PEAR-27B's reasoning budget to \texttt{low} ($0.86\text{k}$ tokens) collapses LIBERO success by $52.5$\,pp ($74.4\% \rightarrow 21.9\%$), rendering real-time closed-loop control impractical.
\end{enumerate}

In this report, we present \textbf{\modelname{}} (\emph{Scaling Pre-training for native Agentic Robot-use}), establishing a complete foundation-model training and inference paradigm for native robot use (Figure~\ref{fig:teaser}). Instantiated on Qwen3.5-9B~\citep{qwen2026qwen35}—whose hybrid linear-attention backbone pairs constant-state recurrent memory with sparse full attention—our study demonstrates a central finding: \emph{when high-frequency robot logs are converted into replay-verified macro setpoints and scaled across continual pre-training, multimodal co-SFT, and online multi-turn RL, a compact 9B VLM internalizes 3D spatial control from ``System~2'' reasoning into ``System~1'' weights, achieving state-of-the-art manipulation both with and without test-time thinking.} Our main contributions are fivefold:
\begin{itemize}[leftmargin=1.5em, itemsep=2.8pt, topsep=3pt]
    \item \textbf{Closed-Loop Physical Setpoint Data Engine (\S\ref{sec:data-engine}).} We convert noisy 15--30\,Hz teleoperation logs into replay-verified macro setpoints through $SO(3)$ rotation unwrapping, chord-bounded segmentation, gripper onset alignment, and closed-loop physics verification, unifying $\sim$500K real-world episodes across 7 hardware platforms ($\sim$16B unique robot tokens) and 7 simulation suites.
    \item \textbf{Full-Lifecycle Embodied CPT and Co-SFT Paradigm (\S\ref{sec:training}, \S\ref{sec:exp-ablation}).} We scale native robot training across $\sim$45B joint robot--VLM continual pre-training tokens and 278K-context multi-domain Co-SFT. Pairing kinematic curriculum annealing with multi-source and VLM co-supervision drives strong cross-embodiment transfer (+22.0\,pp over single-domain SFT on dual-arm RoboDojo-2) while eliminating catastrophic forgetting (+5.09\,pp post-RL and +4.93\,pp pre-RL across 16 VLM benchmarks).
    \item \textbf{Multi-Turn Agentic RL and Frontier-Discounted Credit Assignment (\S\ref{sec:rl}, \S\ref{sec:exp-robodojo}).} We show that KL-regularized online RL monotonically refines closed-loop precision, compresses episode horizons, and transfers zero-shot across embodiments. We further introduce Frontier-Discounted Policy Optimization (FDPO) to unify sharp binary terminal credit with cycle-immune multi-stage progress shaping, scaling full-suite RoboDojo performance ($\sim$2.1K unseen episodes across all 54 tasks) to 12.27\% across 24/54 non-zero tasks at 9B ($2.95\times$ PEAR-27B) and 16.20\% across 26/54 non-zero tasks at 27B ($3.89\times$ PEAR-27B's 4.16\% across 7/54 tasks).
    \item \textbf{Internalizing System~2 into System~1 (\S\ref{sec:exp-libero}, \S\ref{sec:exp-think}).} At one-third the parameter count of PEAR-27B, \modelnine{} reaches 99.55\% (0-CoT Fast) and 99.15\% (Think) on LIBERO, 89.71\% on LIBERO-Plus, 80.25\% on OOD LIBERO-Pro, and 87.46\% on dual-arm RoboDojo-2, demonstrating that zero-CoT native policies match or surpass test-time reasoning while running at edge speeds.
    \item \textbf{Sub-100\,ms Edge Inference \& Physical Robot Deployment (\S\ref{sec:system}, \S\ref{sec:exp-real}).} Co-designing hybrid recurrent--KV prefix caching, zero-weight suffix speculation, state-protected mixed quantization, and a persistent C++/CUDA megakernel compresses per-step latency on a single consumer RTX~5090D GPU by $12.3\times$ to 92.0\,ms ($>10$\,Hz), enabling closed-loop bimanual coordination and visual self-correction on physical dual-arm robots.
\end{itemize}

\section{Native Control Formulation and Physical Data Engine}
\label{sec:data-engine}

\begin{figure*}[t!]
    \centering
    \includegraphics[width=\textwidth]{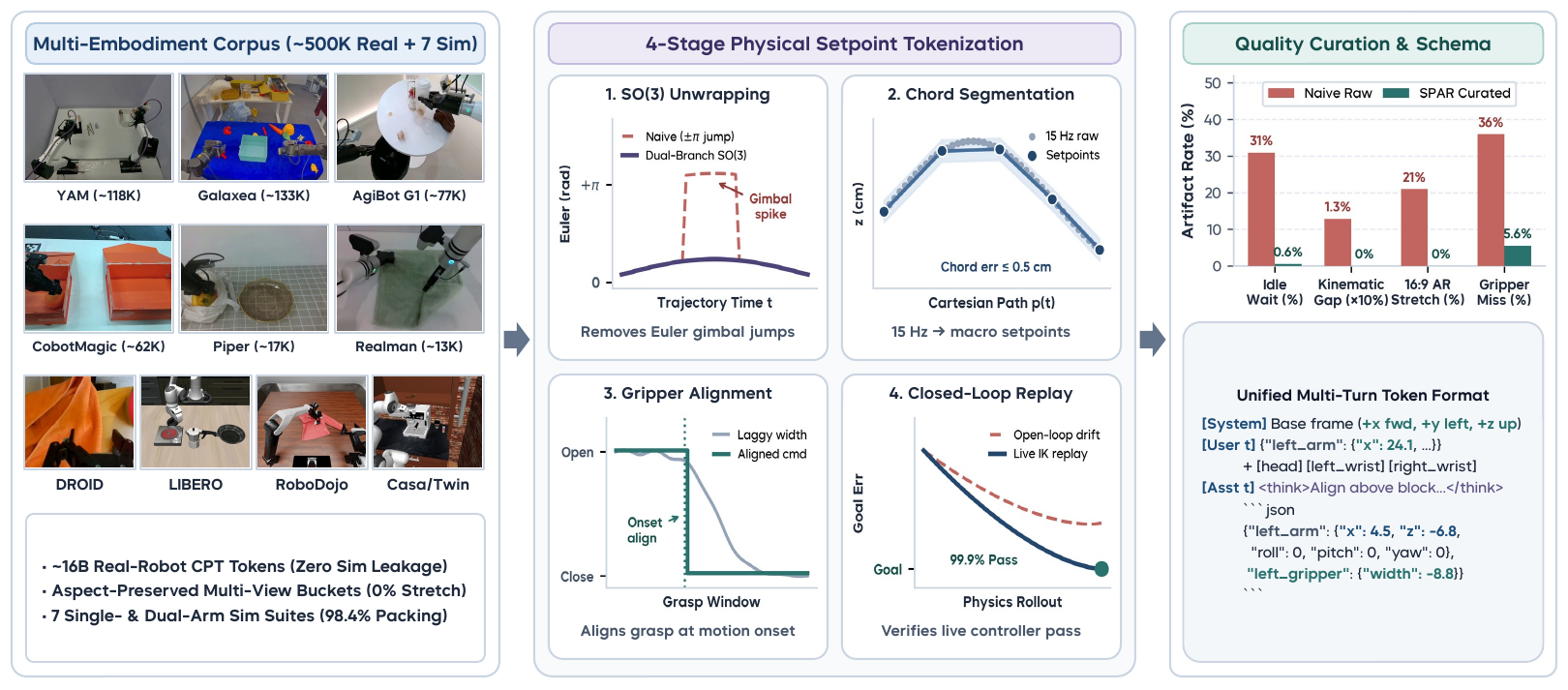}
    \caption{\textbf{Multi-embodiment physical setpoint data engine.} Raw 15--30\,Hz trajectories from 7 physical robot platforms ($\sim$500K episodes) and 7 simulation suites (left) are converted into replay-verified macro setpoints via $SO(3)$ rotation unwrapping, chord-bounded segmentation, gripper onset alignment, and live physics verification (center), eliminating kinematic discontinuities and formatting episodes as native multi-turn JSON dialogues (right).}
    \label{fig:data-engine}
\end{figure*}

To train a foundation model to control diverse robots natively without architectural modifications, physical trajectories must be expressed in the same multimodal conversation space as visual question answering, code, and computer use. Figure~\ref{fig:data-engine} summarizes our harness-free CUA-style control protocol and four-stage physical setpoint tokenization engine.

\subsection{CUA-Style Harness-Free Robot-Use Protocol}
\label{sec:protocol}

Following the native robot-use formulation~\citep{tang2026pear}, we model a closed-loop manipulation episode of $T$ interaction rounds as a single multi-turn multimodal conversation $\tau = (p_{\text{sys}}, o_1, y_1,\allowbreak o_2, y_2, \dots, o_T, y_T)$ processed token-by-token by an unmodified autoregressive VLM $\pi_\theta$. The system prompt $p_{\text{sys}}$ specifies the interaction contract, an \texttt{ENVIRONMENT} block defining the active robot's kinematic parts, right-handed base coordinate frame ($+x$ forward, $+y$ left, $+z$ up), gripper convention, and camera viewpoints, followed by the natural-language task goal.

At round $t$, observation $o_t$ pairs the robot's measured end-effector state in JSON (positions in centimeters rounded to $0.1$\,cm, Euler angles in radians rounded to $0.01$\,rad, and gripper widths in centimeters) with synchronized RGB images from overhead and wrist cameras. Conditioned on history $h_t = (p_{\text{sys}}, o_1, y_1, \dots, o_t)$, the model emits $y_t = (r_t, a_t)$: an optional reasoning trace \texttt{<think>}$r_t$\texttt{</think>} ($r_t = \varnothing$ in \texttt{Non-Think} mode) followed by a fenced JSON block encoding the relative pose setpoint $a_t = \Delta \mathbf{q}_t$:
\begin{equation}
    \mathbf{q}_t^{\text{target}} = \mathbf{q}_t^{\text{meas}} + \Delta\mathbf{q}_t, \quad
    \Delta\mathbf{q}_t = \bigl\{\texttt{"arm"}:\{\Delta x,\Delta y,\Delta z,\Delta r,\Delta p,\Delta y_{\text{aw}}\},\;\texttt{"gripper"}:\{\Delta w\}\bigr\}.
    \label{eq:setpoint}
\end{equation}
Crucially, $a_t$ specifies a \emph{spatial macro-setpoint} rather than a high-frequency velocity tick: a local IK solver and low-level impedance controller track $\mathbf{q}_t^{\text{target}}$ along a linear Cartesian and SLERP path until convergence or contact stall, after which $o_{t+1}$ is captured. Decoupling low-level joint actuation from visual-spatial planning allows one unified token interface to drive 7-DoF single-arm and 14-DoF dual-arm embodiments across simulation and hardware.

\subsection{Four-Stage Physical Setpoint Tokenization}
\label{sec:tokenization}

Feeding raw 15--30\,Hz teleoperation frames directly into multi-turn VLM training floods context windows with near-duplicate images, whereas uniform frame subsampling shortcuts curved collision-avoidance paths and misaligns gripper actuation onset. We convert raw streams into clean macro setpoints through four physically grounded stages (Figure~\ref{fig:data-engine}, center):

\paragraph{\normalfont\textbf{1. Continuous $SO(3)$ rotation unwrapping.}}
Streams above $15$\,Hz are integer-strided to $15$\,Hz while preserving terminal frames, mapped to Cartesian poses via exact URDF forward kinematics, and projected onto $SO(3)$ via Gram--Schmidt orthogonalization. Near $\text{pitch} \approx \pm\pi/2$, standard Euler wrapping suffers from double-cover jumps where $(r, p, y)$ and $(r+\pi, \pi-p, y+\pi)$ represent identical orientations; evaluating both equivalent $SO(3)$ branches at every step and selecting the minimal-$\ell_2$ angular delta removes spurious $\pm\pi$\,rad discontinuities.

\paragraph{\normalfont\textbf{2. Chord- and SLERP-bounded trajectory segmentation.}}
From frame $t_1$, we greedily advance waypoint $t_2 > t_1$ subject to four geometric bounds: (i) intermediate positions lie within a $0.5$\,cm perpendicular chord tolerance ($1.0$\,cm on field logs) of $\mathbf{p}(t_1)\!\rightarrow\!\mathbf{p}(t_2)$; (ii) intermediate orientations stay within $0.1$\,rad geodesic distance of $\text{SLERP}(R(t_1), R(t_2))$; (iii) displacement stays within $\|\Delta\mathbf{p}\|_2 \le 8\text{--}15$\,cm and $\|\Delta\mathbf{r}\|_2 \le 1.6$\,rad; and (iv) no gripper transition occurs inside $(t_1, t_2)$. Sub-deadband motions ($<1.0$\,cm, $<0.05$\,rad) emit exact zeros, teaching clean single-arm isolation during bimanual tasks.

\begin{table*}[t!]
    \setlength{\abovecaptionskip}{3pt}
    \setlength{\belowcaptionskip}{2pt}
    \caption{\textbf{Multi-embodiment real-world continual pre-training corpus.} Roughly 500K teleoperation trajectories across 7 hardware platforms are converted into macro JSON $\Delta\text{EEF}$ setpoints, aspect-preserved across $32\times 32$-aligned resolution buckets, and packed into 16K-token sequences ($\sim$16B unique robot tokens; zero simulation benchmark overlap).}
    \label{tab:cpt-data}
    \centering
    \scriptsize
    \setlength{\tabcolsep}{4.8pt}
    \renewcommand{\arraystretch}{1.08}
    \resizebox{\textwidth}{!}{%
    \begin{tabular}{l l c c r r c}
    \toprule
    \textbf{Robot Platform / Dataset} & \textbf{Kinematic Topology} & \textbf{Cameras} & \textbf{Aspect-Preserved Resolution} & \textbf{Episodes} & \textbf{Robot Tokens} & \textbf{Dual-Arm Affinity} \\
    \midrule
    Dual-Arm YAM & Bimanual 14-DoF Tabletop & 3 views & $448\!\times\!320$ / $512\!\times\!288$ / $512\!\times\!320$ & $\sim$118K & $\sim$5.4\,B & Very High \\
    Galaxea R1 & Bimanual 14-DoF Mobile Torso & 3 views & Head $512\!\times\!288$ + Wrist $448\!\times\!320$ & $\sim$114K & $\sim$3.1\,B & High \\
    AgiBot G1 & Humanoid Bimanual 14-DoF & 3 views & $448\!\times\!320$ / $512\!\times\!288$ & $\sim$72K & $\sim$2.3\,B & High \\
    AgileX CobotMagic & Bimanual 14-DoF ALOHA-Style & 3 views & $512\!\times\!288$ (16:9 HD) & $\sim$55K & $\sim$2.0\,B & Very High \\
    DROID~\citep{khazatsky2024droid} & Single-Arm 7-DoF Franka Panda & 3 views & $448\!\times\!320$ (Calibrated) & $\sim$58K & $\sim$1.1\,B & Broad In-the-Wild \\
    Galaxea R1-Lite & Bimanual 14-DoF Open-World & 3 views & $512\!\times\!288$ (16:9 HD) & $\sim$19K & $\sim$0.7\,B & High \\
    RoboCOIN Multi-Platform$^\dagger$ & Piper, Realman, AgileX, G1, R1 & 3 views & $448\!\times\!320$ / $512\!\times\!288$ & $\sim$47K & $\sim$1.3\,B & Very High \\
    \midrule
    \rowcolor{tblours}
    \textbf{Total Curated Real-Robot Pool} & \textbf{7 Hardware Platforms} & \textbf{$\sim$57M frames} & \textbf{0.0\% Aspect Distortion} & \textbf{$\sim$500K} & \textbf{$\sim$16\,B} & \textbf{98.4\% 16K Packing} \\
    \bottomrule
    \end{tabular}%
    }
    \vspace{2pt}
    \begin{minipage}{\textwidth}
    \scriptsize\color{black!75}
    $^\dagger$\,Includes dual-arm Piper ($\sim$17K eps, $\sim$0.5B), Realman RMC-AIDA-L ($\sim$13K eps, $\sim$0.4B), AgileX Split-ALOHA ($\sim$8K eps, $\sim$0.2B), AgiBot G1 ($\sim$5K eps, $\sim$0.1B), and Galaxea R1 ($\sim$4K eps, $\sim$0.2B); per-platform counts round to 483K (plus auxiliary logs totaling $\sim$500K episodes and $\sim$16B unique tokens).
    \end{minipage}
    \vspace{-6pt}
\end{table*}

\paragraph{\normalfont\textbf{3. Hysteresis gripper onset alignment.}}
Because measured finger width lags behind operator commands due to object compliance and travel time, we detect grasp and release transitions with a dual-threshold Schmitt trigger and backdate discrete width commands to the onset of finger motion (bounded within $1.5$\,s), isolating every grasp or release as an atomic turn ($94.4\%$ effective transition alignment).

\paragraph{\normalfont\textbf{4. Closed-loop simulator replay and corpus curation.}}
For simulation suites, candidate JSON setpoint sequences are re-executed closed-loop inside MuJoCo and Isaac Sim under online $\mathbf{q}^{\text{target}} - \mathbf{q}^{\text{meas}}$ feedback, retaining only trajectories that solve the task within official step budgets ($99.9\%$ pass rate on LIBERO). Across the full corpus, we further (i) compress stationary waiting runs (reducing all-zero turns from $31.0\%$ to $0.6\%$); (ii) synchronize multi-camera timestamps and base-frame axes; (iii) bucket images into native aspect-ratio resolutions (Table~\ref{tab:cpt-data}) with zero geometric stretching across $\sim\!57\text{M}$ frames; and (iv) mask locally jammed recovery turns from cross-entropy loss while retaining their visual frames in context (\S\ref{sec:sft}).

\subsection{Pre-Training Corpus and Multi-Domain SFT Mixture}
\label{sec:data-factory}

Table~\ref{tab:cpt-data} summarizes our real-world continual pre-training pool: $\sim$500K episodes across 7 hardware platforms—dual-arm YAM, Galaxea R1, Galaxea R1-Lite, AgiBot G1, AgileX (CobotMagic, Piper, Split-ALOHA), Realman dual-arm, and single-arm Franka Panda (DROID~\citep{khazatsky2024droid})—packed via Best-Fit Decreasing into 16K-token sequences totaling $\sim$16B unique robot tokens ($98.4\%$ packing efficiency), with zero overlap with simulation evaluation benchmarks.

\begin{figure*}[t!]
    \centering
    \includegraphics[width=\textwidth]{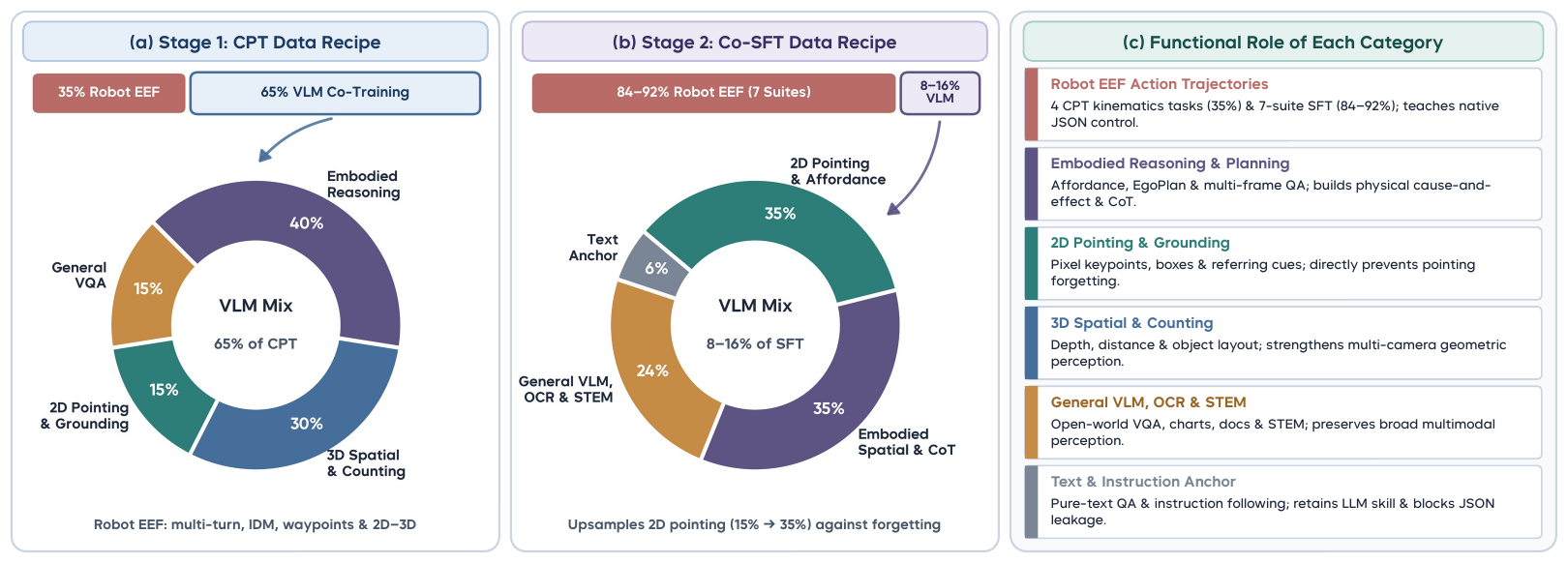}
    \caption{\textbf{Data composition across Stage~1 CPT and Stage~2 Co-SFT.} \textbf{(a)} Stage~1 CPT interleaves 35\% real-robot trajectories with a 65\% VLM stream emphasizing embodied reasoning and 3D spatial perception. \textbf{(b--c)} Stage~2 Co-SFT pairs 84--92\% multi-suite robot episodes with an 8--16\% VLM stream upsampling 2D pointing/affordance and text anchors (examples in Appendix~\ref{app:task-gallery}).}
    \label{fig:vlm-cotrain}
\end{figure*}

For downstream Co-SFT, we combine official training splits from 7 manipulation suites—LIBERO~\citep{liu2023libero}, RoboDojo~\citep{chen2026robodojo}, RoboCasa-24~\citep{nasiriany2024robocasa}, RoboTwin 2.0~\citep{chen2025robotwin2}, BridgeData V2~\citep{walke2023bridgev2}, Fractal, and CALVIN~\citep{mees2022calvin}—with targeted multimodal co-supervision (Figure~\ref{fig:vlm-cotrain}). During Stage~1 CPT, the 65\% VLM stream allocates 40\% to embodied reasoning and affordance, 30\% to 3D spatial and counting perception, 15\% to 2D pointing/grounding, and 15\% to general VQA. During Stage~2 Co-SFT, because repetitive JSON action generation specifically erodes pixel-level localization (\S\ref{sec:exp-ablation}), the 8--16\% VLM stream prioritizes 2D pointing and affordance (35\%) alongside embodied spatial reasoning (35\%), general vision/OCR/STEM (24\%), and pure-text anchors (6\%) that prevent JSON leakage on general language queries.

\section{Full-Lifecycle Foundation Model Training Paradigm}
\label{sec:training}

Whereas prior open-weight native robot agents apply reinforcement learning directly to unadapted VLMs~\citep{tang2026pear}, \modelname{} acquires physical control across three progressive foundation-model stages: Embodied Continual Pre-Training (CPT), Multi-Task Embodied and VLM Co-SFT, and Multi-Turn Online Agentic RL (Figures~\ref{fig:sec3-cpt}--\ref{fig:sec3-rl}). Across all stages, we train the unmodified Qwen3.5-9B model~\citep{qwen2026qwen35}—combining linear-complexity Gated DeltaNet~\citep{yang2025gateddeltanet} and full-attention layers—purely via standard token-level cross-entropy and policy-gradient optimization.

\subsection{Stage 1: Large-Scale Embodied Continual Pre-Training (CPT)}
\label{sec:cpt}

Unadapted VLMs lack three priors essential for reactive robot use: multi-view hand--eye projective geometry linking overhead and wrist views to base-frame $(x, y, z)$ axes, 3D orientation semantics, and structured JSON setpoint syntax. Instilling these priors during continual pre-training embeds 3D coordinate transforms directly into backbone weights rather than deferring spatial derivation to multi-thousand-token test-time scratchpads.

\begin{figure*}[t!]
    \centering
    \includegraphics[width=\textwidth]{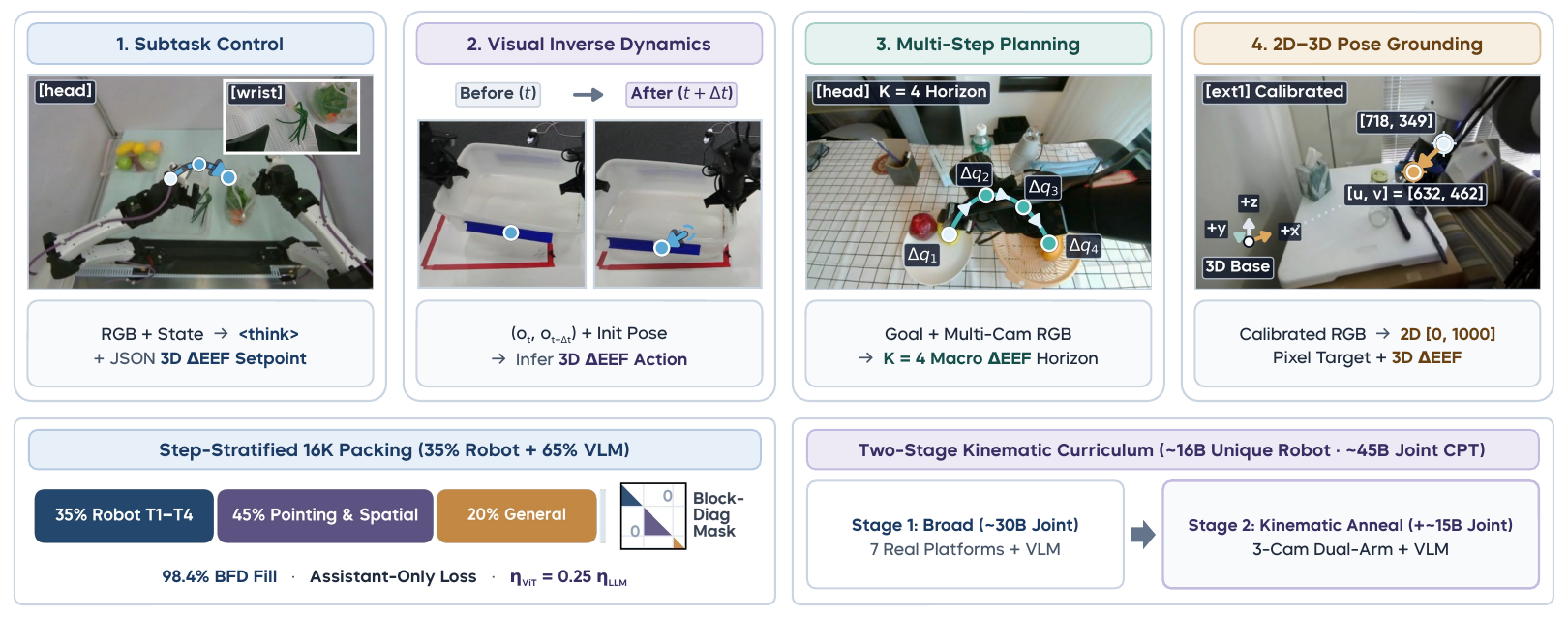}
    \caption{\textbf{Stage~1: Embodied Continual Pre-Training (CPT).} \textbf{Top:} Four complementary supervision tasks extracted from real-robot trajectories ground multi-camera vision in 3D base-frame kinematics. \textbf{Bottom:} Sequences are packed to $L_{\text{PT}} = 16\text{K}$ ($35\%$ robot + $65\%$ VLM per step, $\eta_{\text{ViT}} = 0.25\,\eta_{\text{LLM}}$) across a two-stage broad-to-aligned kinematic curriculum ($\sim$16B unique robot tokens within $\sim$45B joint CPT tokens).}
    \label{fig:sec3-cpt}
\end{figure*}

\paragraph{\normalfont\textbf{Four-task embodied pre-training formulation.}}
To ground multi-camera observations and 3D kinematics from complementary directions, we extract four pre-training tasks from our real-robot pool (Figure~\ref{fig:sec3-cpt}, top):
\begin{enumerate}[leftmargin=1.6em, itemsep=1.5pt, topsep=2pt]
    \item \textbf{Subtask Multi-Turn Control:} Short multi-turn windows ($4\text{--}10$ turns, augmented with virtual $z$-axis base rotations) mapping multi-view RGB frames and measured poses to concise subtask plans and $\Delta\text{EEF}$ JSON targets;
    \item \textbf{Visual Inverse Dynamics (IDM):} Predicting the 3D $\Delta\text{EEF}$ motion that produced an observed visual transition between \emph{before} and \emph{after} multi-camera frames;
    \item \textbf{Multi-Step Waypoint Planning:} Predicting a short horizon of $K=3\text{--}4$ consecutive macro $\Delta\text{EEF}$ setpoints from a single observation and goal prompt to build kinematic lookahead;
    \item \textbf{Calibrated 2D--3D Pose Grounding:} Jointly predicting normalized $[0, 1000]$ 2D gripper pixel coordinates and 3D base-frame $\Delta\text{EEF}$ actions on camera-calibrated trajectories.
\end{enumerate}

\paragraph{\normalfont\textbf{Step-stratified packing and two-stage kinematic annealing.}}
Continual pre-training spans $\sim\!44\text{B}\text{--}48\text{B}$ joint robot--VLM tokens at packed length $L_{\text{PT}} = 16\text{K}$ and global batch size $\approx 21\text{M}$ tokens/step. Each optimizer step deterministically interleaves 35\% robotic tasks with 65\% embodied and general VLM data under block-diagonal cross-document attention masks, using a reduced vision-encoder learning rate ($\eta_{\text{ViT}} = 0.25\,\eta_{\text{LLM}}$) to prevent visual feature drift—a recipe that scales smoothly to the 64-layer Qwen3.8-27B hybrid backbone. Training follows a two-stage curriculum (Figure~\ref{fig:sec3-cpt}, bottom): Stage~1 ($\sim\!26\text{B}\text{--}31\text{B}$ joint tokens) samples uniformly across all 7 robot platforms to establish broad cross-morphology hand--eye priors, whereas Stage~2 ($+\!\sim\!17\text{B}$ joint tokens) anneals the robot stream toward 3-camera dual-arm tabletop embodiments (YAM, AgileX CobotMagic, Piper, Split-ALOHA) while maintaining 60--65\% VLM co-training.

\subsection{Stage 2: Multi-Task Embodied and VLM Co-SFT}
\label{sec:sft}

Prior native RUA work avoided robotic SFT under the assumption that imitation inherently degrades general VLM reasoning~\citep{shenfeld2026rlrazor,tang2026pear}. Our controlled ablations (\S\ref{sec:exp-ablation}) show that catastrophic forgetting is instead specific to \emph{action-only} fine-tuning, which overwrites 2D spatial pointing representations while leaving text QA largely intact. We therefore train a $\sim$550K-episode Co-SFT mixture with 8-way Ulysses sequence parallelism~\citep{jacobs2024ulysses} up to $L_{\text{SFT}} \approx 278\text{K}$ tokens—fitting complete 200-turn multi-camera trajectories without truncation (Figure~\ref{fig:sec3-sft})—combining four elements:

\begin{figure*}[t!]
    \centering
    \includegraphics[width=\textwidth]{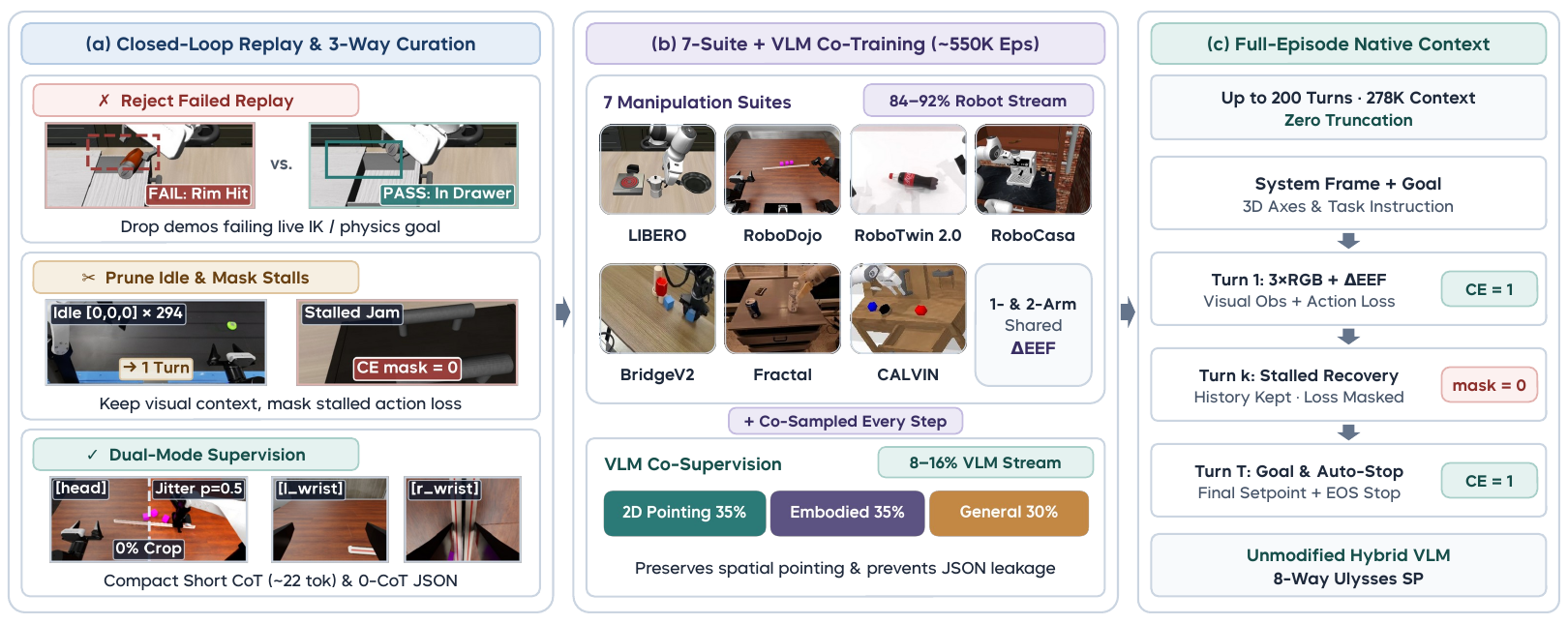}
    \caption{\textbf{Stage~2: Closed-loop replay curation and full-episode multi-source + VLM Co-SFT.} \textbf{(a)} Candidate trajectories undergo live physics replay to reject failed rollouts, collapse stationary waits, and mask jammed recovery turns (\texttt{mask = 0}) while pairing verified episodes with compact short CoT and zero-CoT supervision. \textbf{(b--c)} Verified 7-suite robot episodes ($84\text{--}92\%$) and VLM spatial/text anchors ($8\text{--}16\%$) train jointly over untruncated 278K-token episodes.}
    \label{fig:sec3-sft}
\end{figure*}
\begin{enumerate}[leftmargin=1.6em, itemsep=2pt, topsep=2pt]
    \item \textbf{Multi-source cross-embodiment supervision} across 7 manipulation suites (LIBERO, RoboDojo, RoboCasa-24, RoboTwin 2.0, BridgeData V2, Fractal, and CALVIN) to regularize against single-domain layout memorization;
    \item \textbf{Lightweight VLM co-supervision (8--16\%)} emphasizing 2D pointing, embodied spatial reasoning, and pure-text anchors to preserve pixel localization and prevent JSON leakage;
    \item \textbf{Dual-mode compact kinematic CoT and zero-CoT formatting}, pairing concise deterministic thoughts ($\sim\!22$ tokens/turn anchored to task phase, metric $\Delta\text{EEF}$ displacement, and gripper state) with direct \texttt{0-CoT} trajectories so a single model supports both deliberative and reactive control;
    \item \textbf{Replay curation and geometry-preserving jitter}, discarding failed closed-loop replays, masking contact-jammed turns from cross-entropy loss while preserving visual context, and applying photometric jitter ($p=0.5$) without geometric crops that distort 3D camera-to-base projection.
\end{enumerate}

\subsection{Stage 3: Multi-Turn Agentic RL and Frontier-Discounted Policy Optimization}
\label{sec:rl}
\label{sec:rl-fdpo}

Imitation learning alone cannot teach closed-loop slip recovery or horizon compression under live contact dynamics. In Stage~3, for each initial scene state we sample a group of $G$ closed-loop rollouts $\{\tau_1, \dots, \tau_G\}$ from behavior policy $\mu$ and optimize a token-level asymmetric clipped objective~\citep{yu2025dapo} anchored by a KL penalty toward the Co-SFT reference policy $\pi_{\text{ref}}$:
{\small
\begin{equation}
    \mathcal{J}_{\text{RL}}(\theta) = \mathbb{E}_{\{\tau_i\}\sim\mu}\!\left[\frac{1}{N_{\text{tok}}}\sum_{i=1}^{G}\sum_{t=0}^{T_i-1}\sum_{k=1}^{|y_{i,t}|}\!\Bigl(\min\bigl(\rho_{i,t,k}\hat{A}_{i,t},\,\mathrm{clip}(\rho_{i,t,k},1\!-\!\epsilon_{-},1\!+\!\epsilon_{+})\hat{A}_{i,t}\bigr)-\beta_{\text{KL}}\mathbb{D}_{\text{KL}}(\pi_\theta\|\pi_{\text{ref}})\Bigr)\!\right]\!,
    \label{eq:rl-obj}
\end{equation}}\ignorespaces
where $\rho_{i,t,k}$ is the token importance ratio and $\beta_{\text{KL}} = 0.01$ prevents late-stage policy drift and VLM degradation (hyperparameters in Appendix~\ref{app:hyperparams}).

\begin{figure*}[t!]
    \centering
    \includegraphics[width=\textwidth]{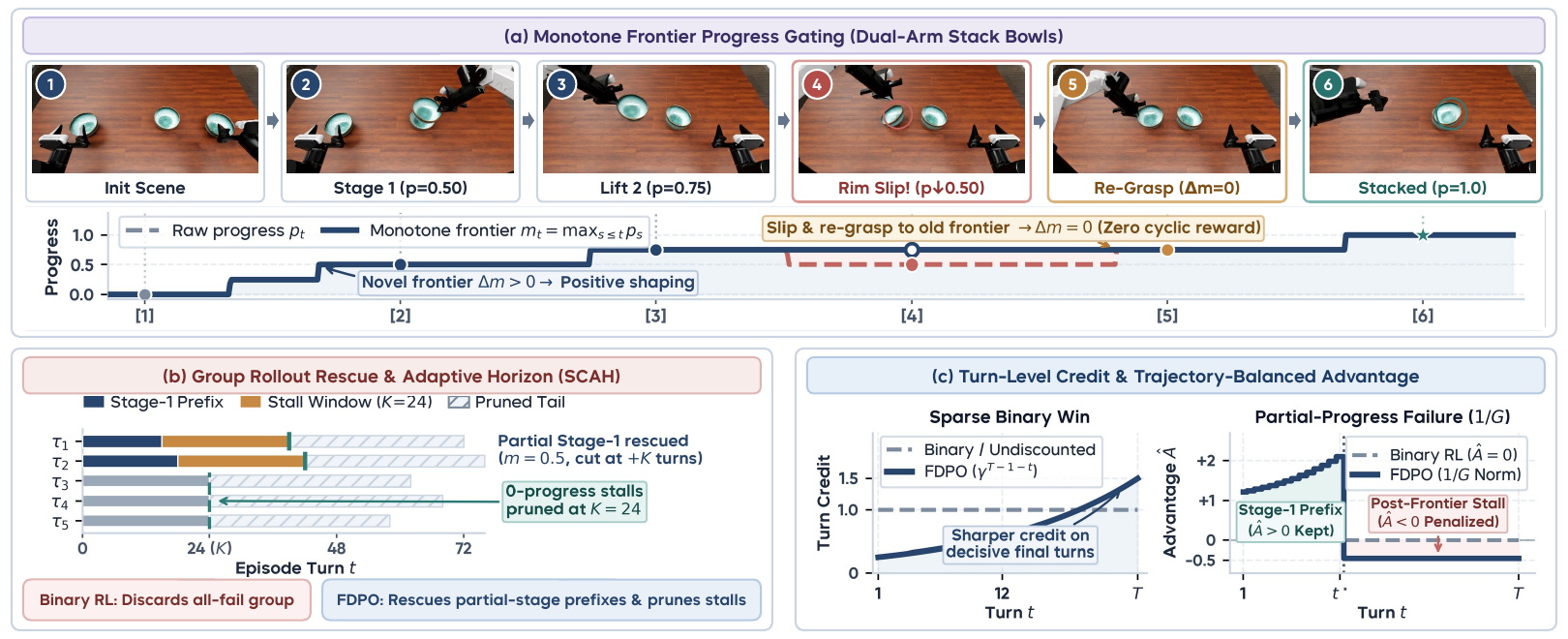}
    \caption{\textbf{Stage~3: Multi-turn agentic RL and Frontier-Discounted Policy Optimization (FDPO).} \textbf{(a)} Gating positive shaping on the monotone progress frontier $m_t = \max_{s \le t} p_s$ rewards genuine stage advances while penalizing drops and granting zero cyclic reward during re-grasp. \textbf{(b--c)} FDPO rescues informative partial-progress groups discarded by binary RL, truncates prolonged no-frontier stalls (SCAH), and assigns sharp discounted turn credit under Trajectory-Balanced Normalization.}
    \label{fig:sec3-rl}
\end{figure*}

\paragraph{\normalfont\textbf{Frontier-Discounted Policy Optimization (FDPO).}}
Scaling multi-turn RL across 20--180-turn tasks requires unifying credit assignment across sparse binary tasks ($z_i \in \{0, 1\}$) and multi-stage tasks with continuous simulator progress $p_{i,t} \in [0, 1]$. Outcome-only RL~\citep{shao2024deepseekmath,yu2025dapo,tang2026pear} broadcasts $z_i$ flatly across turns and discards all-fail groups ($\text{Var}(z)=0$) on hard multi-stage tasks; undiscounted progress sums ($\gamma=1$;~\citealt{molinx2026neso}) still degenerate to flat credit on binary tasks and bias token-pooled baselines toward long stalled episodes; and naively discounting raw $\Delta p_t$ ($\gamma < 1$) invites drop-and-regrasp reward hacking. FDPO resolves all three failure modes without a critic network (Figure~\ref{fig:sec3-rl}):
\begin{enumerate}[leftmargin=1.6em, itemsep=2.5pt, topsep=2pt]
    \item \textbf{Frontier-Gated Discounted Credit Assignment:} Letting $m_{i,t} = \max_{0 \le s \le t} p_{i,s}$ denote the monotone high-watermark frontier, per-turn reward and discounted return ($\gamma \in (0, 1)$, $\beta > 0$) are defined as
    \begin{equation}
        r_{i,t} = \mathbb{I}[t = T_i - 1]\, z_i + \beta \Bigl(\underbrace{(m_{i,t+1} - m_{i,t})}_{\text{new frontier gain }\ge 0} + \underbrace{\min\bigl(0,\; p_{i,t+1} - p_{i,t}\bigr)}_{\text{regression penalty }\le 0}\Bigr), \qquad
        G_{i,t} = \sum_{u=t}^{T_i-1} \gamma^{u-t}\, r_{i,u}.
        \label{eq:fdpo-return}
    \end{equation}
    Because $m_{i,t+1} - m_{i,t} = 0$ until progress strictly exceeds its prior high watermark, drop--regrasp cycles receive non-positive return from every turn while cumulative positive shaping is bounded by $\beta$ (Appendix~\ref{app:fdpo-proof}). On pure binary tasks ($p_t \equiv 0$ pre-termination), Eq.~\eqref{eq:fdpo-return} reduces to $G_{i,t} = (1+\beta)\gamma^{T_i - 1 - t} z_i$, rewarding concise completions and decisive terminal actions; on failed multi-stage rollouts, completed early stages retain $G_{i,t} > 0$ while subsequent stalled turns receive $\le 0$.
    \item \textbf{Trajectory-Balanced Normalization and Adaptive Horizons:} To prevent long stalled episodes from dominating token-pooled statistics, FDPO normalizes turn advantages with equal per-trajectory weight $1/G$:
    \begin{equation}
        \hat{A}_{i,t} = \frac{G_{i,t} - \mu_g}{\tilde{\sigma}_g}, \qquad
        \mu_g = \frac{1}{G}\sum_{i=1}^{G} \frac{1}{T_i}\sum_{t=0}^{T_i-1} G_{i,t},
        \label{eq:tb-norm}
    \end{equation}
    using a batch-floored scale $\tilde{\sigma}_g$ to prevent noise amplification, paired with Self-Calibrating Adaptive Horizons (SCAH) that truncate 24-turn frontier stalls on progress tasks while auto-exempting sparse binary tasks (Appendix~\ref{app:fdpo-proof}).
\end{enumerate}

\FloatBarrier
\begin{figure*}[t!]
    \centering
    \includegraphics[width=\textwidth]{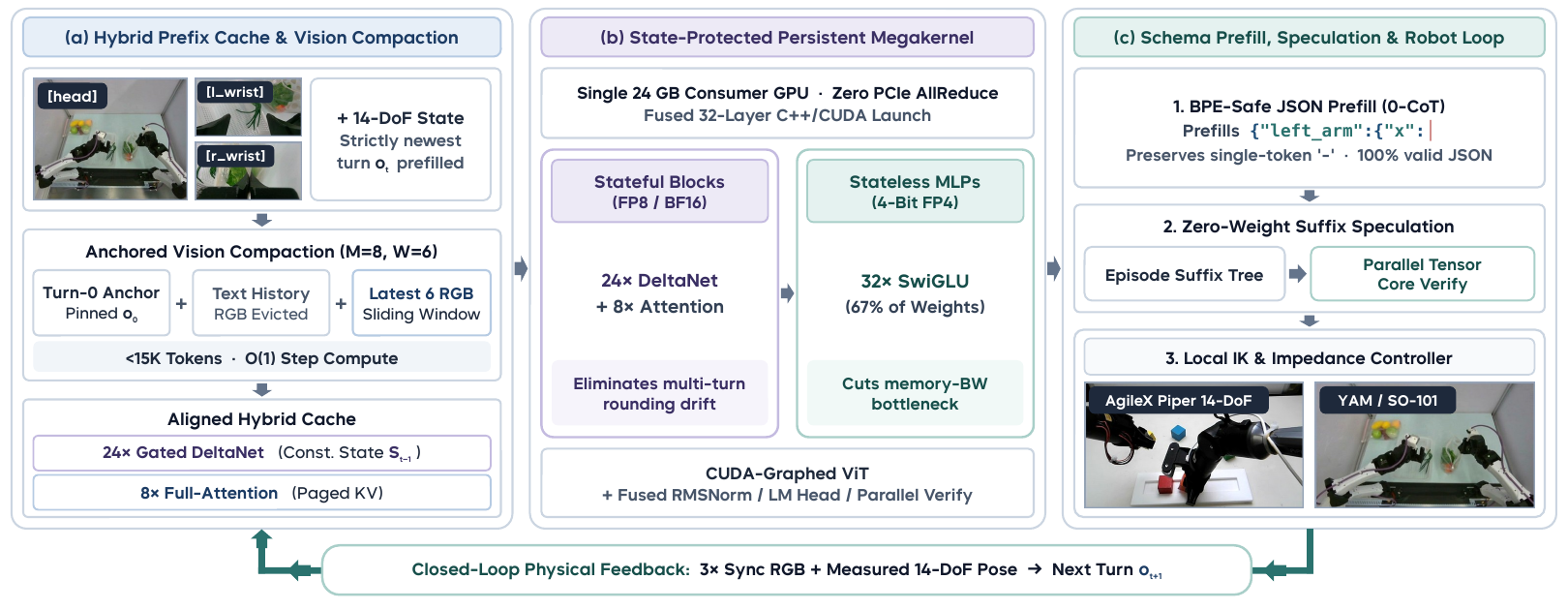}
    \caption{\textbf{Real-time single-GPU hybrid edge inference architecture and physical control loop.} \textbf{(a)} Constant-size recurrent Gated DeltaNet snapshots are aligned with paged full-attention KV blocks under anchored periodic vision compaction ($M=8, W=6$), enabling $O(1)$ per-step prefilling of strictly the newest camera turn $o_t$. \textbf{(b)} Stateful recurrent/attention blocks remain in FP8/BF16 while stateless SwiGLU MLPs (67\% of weights) use calibrated 4-bit FP4 inside a single fused persistent C++/CUDA megakernel. \textbf{(c)} BPE-safe JSON header prefilling and zero-weight suffix-tree speculation stream 14-DoF $\Delta\text{EEF}$ setpoints directly to physical robot controllers.}
    \label{fig:sec4-arch}
\end{figure*}

\section{Real-Time Edge Inference and Robot Deployment}
\label{sec:system}

Deploying a 9B multimodal foundation model directly inside a physical control loop on a single consumer GPU (NVIDIA GeForce RTX 5090D, 24\,GB GDDR7) requires overcoming three structural mismatches between autoregressive VLM serving and real-time robotics: quadratic $O(T^2)$ prefill growth across multi-camera turns, sequential memory-bandwidth bottlenecks during JSON token decoding, and cumulative rounding drift when quantizing hybrid linear-attention states. Co-designing our inference engine around the hybrid vision--Gated DeltaNet--attention architecture resolves all three bottlenecks on a single 24\,GB card (Figure~\ref{fig:sec4-arch}; empirical latency and closed-loop precision evaluations are presented in \S\ref{sec:exp-real}).

\subsection{Hybrid-Architecture Real-Time Inference Engine}
\label{sec:5090d}

\paragraph{\normalfont\textbf{Hybrid recurrent--KV prefix caching and anchored vision compaction.}}
On consumer workstations without NVLink peer-to-peer interconnect, multi-GPU tensor parallelism incurs PCIe host round-trips at every layer, making single-GPU in-process execution faster and far more efficient. Standard serving engines, however, disable prefix caching on hybrid linear-attention models because recurrent layers lack token-indexed KV tables, forcing $O(T^2)$ full-history recomputation as frames accumulate. We align constant-size recurrent state snapshots across the 24 Gated DeltaNet layers at exact turn boundaries with paged KV blocks across the 8 full-attention layers so each control turn prefills strictly the newest multi-camera observation. Over extended episodes ($40\text{--}180+$ turns), anchored periodic vision compaction retains the Turn-0 global scene anchor and a sliding window of the latest $W=6$ visual turns while compacting older turns into lightweight state-action text every $M=8$ steps, bounding active context below $15\text{K}$ tokens (Figure~\ref{fig:sec4-arch}a).

\paragraph{\normalfont\textbf{Schema-aligned prefilling and zero-weight speculative decoding.}}
Even in zero-CoT mode, autoregressively decoding $50\text{--}100$ JSON tokens is memory-bandwidth bound. Our engine first deterministically prefills the fixed JSON header up to the opening coordinate colon—stopping before trailing whitespace so single-token negative-sign BPE encoding remains intact—guaranteeing $100\%$ valid JSON structure. Because over $70\%$ of JSON keys and delimiters repeat across consecutive turns, an online episode suffix-tree drafter proposes multi-token spans with zero extra parameters and verifies them in a single parallel Tensor Core pass with exact mathematical equivalence (Figure~\ref{fig:sec4-arch}c).

\paragraph{\normalfont\textbf{State-protected mixed quantization and persistent megakernel fusion.}}
Uniform 4-bit quantization introduces small per-step rounding errors that accumulate inside recurrent Gated DeltaNet states over multi-turn rollouts, degrading closed-loop manipulation despite negligible single-step open-loop error (\S\ref{sec:exp-real}). We therefore keep stateful recurrent and attention blocks in FP8/BF16 while quantizing only stateless SwiGLU MLP projections ($67\%$ of parameters) to calibrated 4-bit FP4 alongside CUDA-graphed vision encoding. All 32 hybrid layers and parallel speculative verification are fused into a single persistent C++/CUDA megakernel launch residing within $7.8$\,GiB on one 24\,GB GPU (Figure~\ref{fig:sec4-arch}b).

\subsection{Physical Robot Deployment Architecture}
\label{sec:real-station}

Running in-process on a single consumer GPU allows a compact edge workstation to drive dual-arm AgileX Piper ($3\times 640\times 480$ synchronized RGB cameras, 14-DoF bimanual arms and grippers), dual-arm YAM ($3\times$ RealSense RGB cameras over dual $1$\,Mbps CAN buses), and single-arm SO-101 stations through the identical JSON $\Delta\text{EEF}$ interface used in simulation. Macro-setpoints streamed at $6\text{--}10$\,Hz are tracked by a high-rate impedance controller with gravity and Coulomb friction feedforward ($\le 3$\,mm median stopping error) and workspace reachability guards.

\FloatBarrier
\section{Empirical Evaluation}
\label{sec:experiments}

We evaluate \modelname{} (\modelnine{} and SPAR-27B) across closed-loop single-arm and dual-arm simulation suites (LIBERO, RoboDojo, RoboTwin~2.0, and CALVIN), 2 out-of-distribution (OOD) perturbation benchmarks (LIBERO-Plus and LIBERO-Pro), 16 general and embodied VLM benchmarks ($\sim$60K instances), and single-GPU RTX~5090D physical robot deployment to answer five questions:
\begin{enumerate}[leftmargin=1.6em, itemsep=2pt, topsep=2pt]
    \item \textbf{Native Control vs.\ Specialized Policies (\S\ref{sec:exp-libero}):} Can a compact 9B native RUA trained across the full foundation-model pipeline surpass proprietary VLMs, 27B RL-only RUAs, and specialized action-head VLAs across in-distribution, OOD, and multimodal benchmarks?
    \item \textbf{Internalizing System~2 into System~1 (\S\ref{sec:exp-think}):} Does full-lifecycle training eliminate the severe accuracy collapse of prior RUAs when test-time chain-of-thought reasoning is disabled (\texttt{0 CoT tokens}), and what form of training CoT drives this internalization?
    \item \textbf{Multi-Turn Credit Assignment \& Transfer (\S\ref{sec:exp-robodojo}):} How does FDPO compare against binary outcome RL and undiscounted progress RL under single-variable control on 14-DoF dual-arm manipulation, and does bimanual RL transfer zero-shot across embodiments?
    \item \textbf{Causal Stage Attribution (\S\ref{sec:exp-ablation}):} What are the isolated contributions of embodied CPT, kinematic curriculum annealing, VLM co-supervision, and multi-source SFT synergy?
    \item \textbf{Real-Time Edge Control \& Physical Deployment (\S\ref{sec:exp-real}):} Can \modelnine{} sustain sub-100\,ms to 176\,ms closed-loop control on one consumer GPU and exhibit autonomous error recovery on physical dual-arm hardware?
\end{enumerate}

\subsection{Experimental Setup}
\label{sec:exp-setup}

\paragraph{\normalfont\textbf{Embodied manipulation benchmarks.}}
All evaluations run closed-loop under official simulator protocols with zero external perception or motion-planning wrappers:
\begin{itemize}[leftmargin=1.5em, itemsep=2pt, topsep=2pt]
    \item \textbf{LIBERO-2000~\citep{liu2023libero}:} All four canonical suites (\texttt{Spatial}, \texttt{Object}, \texttt{Goal}, and multi-stage \texttt{Long}), evaluated over 50 episodes across 40 tasks (2,000 episodes per checkpoint, $T_{\max}=60$ macro turns).
    \item \textbf{OOD Robustness Suites:} (i) \emph{LIBERO-Plus~\citep{fei2026liberoplus}} evaluates a balanced stratified 7-axis subset of 1,400 episodes (200 episodes per perturbation across \texttt{background}, \texttt{robot}, \texttt{camera}, \texttt{language}, \texttt{noise}, \texttt{layout}, and \texttt{light}); all directly evaluated baselines (StarVLA-*, ABot-M0, Xiaomi-Robotics-0, PEAR-27B) and \modelname{} checkpoints run on this identical 1,400-episode split, whereas the cited $\pi_{0.5}$ reference follows Flex-$\pi$'s full official split with different per-axis weighting (Table~\ref{tab:libero-main}); and (ii) \emph{LIBERO-Pro~\citep{zhou2025liberopro}} evaluates 1,510 perturbed episodes at 10 episodes/task across the four OOD perturbation axes matching PEAR's protocol (\texttt{language}: 400, \texttt{object}: 370, \texttt{swap}: 380, and compositional \texttt{task}: 360; excluding the unperturbed \texttt{none} and \texttt{env} splits), reported as the official 4-perturbation macro-average~\citep{zhou2025liberopro,tang2026pear}.
    \item \textbf{RoboDojo Dual-Arm Manipulation~\citep{chen2026robodojo}:} 14-DoF dual-arm ARX manipulation (3 synchronized cameras: \texttt{head}, \texttt{left\_wrist}, \texttt{right\_wrist}) in Isaac Sim across two settings: (i) \emph{RoboDojo-2}, the 328-episode two-task benchmark (\texttt{Align Blocks} and \texttt{General Pickup}) following PEAR's original split spanning \texttt{layout\_set} $\in \{0, 1, 2\}$~\citep{tang2026pear}—because our RoboDojo training demonstrations and RL environments sample from \texttt{layout\_set} $\in \{1, 2\}$, we isolate the 109-episode \texttt{Unseen} subset (\texttt{layout\_set} $= 0$) for strictly zero-leakage cross-model comparison; and (ii) \emph{full RoboDojo}, the complete 54-task benchmark strictly on held-out \texttt{layout\_set} $= 0$ (\texttt{Strat-432}: 432 stratified episodes at 8 episodes/task for cross-model attribution, plus the full $\sim$2,100-episode \texttt{Full-2.1K} sweep reporting both overall success rate and active non-zero task count).
    \item \textbf{Additional Cross-Embodiment Suites:} (i) Dual-arm \emph{RoboTwin~2.0~\citep{chen2025robotwin2}} evaluated uniformly across all compared checkpoints on a 10-task diagnostic subset (\texttt{demo\_clean}, 10 episodes/task, 100 episodes total; distinct from the full 50-task clean/randomized leaderboard; exact task list in Appendix~\ref{app:eval-protocols}); and (ii) long-horizon sequential \emph{CALVIN~\citep{mees2022calvin}} evaluated on the in-domain \texttt{task\_D\_D} ($\text{D}\!\rightarrow\!\text{D}$) split over 100 five-task evaluation sequences (reporting average completed chain length out of 5; distinct from zero-shot $\text{ABC}\!\rightarrow\!\text{D}$). Complete split specifications are summarized in Appendix~\ref{app:eval-protocols}.
\end{itemize}

\paragraph{\normalfont\textbf{16-benchmark VLM retention suite and baselines.}}
Every major checkpoint is audited across 59,214 multimodal instances spanning four capability groups: General Text Reasoning (MMLU, CMMLU), General Visual Perception (CV-Bench, CountBenchQA, RefCOCOg), Embodied Spatial \& Physical Understanding (EmbSpatial, RoboSpatial, Cosmos, PhysBench, RoboVQA, ERQA, EgoPlan2), and 2D Robotic Pointing \& Affordance (RoboRefIt, RoboAfford, Where2Place, RefSpatial). We compare against: (i) proprietary frontier VLMs under the identical native JSON protocol (GPT-6 Astra~\citep{openai2026astra} and GPT-6.1 Sol~\citep{openai2026sol}, reported by~\citealt{tang2026pear}); (ii) six open-weight LIBERO VLA policies spanning discrete action tokens (StarVLA-FAST~\citep{ye2026starvla}), parallel MLP/L1 regression (StarVLA-OFT~\citep{ye2026starvla}), flow matching (StarVLA-GR00T~\citep{ye2026starvla}, $\pi_{0.5}$~\citep{black2025pi05}, Xiaomi-Robotics-0~\citep{cai2026xiaomi}), and diffusion manifolds (ABot-M0~\citep{yang2026abotm0}), complemented on our VLM retention audit by four industrial pre-trained and Mixture-of-Transformers (MoT) foundation VLA families (Xiaomi-Robotics-0 Pretrain~\citep{cai2026xiaomi}, Xiaomi-Robotics-1~\citep{team2026xiaomi}, LingBot-VLA v1/v2~\citep{wu2026pragmatic,wu2026lingbotvla2}, and HY-Embodied-0.5 $\rightarrow$ HY-VLA-0.5~\citep{tencent2026hyembodied05,zhang2026hy}); and (iii) open-weight 27B native RUA baselines including RL-only Qwen3.8-27B-PEAR~\citep{tang2026pear} (\texttt{xhigh} at $3.23\text{k}$ thinking tokens/turn and \texttt{low} at $0.86\text{k}$ tokens/turn) and SFT-trained OpenETA-27B (\texttt{ETA0-preview-27B} and \texttt{ETA0-preview-27B-1204};~\citealt{chen2026openeta}), evaluated faithfully under their official harnesses with native DFlash2 speculative decoding.

\subsection{Main Results on LIBERO and Out-of-Distribution Robustness}
\label{sec:exp-libero}

\begin{figure*}[t!]
    \centering
    \includegraphics[width=\textwidth]{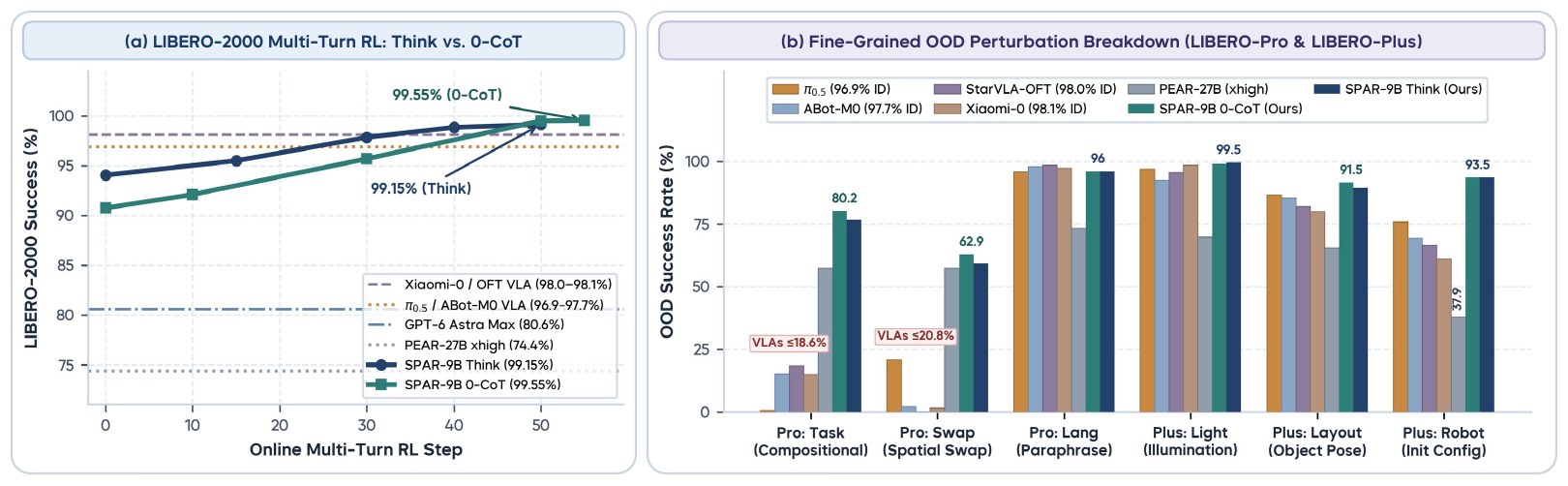}
    \caption{\textbf{Multi-turn RL scaling on LIBERO-2000 and fine-grained OOD robustness.} \textbf{(a)} KL-regularized online RL scales \modelnine{} monotonically from unified Co-SFT to 99.55\% (zero-CoT Fast) and 99.15\% (Think), surpassing specialized VLAs, GPT-6 Astra, and PEAR-27B. \textbf{(b)} Across six OOD perturbation axes on LIBERO-Pro and LIBERO-Plus, $97\text{--}98\%$ in-distribution VLAs collapse on compositional \texttt{Pro:Task} and spatial \texttt{Pro:Swap} shifts, whereas \modelnine{} sustains balanced performance across all perturbations.}
    \label{fig:rl-progression}
\end{figure*}

\begin{figure*}[t!]
    \centering
    \includegraphics[width=\textwidth]{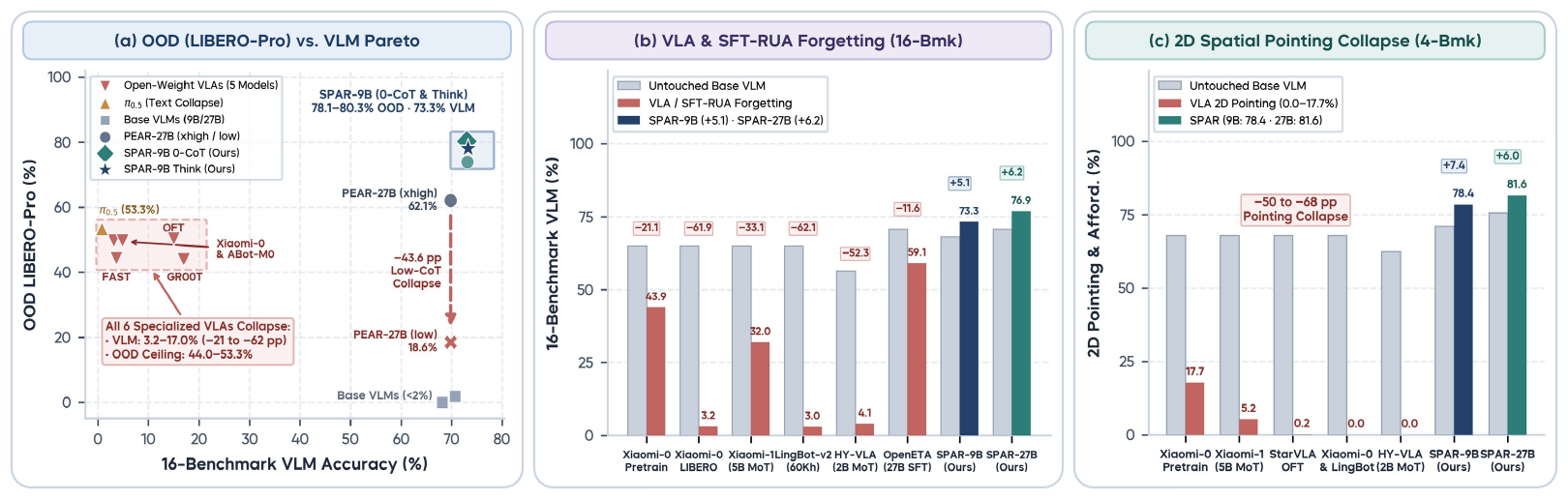}
    \caption{\textbf{OOD ceiling and catastrophic VLM forgetting across specialized VLAs, foundation VLAs, and SFT-only RUAs vs.\ \modelname{}.} \textbf{(a)} All six LIBERO-evaluated VLAs plateau below 53.3\% OOD accuracy and 17.0\% VLM retention, while RL-only PEAR-27B loses 43.6\,pp under reduced CoT. \textbf{(b--c)} Auditing large-scale pre-trained / MoT foundation VLAs ($20\text{K--}100\text{K}+$ hours) and SFT-only OpenETA-27B reveals severe VLM degradation and 2D pointing collapse, whereas \modelname{} strengthens multimodal grounding across both 9B and 27B scales.}
    \label{fig:vla-vlm-collapse}
\end{figure*}

Tables~\ref{tab:libero-main}--\ref{tab:vla-vlm-collapse} and Figures~\ref{fig:rl-progression}--\ref{fig:vla-vlm-collapse} summarize our main comparison across in-distribution manipulation, OOD perturbations, and multimodal retention. Three core conclusions emerge:

\paragraph{\normalfont\textbf{1. Full-lifecycle native control surpasses specialized action heads at 9B scale.}}
Without adding action-head parameters or external tools, \modelnine{} reaches 99.55\% overall success on LIBERO-2000 in zero-CoT \texttt{Fast} mode (1,991/2,000, including 100.0\% on \texttt{Spatial}, 100.0\% on \texttt{Object}, 99.8\% on \texttt{Goal}, and 98.4\% on \texttt{Long}) and 99.15\% in \texttt{Think} mode (1,983/2,000, 100.0\% on \texttt{Object}). Despite using $3\times$ fewer parameters, \modelnine{} outperforms RL-only PEAR-27B (\texttt{xhigh}, 74.4\%) by 25.15\,pp overall and by 45.20\,pp on multi-stage \texttt{LIBERO-Long} ($53.2\% \rightarrow 98.4\%$), while surpassing proprietary GPT-6 Astra Max (80.6\%) and all six open-weight VLA policies (91.65\%--98.10\%, as well as reported 97.9\% for unreleased Qwen-VLA~\citep{wang2026qwenvla}). Crucially, even \emph{prior} to online RL, our unified \modelnine{} Co-SFT checkpoint reaches 94.05\% (\texttt{Think}) and 90.75\% (\texttt{Fast}) on LIBERO-2000 alongside 73.09\% VLM accuracy—confirming that embodied CPT and replay-verified Co-SFT resolve the cold-start exploration bottleneck that limits RL-from-base RUAs.

\begin{table*}[t!]
    \setlength{\abovecaptionskip}{3pt}
    \setlength{\belowcaptionskip}{2pt}
    \caption{\textbf{Main comparison on LIBERO-2000, OOD robustness suites (LIBERO-Plus and LIBERO-Pro), and 16-benchmark VLM retention.} Both \texttt{Think} and zero-CoT \texttt{Fast} modes of \modelnine{} surpass proprietary frontier VLMs, 27B RL-only PEAR, and all six open-weight VLA policies across action-head families, breaking the 44.0--53.3\% VLA ceiling on LIBERO-Pro while improving general and embodied VLM accuracy.}
    \label{tab:libero-main}
    \centering
    \scriptsize
    \setlength{\tabcolsep}{4.6pt}
    \renewcommand{\arraystretch}{1.15}
    \resizebox{\textwidth}{!}{%
    \begin{tabular}{l c c cccc >{\columncolor{tblavgcol}}c cc c}
    \toprule
    \textbf{Model} & \textbf{Params} & \textbf{Action Head /} & \multicolumn{5}{c}{\textbf{Official LIBERO-2000 (\%)}} & \multicolumn{2}{c}{\textbf{OOD Robustness (\%)}} & \textbf{VLM} \\
    \cmidrule(lr){4-8} \cmidrule(lr){9-10}
     &  & \textbf{Reasoning Mode} & \textbf{Spatial} & \textbf{Object} & \textbf{Goal} & \textbf{Long} & \textbf{Average} & \textbf{LIBERO-Plus} & \textbf{LIBERO-Pro} & \textbf{16-Bmk} \\
    \midrule
    \rowcolor{tblgroup}
    \multicolumn{11}{l}{\textit{\textbf{Proprietary Frontier Vision-Language Models (Native CUA-Style Protocol, Reported by PEAR~\citep{tang2026pear})}}} \\
    GPT-6.1 Sol~\citep{openai2026sol} & Prop. & Medium & 22.8 & 69.2 & 58.2 & 42.2 & 48.1 & --- & --- & --- \\
    GPT-6 Astra~\citep{openai2026astra} & Prop. & Medium & 26.0 & 67.0 & 59.4 & 44.6 & 49.3 & --- & --- & --- \\
    GPT-6.1 Sol~\citep{openai2026sol} & Prop. & Max & 78.8 & 83.4 & 76.8 & 65.8 & 76.2 & --- & --- & --- \\
    GPT-6 Astra~\citep{openai2026astra} & Prop. & Max & 82.6 & 82.2 & 80.2 & 77.4 & 80.6 & --- & --- & --- \\
    \midrule
    \rowcolor{tblgroup}
    \multicolumn{11}{l}{\textit{\textbf{Open-Weight Vision-Language-Action (VLA) Policies (Supervised on In-Domain Demonstrations)}}} \\
    StarVLA-FAST~\citep{ye2026starvla} & 3B & FAST Action & 94.0 & 98.0 & 91.4 & 83.2 & 91.65 & 63.07 & 44.34 & 3.69$^\ddagger$ \\
    StarVLA-GR00T~\citep{ye2026starvla} & 3B+DiT & Flow DiT-B & 98.6 & 99.4 & 95.4 & 92.0 & 96.35 & 74.64 & 43.96 & 16.98$^\ddagger$ \\
    $\pi_{0.5}$~\citep{black2025pi05} & 3B+Exp. & Flow Expert & 98.8 & 98.2 & 98.0 & 92.4 & 96.90 & 85.70$^\dagger$ & 53.30 & Collapse$^\ddagger$ \\
    ABot-M0~\citep{yang2026abotm0} & 4B+DiT & DiT Manifold & 98.6 & 99.6 & 98.2 & 94.4 & 97.70 & 83.57 & 49.73 & 4.89$^\ddagger$ \\
    StarVLA-OFT~\citep{ye2026starvla} & 4B & Parallel MLP/L1 & 99.0 & \underline{99.8} & 98.8 & 94.4 & 98.00 & 80.79 & 50.29 & 15.05$^\ddagger$ \\
    Xiaomi-Robotics-0~\citep{cai2026xiaomi} & 4.7B & 16L Flow DiT & 98.4 & 99.6 & 98.6 & 95.8 & 98.10 & 82.07 & 49.67 & 3.16$^\ddagger$ \\
    \midrule
    \rowcolor{tblgroup}
    \multicolumn{11}{l}{\textit{\textbf{Open-Weight Native Robot-Use Agents (Zero Action Head, Zero External Harness)}}} \\
    Qwen3.5-9B Base (Fast Mode) & 9B & Non-Think (0 tok) & 0.6 & 0.0 & 0.0 & 0.0 & 0.15 & 0.00 & 0.00 & 68.16 \\
    Qwen3.8-27B Base~\citep{tang2026pear} & 27B & xhigh (CoT) & 1.2 & 1.8 & 2.8 & 0.4 & 1.6 & 1.57 & 1.89 & 70.67 \\
    Qwen3.8-27B-PEAR~\citep{tang2026pear} & 27B & low (0.86k tok) & 30.4 & 35.9 & 18.9 & 2.5 & 21.9 & 16.64 & 18.55 & 69.82 \\
    Qwen3.8-27B-PEAR~\citep{tang2026pear} & 27B & xhigh (3.23k tok) & 85.8 & 97.0 & 61.4 & 53.2 & 74.4 & 62.2 & 62.1 & 69.82 \\
    \midrule
    \rowcolor{tblgroup}
    \multicolumn{11}{l}{\textit{\textbf{\modelname{}: Full-Lifecycle Native Robot-Use Agents (Ours — CPT + Co-SFT + Multi-Turn RL, Zero Action Head, Zero External Harness)}}} \\
    \modelnine{} Co-SFT (Fast Mode) & 9B & Non-Think (0 tok) & 95.8 & 97.4 & 93.0 & 76.8 & 90.75 & 78.91 & 68.86 & \underline{73.09} \\
    \modelnine{} Co-SFT (Think Mode) & 9B & Think (CoT) & 97.4 & 98.4 & 92.2 & 88.2 & 94.05 & 81.21 & 73.95 & \underline{73.09} \\
    \rowcolor{tblours}
    \textbf{\modelnine{} (Ours, Fast Mode)} & \textbf{9B} & \textbf{Non-Think (0 tok)} & \textbf{100.0} & \textbf{100.0} & \textbf{99.8} & \textbf{98.4} & \textbf{99.55} & \underline{89.64} & \textbf{80.25} & 73.00 \\
    \rowcolor{tblours}
    \textbf{\modelnine{} (Ours, Think Mode)} & \textbf{9B} & \textbf{Think (CoT)} & \underline{99.4} & \textbf{100.0} & \underline{99.6} & \underline{97.6} & \underline{99.15} & \textbf{89.71} & \underline{78.11} & \textbf{73.25} \\
    \bottomrule
    \end{tabular}%
    }
    \vspace{2pt}
    \begin{minipage}{\textwidth}
    \scriptsize\color{black!75}
    LIBERO-Plus evaluates a balanced stratified 7-axis subset ($1{,}400$ episodes; 200 per perturbation across \texttt{background}, \texttt{robot}, \texttt{camera}, \texttt{language}, \texttt{noise}, \texttt{layout}, and \texttt{light}) identically across all directly evaluated baselines (StarVLA-*, ABot-M0, Xiaomi-Robotics-0, PEAR-27B) and \modelname{} checkpoints.
    LIBERO-Pro reports the official 4-perturbation OOD macro-average at 10 episodes/task matching PEAR's protocol ($1{,}510$ perturbed episodes: \texttt{language}\,400, \texttt{object}\,370, \texttt{swap}\,380, \texttt{task}\,360; excluding \texttt{none} and \texttt{env})~\citep{zhou2025liberopro,tang2026pear}.
    $^\dagger$\,$\pi_{0.5}$ LIBERO-Plus ($85.7\%$) is cited from Flex-$\pi$~\citep{yan2026flexpi} (Table~7, full official split with different per-axis weighting and corrected instructions; included for reference).
    $^\ddagger$\,Evaluated across 59,214 VLM samples; $\pi_{0.5}$ cannot emit autoregressive text (\texttt{Collapse}), while action-head fine-tuning without VLM co-supervision erodes multimodal and pointing capabilities (Table~\ref{tab:vla-vlm-collapse}). PEAR-27B reports its LIBERO checkpoint (69.82\% VLM); its separate Final/RoboDojo checkpoint scores 70.57\% (Tables~\ref{tab:robodojo-rl} and~\ref{tab:robodojo-fullscale}).
    \end{minipage}
\end{table*}

\paragraph{\normalfont\textbf{2. KL-anchored multi-turn RL refines closed-loop precision without multimodal forgetting.}}
As shown in Figure~\ref{fig:rl-progression}a, online multi-turn RL improves closed-loop accuracy monotonically from Co-SFT ($90.75\% \rightarrow 99.55\%$ Fast; $94.05\% \rightarrow 99.15\%$ Think), eliminating 95.1\% of residual Fast-mode Co-SFT failures (85.7\% in Think mode) while preserving—and in Think mode further lifting—16-benchmark VLM accuracy to 73.25\% (+5.09\,pp over Base; 73.00\% in Fast mode, +4.84\,pp). Training with FDPO converges even faster at intermediate checkpoints (97.50\% vs.\ 95.69\% at Step~30) and reaches a comparable 99.25\% peak (73.11\% VLM), confirming robustness across RL objectives. Beyond higher completion, online RL prunes hesitant micro-corrections near grasp and placement boundaries, compressing mean LIBERO-2000 episode length by 25.9\% ($57.5 \rightarrow 42.6$ turns from Step~10 to Step~50; 42.9 turns in Think mode) while retaining 100\% structured thought-to-action alignment.

\begin{table*}[t!]
    \setlength{\abovecaptionskip}{3pt}
    \setlength{\belowcaptionskip}{2pt}
    \caption{\textbf{Multimodal retention and catastrophic forgetting audit across 16 VLM benchmarks (59,214 samples).} Severe VLM degradation and 2D spatial pointing collapse persist across demonstration-tuned VLAs, industrial pre-trained / MoT foundation VLAs ($20\text{K--}100\text{K}+$ hours), and SFT-only native agents without VLM co-supervision (OpenETA-27B), whereas full-pipeline \modelname{} strengthens general, embodied, and 2D pointing capabilities across both 9B and 27B scales.}
    \label{tab:vla-vlm-collapse}
    \centering
    \scriptsize
    \setlength{\tabcolsep}{4.3pt}
    \renewcommand{\arraystretch}{1.13}
    \resizebox{\textwidth}{!}{%
    \begin{tabular}{l l l cccc >{\columncolor{tblavgcol}}c c}
    \toprule
    \textbf{Model} & \textbf{VLM Backbone} & \textbf{Action / Training Regime} & \textbf{Text} & \textbf{Gen.\ Vis.} & \textbf{Embodied} & \textbf{2D Point.} & \textbf{16-Bmk} & \textbf{$\Delta$ vs.} \\
     &  &  & \textbf{(2 Bmk)} & \textbf{(3 Bmk)} & \textbf{(7 Bmk)} & \textbf{(4 Bmk)} & \textbf{Avg (\%)} & \textbf{Base} \\
    \midrule
    \rowcolor{tblgroup}
    \multicolumn{9}{l}{\textit{\textbf{Untouched Base Vision-Language Model Anchors (Pre-VLA Reference Checkpoints)}}} \\
    Qwen2.5-VL-3B Base & Qwen2.5-VL-3B & Untouched Base VLM & 69.49 & 49.31 & 44.17 & 1.80 & 37.70 & $0.00$ \\
    Qwen3-VL-4B Base & Qwen3-VL-4B & Untouched Base VLM & 73.62 & 86.34 & 51.89 & 67.84 & 65.05 & $0.00$ \\
    HY-Embodied-0.5 Base~\citep{tencent2026hyembodied05} & HunYuan-MoT-2B & Embodied Foundation VLM & 31.94 & 81.58 & 49.02 & 62.40 & 56.34 & $0.00$ \\
    \midrule
    \rowcolor{tblgroup}
    \multicolumn{9}{l}{\textit{\textbf{In-Domain Demonstration-Supervised VLA Policies (LIBERO Action Heads Without VLM Co-Supervision)}}} \\
    StarVLA-FAST~\citep{ye2026starvla} & Qwen2.5-VL-3B & Discrete FAST Action Tokens & 25.46 & 0.01 & 1.15 & 0.00 & 3.69 & $-34.01$ \\
    StarVLA-GR00T~\citep{ye2026starvla} & Qwen2.5-VL-3B & Flow-Matching DiT-B Head & 54.00 & 3.68 & 21.69 & 0.21 & 16.98 & $-20.72$ \\
    StarVLA-OFT~\citep{ye2026starvla} & Qwen3-VL-4B & Parallel MLP / L1 Regression & 48.89 & 17.16 & 12.99 & 0.15 & 15.05 & $-50.00$ \\
    ABot-M0~\citep{yang2026abotm0} & Qwen3-VL-4B & Diffusion Action Manifold DiT & 24.23 & 0.00 & 4.24 & 0.00 & 4.89 & $-60.16$ \\
    \midrule
    \rowcolor{tblgroup}
    \multicolumn{9}{l}{\textit{\textbf{Large-Scale Pre-Trained \& MoT Industrial Foundation VLAs (Official Open-Weight Checkpoints, 20K--100K+ Hours)}}} \\
    Xiaomi-Robotics-0 (Pretrain)~\citep{cai2026xiaomi} & Qwen3-VL-4B & Stage-1 Pretrain + 16L Flow DiT & 54.22 & 73.83 & 43.16 & 17.73 & 43.94 & $-21.11$ \\
    Xiaomi-Robotics-0 (LIBERO)~\citep{cai2026xiaomi} & Qwen3-VL-4B & + Stage-2 LIBERO Fine-Tuning & 25.30 & 0.00 & 0.00 & 0.00 & 3.16 & $-61.89$ \\
    Xiaomi-Robotics-1 (XR-1)~\citep{team2026xiaomi} & Qwen3-VL-4B MoT & 100K+h UMI Pretrain + MoT & 24.73 & 67.78 & 33.97 & 5.24 & 31.97 & $-33.08$ \\
    LingBot-VLA-4B (v1)~\citep{wu2026pragmatic} & Qwen2.5-VL-3B & 20Kh 9-Robot Bimanual Flow & 24.34 & 0.00 & 1.50 & 0.00 & 3.70 & $-34.00$ \\
    LingBot-VLA-v2-6B~\citep{wu2026lingbotvla2} & Qwen3-VL-4B & 60Kh Pretrain + Depth Distill & 23.92 & 0.00 & 0.00 & 0.00 & 2.99 & $-62.06$ \\
    HY-VLA-0.5 (UMI)~\citep{zhang2026hy} & HunYuan-MoT-2B & MoT Embodied VLA Post-Train & 24.85 & 0.00 & 2.21 & 0.00 & 4.07 & $-52.27$ \\
    \midrule
    \rowcolor{tblgroup}
    \multicolumn{9}{l}{\textit{\textbf{Open-Weight Native Robot-Use Agents (Zero Action Head, Native Token Space)}}} \\
    Qwen3.8-27B Base & Qwen3.8-27B & Untrained Base VLM & 79.38 & 90.32 & 56.97 & 75.57 & 70.67 & $0.00$ \\
    OpenETA-27B (preview)~\citep{chen2026openeta} & Qwen3.8-27B & Embodied SFT (0\% VLM Replay) & 80.15 & 75.78 & 54.88 & 56.49 & 62.36 & $-8.31$ \\
    OpenETA-27B-1204~\citep{chen2026openeta} & Qwen3.8-27B & +1.6K XML SFT (0\% VLM Replay) & 79.35 & 68.72 & 50.74 & 56.39 & 59.10 & $-11.57$ \\
    Qwen3.8-27B-PEAR (Final)~\citep{tang2026pear} & Qwen3.8-27B & RL-Only (No CPT, No SFT) & 79.63 & 90.08 & 57.10 & 74.97 & 70.57 & $-0.10$ \\
    Qwen3.5-9B Base & Qwen3.5-9B & Untrained Base VLM & 74.62 & 87.96 & 56.22 & 70.98 & 68.16 & $0.00$ \\
    \rowcolor{tblours}
    \textbf{\modelnine{} Co-SFT (Ours)} & \textbf{Qwen3.5-9B} & \textbf{$\sim$45B Joint CPT + VLM Co-SFT} & 78.97 & 88.93 & 61.86 & 77.90 & 73.09 & $+4.93$ \\
    \rowcolor{tblours}
    \textbf{\modelnine{} (Ours, Fast 0-CoT)} & \textbf{Qwen3.5-9B} & \textbf{Full Pipeline + Multi-Turn RL} & 78.95 & 88.73 & 61.75 & 77.94 & 73.00 & $+4.84$ \\
    \rowcolor{tblours}
    \textbf{\modelnine{} (Ours, Think)} & \textbf{Qwen3.5-9B} & \textbf{Full Pipeline + Multi-Turn RL} & 78.98 & 88.67 & 62.06 & 78.38 & 73.25 & $+5.09$ \\
    \rowcolor{tblours}
    \textbf{SPAR-27B Co-SFT (Ours)} & \textbf{Qwen3.8-27B} & \textbf{$\sim$45B Joint CPT + VLM Co-SFT} & \underline{84.48} & \underline{90.64} & \textbf{66.36} & \underline{81.01} & \underline{76.84} & \underline{$+6.17$} \\
    \rowcolor{tblours}
    \textbf{SPAR-27B (Ours, Post-RL)} & \textbf{Qwen3.8-27B} & \textbf{Full Pipeline + Multi-Turn RL} & \textbf{84.51} & \textbf{90.69} & \underline{66.03} & \textbf{81.59} & \textbf{76.85} & \textbf{+6.18} \\
    \bottomrule
    \end{tabular}%
    }
    \vspace{2pt}
    \begin{minipage}{\textwidth}
    \scriptsize\color{black!75}
    Capability groups match Table~\ref{tab:vlm-16bmk}. $\Delta$ vs.\ Base compares each model against its untouched base VLM (\texttt{Qwen2.5-VL-3B}, \texttt{Qwen3-VL-4B}, \texttt{HY-Embodied-0.5}, \texttt{Qwen3.8-27B}, or \texttt{Qwen3.5-9B}) under the matched evaluation harness. On the identical \texttt{Qwen3.8-27B} backbone, SPAR-27B gains $+6.18$\,pp over Base (zero post-RL drift, $76.84\% \rightarrow 76.85\%$), surpassing PEAR-27B (Final) by $+6.28$\,pp and OpenETA-27B-1204 by $+17.75$\,pp (winning 16/16 individual benchmarks).
    \end{minipage}
\end{table*}

\paragraph{\normalfont\textbf{3. Action-head VLAs—including 100K-hour and MoT foundation models—suffer from spatial memorization and 2D pointing collapse.}}
Comparing all six VLA families on OOD perturbations (Table~\ref{tab:libero-main}, Figures~\ref{fig:rl-progression}b and \ref{fig:vla-vlm-collapse}a) reveals that near-98\% in-distribution saturation masks severe brittle memorization: every VLA hits a 44.0\%--53.3\% ceiling on LIBERO-Pro, plunging to 0.0\%--20.8\% when target object positions are swapped (\texttt{Pro:Swap}: 0.0\% StarVLA-OFT/GR00T, 1.6\% Xiaomi-Robotics-0, 2.1\% ABot-M0) and 0.8\%--18.6\% under compositional instruction re-specification (\texttt{Pro:Task}). Because continuous regression and flow heads map visual patch coordinates directly into open-loop trajectory chunks without semantic grounding, swapping object locations triggers memorized trajectories toward training coordinates.

Even more revealing is our multimodal audit across ten open-weight VLA backbones (Table~\ref{tab:vla-vlm-collapse}, Figure~\ref{fig:vla-vlm-collapse}b--c), which tests whether VLM forgetting disappears under industrial-scale robot pre-training ($20\text{K--}100\text{K}+$ hours) or Mixture-of-Transformers (MoT) parameter isolation:
\begin{itemize}[leftmargin=1.5em, itemsep=1.5pt, topsep=2pt]
    \item \emph{Progressive two-stage erosion:} On Xiaomi-Robotics-0~\citep{cai2026xiaomi} (Qwen3-VL-4B base, 65.05\%), Stage-1 VLA pre-training already lowers VLM accuracy to 43.94\% (2D pointing $67.84\% \rightarrow 17.73\%$), and Stage-2 LIBERO fine-tuning collapses the backbone to 3.16\% ($0.00\%$ across all 14 visual benchmarks), mirroring ABot-M0 (4.89\%), StarVLA-FAST (3.69\%), StarVLA-OFT (15.05\%), and StarVLA-GR00T (16.98\%).
    \item \emph{Scale and MoT decoupling alone do not preserve spatial pointing:} Despite 20K--60K hours of bimanual pre-training, LingBot-VLA v1 and v2~\citep{wu2026pragmatic,wu2026lingbotvla2} drop to 3.70\% and 2.99\%. Even MoT architectures that isolate action experts—Xiaomi-Robotics-1 (5B MoT, 100K+ hours UMI;~\citealt{team2026xiaomi}) and HY-VLA-0.5~\citep{zhang2026hy}—fall to 31.97\% ($-33.08$\,pp) and 4.07\% ($-52.27$\,pp), with 2D spatial pointing collapsing to 5.24\% and 0.00\%. Without autoregressive language and pointing co-supervision, continuous action gradients reshape shared vision-language representations and destroy pixel-level grounding.
    \item \emph{SFT-only native agents without VLM co-training also forget—and remain $43\text{--}85\times$ slower:} Evaluating OpenETA-27B~\citep{chen2026openeta}—which fine-tunes Qwen3.8-27B on embodied trajectories with 0\% general VQA replay—confirms monotonic VLM forgetting (Table~\ref{tab:vla-vlm-collapse}): \texttt{ETA0-preview-27B} drops to 62.36\% ($-8.31$\,pp vs.\ base; 2D pointing 56.49\%), and continuing XML SFT (\texttt{ETA0-preview-\allowbreak 27B-1204}) degrades further to 59.10\% ($-11.57$\,pp), trailing 3$\times$-smaller \modelnine{} by 13.9--14.2\,pp and same-size SPAR-27B (76.85\%) by 17.75\,pp across all 16/16 tasks. In a matched 8$\times$H100 LIBERO-400 active-time evaluation using OpenETA's official harness with native DFlash2 3$\times$ speculative decoding, \texttt{ETA0-preview-27B-1204} (400/400) reaches 81.00\% only under an unrestricted 10,000-tick horizon with ground-truth metric-depth queries—falling to 32.25\% under standard LIBERO step limits—while averaging 834.0\,s (13.9\,min, 33.5K tokens) per episode (\texttt{ETA0-preview-27B}, $n\!=\!125$: 72.80\% open / 23.20\% standard, 1,665.4\,s / 27.8\,min, 159K tokens), versus 19.6\,s (1.3K tokens, $42.6\text{--}85.1\times$ faster) and 99.55\% standard-budget accuracy for 0-CoT \modelnine{}. Even retaining its open-horizon and depth privileges, \texttt{ETA0-preview-27B-1204} trails \modelnine{} on LIBERO-Plus ($n\!=\!522$: 74.52\% open / 28.93\% std vs.\ 89.64\%) and OOD LIBERO-Pro ($n\!=\!623$: 79.71\% open / 34.86\% std vs.\ 80.25\%), and scores 0.59\% ($n\!=\!340$, 1/54 active tasks, 18.8\,min/ep) on zero-shot dual-arm RoboDojo.
\end{itemize}
\noindent In contrast, keeping action generation in native token space under joint robot--VLM pre-training and co-SFT avoids both spatial layout memorization and 2D pointing collapse (Tables~\ref{tab:libero-main}--\ref{tab:vla-vlm-collapse}).

\FloatBarrier
\subsection{Internalizing System~2 into System~1: CoT Design and Zero-CoT Control}
\label{sec:exp-think}

\begin{figure*}[t!]
    \centering
    \setlength{\abovecaptionskip}{3pt}
    \setlength{\belowcaptionskip}{-3pt}
    \includegraphics[width=0.92\textwidth]{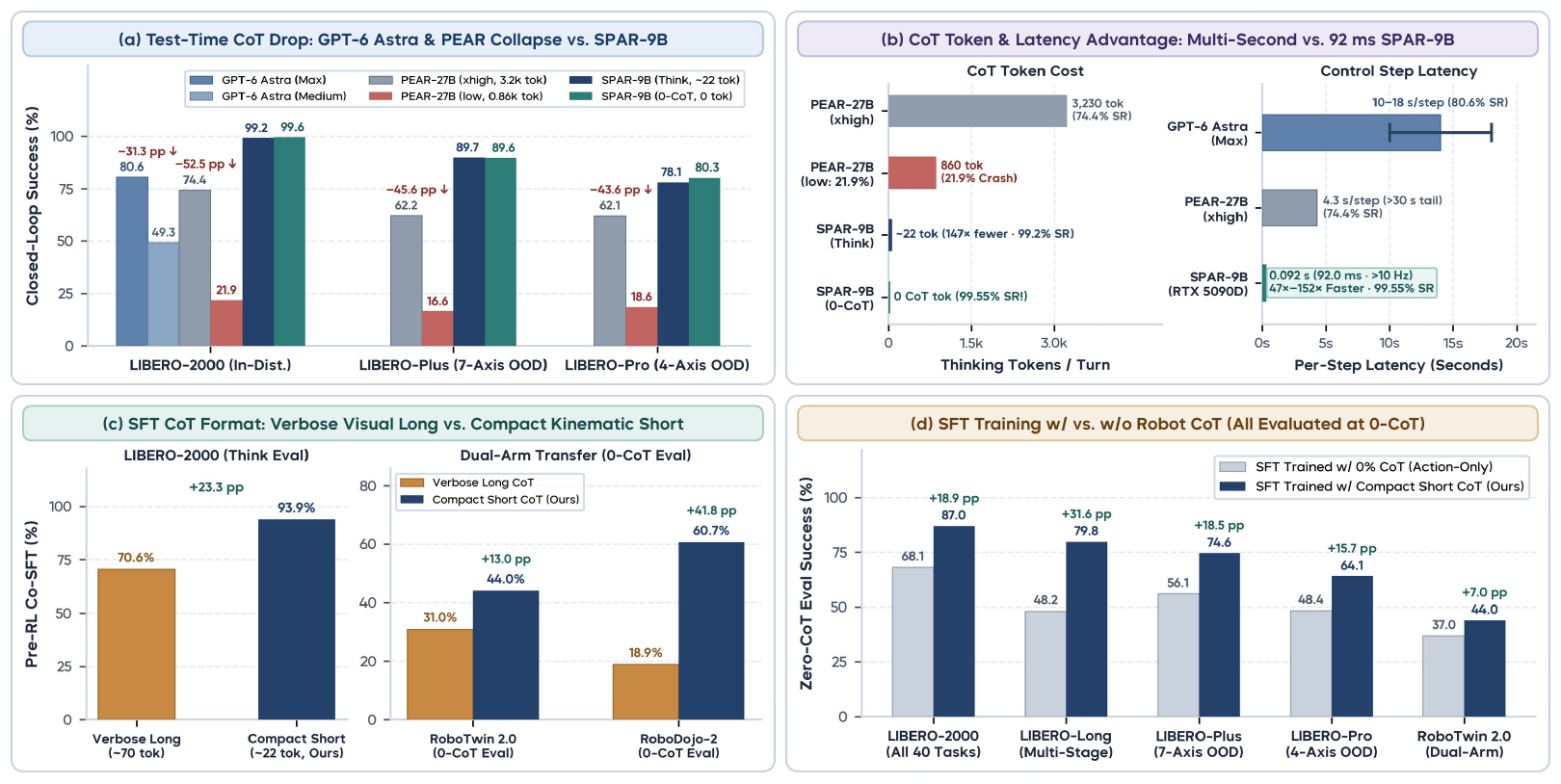}
    \caption{\textbf{Test-time CoT sensitivity, latency cost, and SFT reasoning format design.} \textbf{(a--b)} Reducing test-time reasoning causes 31--53\,pp accuracy collapse in GPT-6 Astra and PEAR-27B while full budgets incur multi-second latency; \modelnine{} achieves 99.55\% LIBERO and 80.25\% LIBERO-Pro at 0 CoT tokens (92.0\,ms/step on one RTX~5090D). \textbf{(c--d)} Under controlled 7-suite Co-SFT, compact kinematic short CoT ($\sim$22 tok/turn) outperforms both verbose visual prose ($\sim$70 tok/turn) and 0\% CoT training across Think and zero-CoT evaluations.}
    \label{fig:cot-ablation}
\end{figure*}

Prior native RUAs rely heavily on multi-thousand-token test-time scratchpads because unadapted backbones must re-derive hand--eye coordinate transforms in text at every turn. Lowering GPT-6 Astra from \texttt{Max} to \texttt{Medium} effort drops LIBERO success by 31.3\,pp ($80.6\% \rightarrow 49.3\%$), while switching PEAR-27B from \texttt{xhigh} ($3.23\text{k}$ tok/turn) to \texttt{low} ($0.86\text{k}$ tok/turn) collapses performance by 43.6--52.5\,pp across LIBERO-2000 ($74.4\% \rightarrow 21.9\%$), LIBERO-Plus, and LIBERO-Pro (Figure~\ref{fig:cot-ablation}a--b).

In contrast, disabling test-time thinking entirely in \modelnine{} (\texttt{0 CoT tokens}, emitting JSON directly after \texttt{<think>\textbackslash n\textbackslash n</think>}) fully internalizes spatial control: zero-CoT \texttt{Fast} mode \emph{outperforms} \texttt{Think} mode on LIBERO-2000 (99.55\% vs.\ 99.15\%) and LIBERO-Pro (80.25\% vs.\ 78.11\%, +2.14\,pp), while matching \texttt{Think} within 0.07\,pp on visual/physical OOD LIBERO-Plus (89.64\% vs.\ 89.71\%). Notably, on 3-camera 14-DoF RoboDojo-2 (60--180 turns/episode; Table~\ref{tab:cot-ablation}), zero-CoT execution also \emph{outperforms} \texttt{Think} by 9.76\,pp (60.67\% vs.\ 50.91\%), as omitting per-turn text prevents context dilution across long multi-camera histories.

\begin{table*}[t!]
    \setlength{\abovecaptionskip}{3pt}
    \setlength{\belowcaptionskip}{2pt}
    \caption{\textbf{Controlled comparison of three Chain-of-Thought (CoT) supervision formats under the identical 7-suite Co-SFT recipe.} Verbose visual prose dilutes action gradients and degrades both modes, omitting robot CoT sacrifices long-horizon OOD generalization, and Compact Kinematic Short CoT ($\sim$22 tokens/turn) achieves the strongest accuracy across both Think and zero-CoT evaluations.}
    \label{tab:cot-ablation}
    \centering
    \scriptsize
    \setlength{\tabcolsep}{4.0pt}
    \renewcommand{\arraystretch}{1.10}
    \resizebox{\textwidth}{!}{%
    \begin{tabular}{l c ccc ccc ccc c}
    \toprule
    \textbf{Robot CoT Regime} & \textbf{Avg CoT} & \multicolumn{3}{c}{\textbf{Think Mode (\%)}} & \multicolumn{3}{c}{\textbf{Non-Think (0-CoT, \%)}} & \textbf{RoboTwin} & \textbf{CALVIN} & \textbf{Dojo-2} & \textbf{16-Bmk} \\
    \cmidrule(lr){3-5} \cmidrule(lr){6-8}
    \textbf{(Controlled 7-Suite Co-SFT)} & \textbf{Length} & \textbf{LIBERO} & \textbf{Plus} & \textbf{Pro} & \textbf{LIBERO} & \textbf{Plus} & \textbf{Pro} & \textbf{2.0 (\%)} & \textbf{(Len)} & \textbf{NT (\%)} & \textbf{VLM (\%)} \\
    \midrule
    Verbose Visual Long CoT & $\sim$70 tok & 70.60 & 57.86 & 56.64 & 80.10 & 66.00 & 60.15 & 31.00 & 1.31 & 18.90 & \textbf{72.46} \\
    0\% Robot CoT (Action-Only NT) & 0 tok & N/A & N/A & N/A & 68.12 & 56.14 & 48.41 & 37.00 & 1.24 & 44.21 & 71.57 \\
    \rowcolor{tblours}
    \textbf{Compact Kinematic Short CoT (Ours)} & \textbf{$\sim$22 tok} & \textbf{93.90} & \textbf{80.29} & \textbf{68.09} & \textbf{87.00} & \textbf{74.64} & \textbf{64.12} & \textbf{44.00} & \textbf{1.58} & \textbf{60.67} & 71.93 \\
    \bottomrule
    \end{tabular}%
    }
    \vspace{2pt}
    \begin{minipage}{\textwidth}
    \scriptsize\color{black!75}
    All three models start from the identical continual pre-training backbone and train on the same 12-task RoboDojo + 6-suite + VLM mixture, differing strictly in robot-turn \texttt{<think>} targets (\texttt{N/A}: trained strictly without \texttt{<think>} tokens; suite splits follow \S\ref{sec:exp-setup}).
    \end{minipage}
    \vspace{2pt}
    \begin{tcolorbox}[colback=white, colframe=black!18, colbacktitle=tblgroup, coltitle=black!88, boxrule=0.55pt, arc=3pt, left=6pt, right=6pt, top=3pt, bottom=3pt, title={\footnotesize\sffamily\bfseries Verbatim Single-Turn Comparison (LIBERO-Object: \textit{``pick up the ketchup and place it in the basket''}, Turn~4/17)}]
    \scriptsize\raggedright
    \textbf{\textcolor[HTML]{8C5A1C}{1.\ Verbose Visual Long CoT ($\sim$70 tok/turn — qualitative prose without metric step sizes):}}\\
    \texttt{<think>} I begin lowering for the ketchup grasp by bringing my open fingers toward the cap before transporting the bottle. In agentview, my gripper is high over the ketchup, and in the wrist view the cap remains slightly left of center. I lower my arm with a smaller negative y shift and a slight negative x correction, keeping my gripper open. \texttt{</think>}\\[1.5pt]
    \textbf{\textcolor[HTML]{1E293B}{2.\ Compact Kinematic Short CoT (Ours, $\sim$22 tok/turn — exact stage + metric $\Delta\text{EEF}$ anchor):}}\\
    \texttt{<think>} Stage: approach target (4/17). arm large move right/down (-0.2,-2.0,-6.9), keep gripper open. \texttt{</think>}\\[1.5pt]
    \textbf{\textcolor[HTML]{1E605C}{3.\ Zero-CoT Non-Think (0 tok/turn — internalized System~1 execution; shared JSON action output):}}\\
    \texttt{<think>\textbackslash n\textbackslash n</think>} \quad \texttt{\{"arm": \{"x": -0.2, "y": -2, "z": -6.9, "roll": 0, "pitch": 0, "yaw": 0\}, "gripper": \{"width": 0\}\}}
    \end{tcolorbox}
    \vspace{-4pt}
\end{table*}

\paragraph{\normalfont\textbf{Why compact kinematic CoT acts as an effective training scaffold.}}
Table~\ref{tab:cot-ablation} and Figure~\ref{fig:cot-ablation}c--d isolate how reasoning format during Co-SFT shapes downstream control under identical data mixtures (multi-turn visual trajectories in Appendix~\ref{app:cot-gallery}):
\begin{enumerate}[leftmargin=1.6em, itemsep=1.5pt, topsep=2pt]
    \item \textbf{Verbose visual prose dilutes action supervision:} Supervising 3--4 qualitative descriptive sentences per turn ($\sim$70 tokens/turn) preserves general prose VLM accuracy (72.46\%) but overwhelms low-token JSON coordinate gradients and lacks metric step magnitudes, inducing target-approach hesitation (failed episodes average 119.7 turns) and trailing across every robotic benchmark (70.60\% Think LIBERO-2000, 18.90\% RoboDojo-2). Tellingly, disabling its prose thinking at test time \emph{improves} LIBERO-2000 by +9.5\,pp (80.10\%) and OOD accuracy by +3.5--8.1\,pp, confirming that verbose qualitative prose actively degrades closed-loop execution.
    \item \textbf{Omitting CoT entirely sacrifices long-horizon task structure:} Training with 0\% robot CoT preserves VLM accuracy (71.57\%) and reactive bimanual control (44.21\% RoboDojo-2), but drops zero-CoT generalization by 15.7--18.9\,pp across LIBERO-2000 (68.12\%, with \texttt{LIBERO-Long} falling 31.6\,pp to 48.20\%), LIBERO-Plus (56.14\%), and LIBERO-Pro (48.41\%).
    \item \textbf{Compact kinematic CoT internalizes phase and metric structure into weights:} Deterministic $\sim$22-token thoughts anchored to task stage, metric $\Delta\text{EEF}$ direction/magnitude, and gripper transitions avoid gradient dilution while structuring intermediate representations—improving even \emph{zero-CoT} test-time execution across all five benchmarks (87.00\% LIBERO, 60.67\% RoboDojo-2).
\end{enumerate}

\FloatBarrier
\subsection{Dual-Arm Manipulation and Controlled RL on RoboDojo}
\label{sec:exp-robodojo}

To isolate RL credit assignment under strict single-variable control, Binary RL (DAPO), undiscounted Progress RL (Neso), and FDPO start from the exact same intermediate zero-CoT Co-SFT checkpoint (51.83\% on RoboDojo-2, 55.05\% unseen layouts) and train on the same 7-task bimanual pool (\texttt{Align Blocks}, \texttt{General Pickup}, \texttt{Swap Blocks}, \texttt{Cover Blocks}, \texttt{Stack Blocks}, \texttt{Stack Bowls}, and \texttt{Put Bottles}) with 0\% LIBERO/VLM replay across 128 parallel Isaac Sim environments ($G=8, \beta_{\text{KL}}=0.01$). Evaluating at matched gradient updates (Step~30) and within a matched $\le 11.4$\,h compute budget (Figure~\ref{fig:robodojo-rl}, Table~\ref{tab:robodojo-rl}) highlights three mechanisms:

\begin{figure*}[t!]
    \centering
    \includegraphics[width=\textwidth]{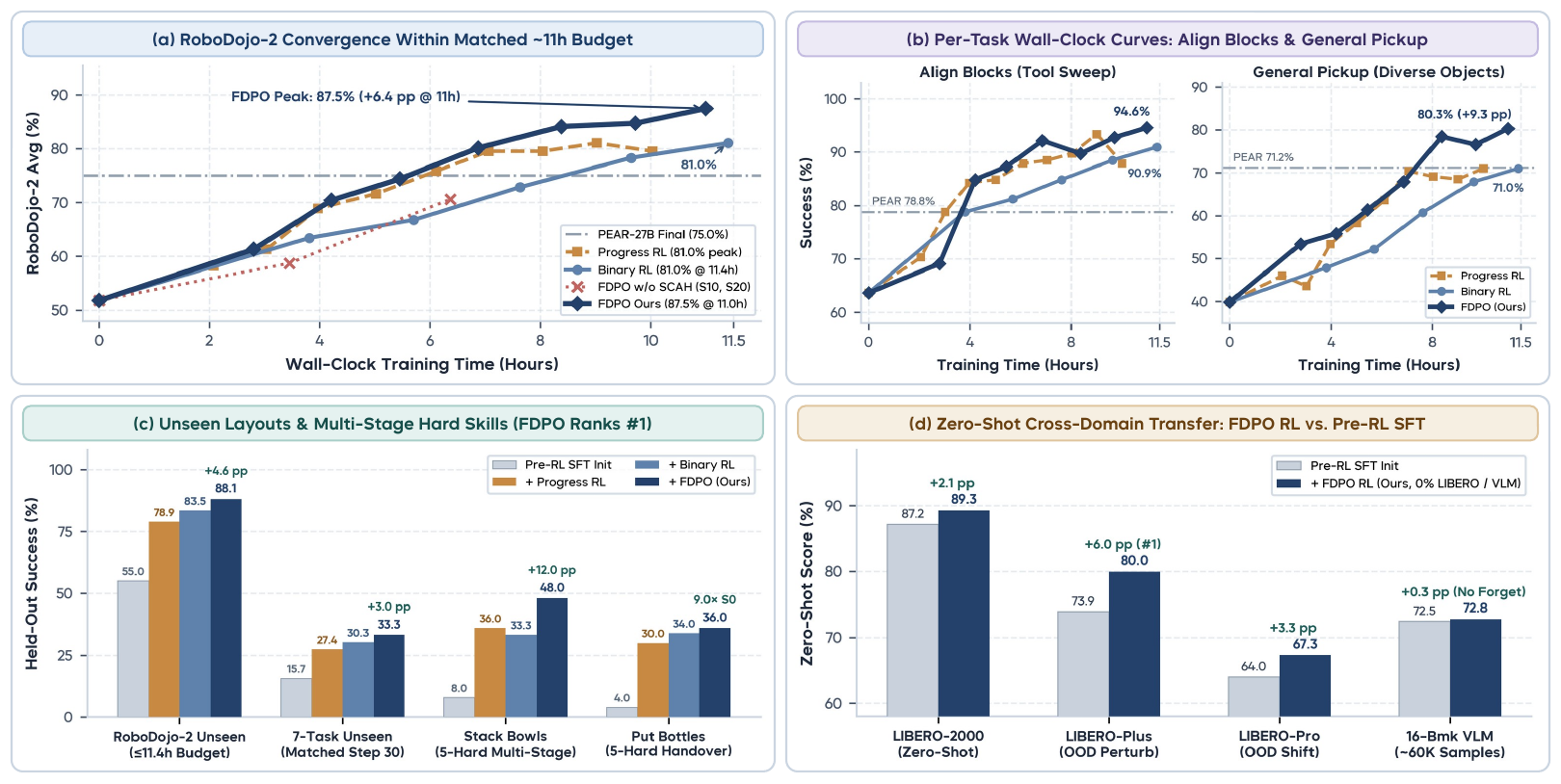}
    \caption{\textbf{Controlled comparison of Binary RL (DAPO), Progress RL (Neso), and FDPO on 14-DoF dual-arm RoboDojo.} \textbf{(a--b)} From the identical zero-CoT SFT checkpoint across 7 bimanual tasks ($0\%$ LIBERO/VLM replay), FDPO reaches 87.46\% on RoboDojo-2 within 11.0\,h (+6.4\,pp over both baselines, +9.3\,pp on \texttt{General Pickup}), whereas ablating SCAH slows convergence. \textbf{(c--d)} FDPO leads across unseen layouts and multi-stage hard skills while transferring positively zero-shot to single-arm LIBERO, OOD suites, and 16-benchmark VLM.}
    \label{fig:robodojo-rl}
\end{figure*}

\begin{table*}[t!]
    \setlength{\abovecaptionskip}{3pt}
    \setlength{\belowcaptionskip}{2pt}
    \caption{\textbf{Controlled dual-arm RoboDojo RL under matched 30-step updates and a matched $\sim\!11$\,h compute budget.} Starting from the identical zero-CoT Co-SFT checkpoint across 7 bimanual tasks with 0\% LIBERO/VLM replay, FDPO leads both Binary RL and Progress RL at matched Step~30 and sweeps all benchmarks within $\le 11.4$\,h.}
    \label{tab:robodojo-rl}
    \centering
    \scriptsize
    \setlength{\tabcolsep}{5.2pt}
    \renewcommand{\arraystretch}{1.12}
    \resizebox{\textwidth}{!}{%
    \begin{tabular}{l c c cccc cc c}
    \toprule
    \textbf{Method \& Checkpoint} & \textbf{Params} & \textbf{Wall-Clock} & \multicolumn{4}{c}{\textbf{RoboDojo-2 (\%)}} & \multicolumn{2}{c}{\textbf{Multi-Stage \& Unseen (\%)}} & \textbf{16-Bmk} \\
    \cmidrule(lr){4-7} \cmidrule(lr){8-9}
     & \textbf{\& Mode} & \textbf{Time} & \textbf{Align} & \textbf{Pickup} & \textbf{Overall} & \textbf{Unseen$^\dagger$} & \textbf{7-Task} & \textbf{5-Hard} & \textbf{VLM (\%)} \\
    \midrule
    Qwen3.8-27B-PEAR (Final)~\citep{tang2026pear} & 27B (xhigh) & --- & 78.8 & 71.2 & 75.0 & 70.64$^\star$ & 19.7 & 1.00 & 70.57 \\
    \midrule
    Pre-RL SFT Init & 9B (0-CoT) & 0.0\,h & 63.64 & 39.88 & 51.83 & 55.05 & 15.7 & 3.50 & 72.46 \\
    + Progress RL (Neso, Step 30) & 9B (0-CoT) & 6.1\,h & 87.88 & 63.58 & 75.84 & 74.31 & 27.4 & 6.15 & \underline{72.59} \\
    + Binary RL (DAPO, Step 30) & 9B (0-CoT) & 11.4\,h & \underline{90.91} & 70.99 & 81.04 & 83.49 & \underline{30.3} & 12.17 & 72.53 \\
    \rowcolor{tblours}
    + FDPO (Ours, Step 30) & 9B (0-CoT) & \textbf{8.4\,h} & 89.70 & \underline{78.40} & \underline{84.10} & \underline{84.40} & \textbf{33.3} & \underline{14.47} & 72.44 \\
    \rowcolor{tblours}
    \textbf{+ FDPO (Ours, Step 40)} & \textbf{9B (0-CoT)} & \textbf{11.0\,h} & \textbf{94.55} & \textbf{80.25} & \textbf{87.46} & \textbf{88.07} & 25.8 & \textbf{16.00} & \textbf{72.75} \\
    \bottomrule
    \end{tabular}%
    }
    \vspace{2pt}
    \begin{minipage}{\textwidth}
    \scriptsize\color{black!75}
    $^\star$\,PEAR-27B RoboDojo-2 overall scores follow~\citet{tang2026pear}; direct evaluation of the released PEAR-27B Final checkpoint under our exact suite splits yields 71.04\% overall and 70.64\% on the 109 held-out \texttt{layout\_set}\,$=\!0$ episodes, alongside 19.7\% on \texttt{7-Task}, 1.00\% on \texttt{5-Hard}, and 70.57\% on 16-benchmark VLM (vs.\ 69.82\% for PEAR's separate LIBERO checkpoint in Table~\ref{tab:libero-main}).
    $^\dagger$\,RoboDojo-2 \texttt{Overall} (328 eps) follows PEAR's original split spanning \texttt{layout\_set}\,$\in\!\{0,1,2\}$; because our Co-SFT demonstrations and RL environments use \texttt{layout\_set}\,$\in\!\{1,2\}$, \texttt{Unseen} isolates the 109 strictly held-out \texttt{layout\_set}\,$=\!0$ episodes for zero-leakage cross-model comparison (as do \texttt{7-Task} and \texttt{5-Hard}).
    \end{minipage}
\end{table*}

\begin{itemize}[leftmargin=1.5em, itemsep=2pt, topsep=2pt]
    \item \textbf{Faster convergence and higher bimanual ceiling:} At matched Step~30, FDPO reaches 84.10\% in 8.4\,h—outperforming Binary RL (81.04\% in 11.4\,h) in 26\% less wall-clock time and Progress RL (75.84\% in 6.1\,h) by 8.26\,pp; Binary RL requires nearly $2\times$ longer (16.5\,h) to cross 84\%. Within the $\le 11.4$\,h budget, FDPO (Step~40, 11.0\,h) climbs to 87.46\% overall (94.55\% \texttt{Align}, 80.25\% \texttt{Pickup}), outperforming both baselines by 6.42\,pp overall (+9.26\,pp on diverse-object \texttt{Pickup}), exceeding PEAR-27B (\texttt{xhigh}, 75.0\%) by 12.46\,pp at $1/3$ the parameter size and 0 CoT tokens, and even edging out Binary RL's extended 18.4\,h 50-step peak (86.59\%). Removing SCAH inflates mean rollout length from 28.0 to 55.2 turns ($2.16\times$ slower updates) and lowers accuracy at matched steps.
    \item \textbf{Multi-stage skill emergence without progress hacking:} Undiscounted Progress RL plateaus at 81.04\% (9.0\,h) and regresses at 10.0\,h (79.51\%) as long stalled episodes distort token-pooled baselines. By gating positive shaping strictly on high-watermark frontier expansion under trajectory-balanced normalization, FDPO leads on strictly unseen RoboDojo-2 layouts (88.07\% vs.\ 83.49\% Binary, 78.90\% Progress peak, and 70.64\% PEAR-27B), Step-30 \texttt{7-Task Unseen} (33.3\% vs.\ 19.7\% PEAR-27B), and the 200-episode \texttt{5-Hard} suite (16.00\% at 11.0\,h, $4.6\times$ Pre-RL's 3.50\% and $16\times$ PEAR-27B's 1.00\%), reaching 48.0\% on multi-stage \texttt{Stack Bowls} and 36.0\% on bimanual handover \texttt{Put Bottles} while unlocking zero-success Pre-RL tasks (\texttt{Stack Blocks} $0.0\% \rightarrow 8.0\%$).

\begin{table*}[t!]
    \setlength{\abovecaptionskip}{3pt}
    \setlength{\belowcaptionskip}{2pt}
    \caption{\textbf{Full-scale multi-task RoboDojo FDPO RL and 9B $\rightarrow$ 27B backbone scaling (zero-CoT).} Training strictly on dual-arm RoboDojo (0\% LIBERO, RoboTwin~2.0, or VLM replay) scales \modelnine{} to 12.27\% across 24/54 non-zero tasks ($2.95\times$ PEAR-27B) and \textbf{SPAR-27B} to \textbf{16.20\% across 26/54 non-zero tasks} ($3.89\times$ PEAR-27B; \textbf{69.50\%} on \texttt{5-Hard}, $69.5\times$ PEAR-27B), while transferring positively zero-shot to single-arm LIBERO and preserving 73.00\%--76.85\% VLM accuracy.}
    \label{tab:robodojo-fullscale}
    \centering
    \scriptsize
    \setlength{\tabcolsep}{4.5pt}
    \renewcommand{\arraystretch}{1.11}
    \resizebox{\textwidth}{!}{%
    \begin{tabular}{l c >{\columncolor{tblavgcol}}c c c c c ccc c}
    \toprule
    \textbf{Model / Multi-Task RL Policy} & \textbf{Params} & \multicolumn{4}{c}{\textbf{Full RoboDojo Unseen Layouts (\%)}} & \textbf{RoboTwin} & \multicolumn{3}{c}{\textbf{Zero-Shot LIBERO (\%)}} & \textbf{16-Bmk} \\
    \cmidrule(lr){3-6} \cmidrule(lr){8-10}
     & \textbf{\& Mode} & \textbf{Full-2.1K (nz)} & \textbf{Strat-432 (nz)} & \textbf{Dojo-2} & \textbf{5-Hard} & \textbf{2.0 (\%)} & \textbf{2,000} & \textbf{Plus} & \textbf{Pro} & \textbf{VLM (\%)} \\
    \midrule
    Qwen3.8-27B-PEAR (Final)~\citep{tang2026pear} & 27B (xhigh) & 4.16 {\tiny(7/54)} & 3.03 {\tiny(4/54)} & 70.64$^\star$ & 1.00 {\tiny(2/5)} & --- & ---$^\star$ & ---$^\star$ & ---$^\star$ & 70.57 \\
    \midrule
    \modelnine{} Co-SFT (Pre-RL Init) & 9B (0-CoT) & 5.88 {\tiny(17/54)} & 6.02 {\tiny(13/54)} & 38.53 & 18.00 {\tiny(5/5)} & \underline{45.00} & 90.75 & 78.91 & 68.86 & 73.09 \\
    \rowcolor{tblours}
    \textbf{\modelnine{} + Multi-Task FDPO (Ours)} & \textbf{9B (0-CoT)} & \underline{12.27 {\tiny(24/54)}} & \underline{11.36 {\tiny(14/54)}} & \textbf{92.00} & 37.69 {\tiny(4/5)} & \textbf{50.00} & \underline{94.05} & \textbf{83.43} & \underline{75.73} & 73.00 \\
    \midrule
    SPAR-27B Co-SFT (Pre-RL Init) & 27B (0-CoT) & 11.90 {\tiny(20/54)} & 9.72 {\tiny(13/54)} & 43.87 & \underline{46.50 {\tiny(5/5)}} & 27.00 & 87.24 & 75.86 & 72.82 & \underline{76.84} \\
    \rowcolor{tblours}
    \textbf{SPAR-27B + Multi-Task FDPO (Ours)} & \textbf{27B (0-CoT)} & \textbf{16.20 {\tiny(26/54)}} & \textbf{16.67 {\tiny(20/54)}} & \underline{85.00} & \textbf{69.50 {\tiny(5/5)}} & 30.00 & \textbf{94.69} & \underline{80.69} & \textbf{77.35} & \textbf{76.85} \\
    \bottomrule
    \end{tabular}%
    }
    \vspace{2pt}
    \begin{minipage}{\textwidth}
    \scriptsize\color{black!75}
    $^\star$\,Direct evaluation of the released PEAR-27B checkpoint on our exact held-out \texttt{layout\_set}\,$=\!0$ RoboDojo splits (PEAR reports 75.0\% overall on RoboDojo-2; LIBERO is in-domain for PEAR, Table~\ref{tab:libero-main}).
    Multi-task FDPO trains strictly on dual-arm RoboDojo (\texttt{layout\_set}\,$\in\!\{1,2\}$) with 0\% LIBERO, RoboTwin~2.0, or VLM replay.
    \end{minipage}
\end{table*}

\begin{figure*}[t!]
    \centering
    \includegraphics[width=\textwidth]{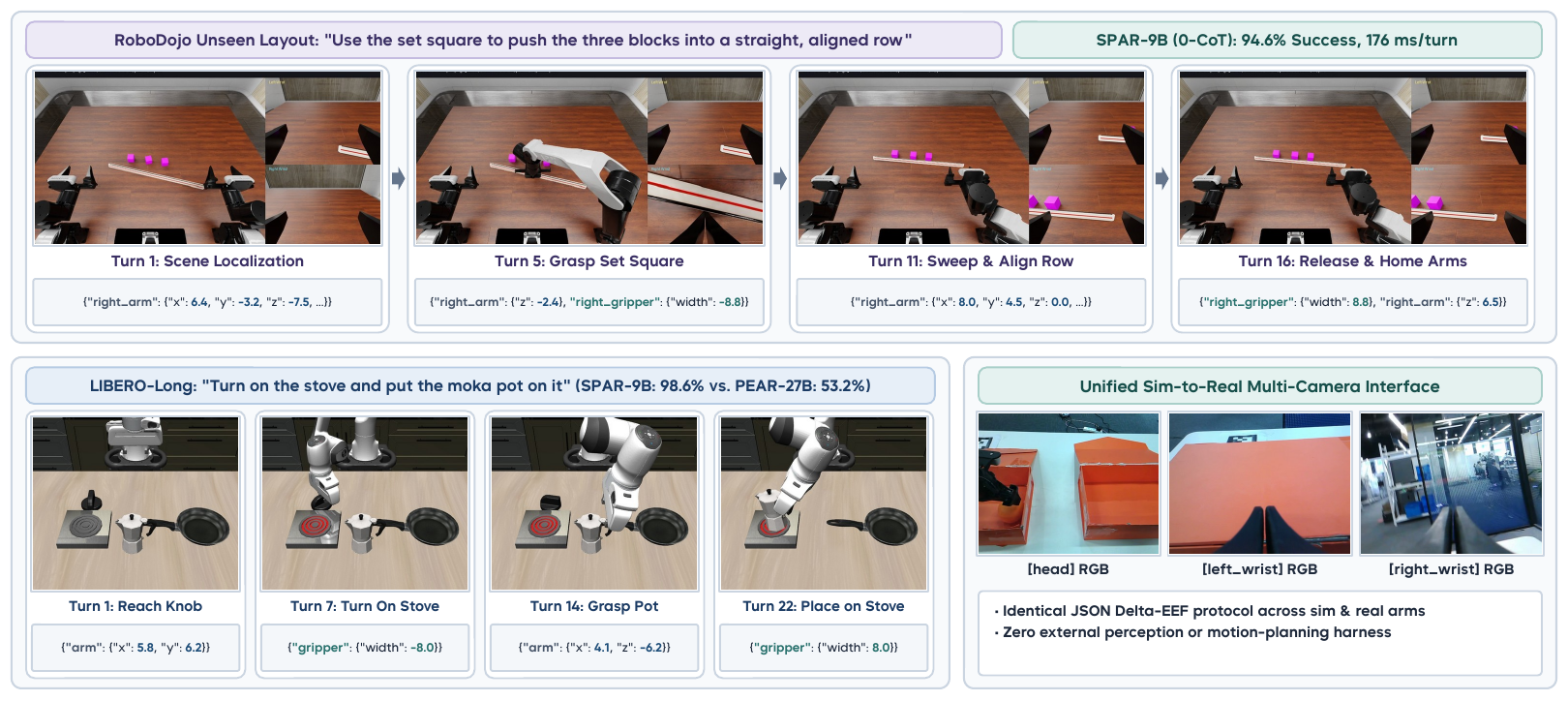}
    \caption{\textbf{Closed-loop simulation rollouts and unified sim-to-real multi-camera interface.} Zero-CoT \modelnine{} executes contact-rich bimanual tool sweeping on an unseen RoboDojo layout (top) and multi-stage \texttt{LIBERO-Long} manipulation (bottom left), sharing the identical multi-camera RGB + JSON $\Delta\text{EEF}$ interface with physical dual-arm stations (bottom right).}
    \label{fig:qualitative}
\end{figure*}

    \item \textbf{Morphology-general zero-shot transfer:} Despite training exclusively on dual-arm ARX tasks with zero external replay, closed-loop bimanual RL transfers positively to single-arm Franka LIBERO-2000 ($87.20\% \rightarrow 89.30\%$), LIBERO-Plus ($73.93\% \rightarrow 79.96\%$), LIBERO-Pro ($64.03\% \rightarrow 67.34\%$), and 16-benchmark VLM (72.75\%--72.77\%), indicating that closed-loop contact recovery and spatial precision generalize across robot morphologies.
\end{itemize}

\paragraph{\normalfont\textbf{Scaling to full-suite RoboDojo RL and 27B backbones.}}
Because online RL requires non-zero initial reward signal across target skills, we initialize full-scale multi-task bimanual FDPO RL from our 46-task unified Co-SFT checkpoints (\S\ref{sec:exp-ablation}) and train in zero-CoT mode across active multi-stage RoboDojo tasks with 0\% LIBERO, RoboTwin~2.0, or VLM replay (Table~\ref{tab:robodojo-fullscale}). At 9B scale, multi-task FDPO more than doubles held-out full RoboDojo (\texttt{Full-2.1K}) accuracy to \textbf{12.27\% across 24/54 non-zero tasks} ($2.95\times$ PEAR-27B's 4.16\% across 7/54 non-zero tasks and $3.4\times$ its active task coverage, including 94\% \texttt{Align Blocks}, 92\% \texttt{Stack Bowls}, 90\% \texttt{Pickup}, 74\% \texttt{Put Bottles}, and 46\% \texttt{Stack Blocks}), drives unseen-layout RoboDojo-2 to \textbf{92.00\%}, and reaches \textbf{37.69\%} on \texttt{5-Hard} ($37.7\times$ PEAR-27B) while transferring positively zero-shot to dual-arm RoboTwin~2.0 ($45.00\% \rightarrow 50.00\%$), LIBERO-2000 ($90.75\% \rightarrow 94.05\%$), LIBERO-Plus ($78.91\% \rightarrow 83.43\%$), and LIBERO-Pro ($68.86\% \rightarrow 75.73\%$) at 73.00\% VLM accuracy.

Applying the identical CPT $\rightarrow$ Co-SFT $\rightarrow$ FDPO RL pipeline to Qwen3.8-27B (\textbf{SPAR-27B}) demonstrates consistent parameter scaling across complex bimanual manipulation and multimodal grounding (Tables~\ref{tab:vla-vlm-collapse} and~\ref{tab:robodojo-fullscale}). Prior to RL, SPAR-27B Co-SFT reaches 11.90\% across 20/54 non-zero tasks on \texttt{Full-2.1K} alongside 76.84\% on 16-benchmark VLM; multi-task bimanual FDPO further elevates zero-CoT SPAR-27B to \textbf{16.20\% across 26/54 non-zero tasks} on \texttt{Full-2.1K} and \textbf{69.50\%} on multi-stage \texttt{5-Hard}, unlocking long-horizon skills such as \texttt{Press by Number} that remain at zero at 9B scale. With zero external replay, bimanual RL transfers positively zero-shot onto single-arm LIBERO-2000 (94.69\%) and OOD LIBERO-Pro (77.35\%) while holding 16-benchmark VLM accuracy at \textbf{76.85\%} (+6.18\,pp over Base; qualitative rollouts in Figure~\ref{fig:qualitative}).

\FloatBarrier
\subsection{Full-Pipeline Attribution: CPT, Multi-Source SFT, and VLM Retention}
\label{sec:exp-ablation}

Tables~\ref{tab:cpt-sft-ablation}--\ref{tab:vlm-16bmk} and Figure~\ref{fig:cpt-sft-scaling} dissect the contribution of each pre-training and SFT design choice:

\begin{table*}[t!]
    \setlength{\abovecaptionskip}{3pt}
    \setlength{\belowcaptionskip}{2pt}
    \caption{\textbf{Causal attribution of Embodied Continual Pre-Training, Multi-Source Co-SFT, and Pre-RL Weight Averaging.} Controlled ablations isolate Stage-2 kinematic annealing (top), VLM co-supervision and multi-suite synergy (middle), and 46-task pre-RL expansion with vs.\ without $\sim$44B CPT and 50/50 weight averaging (\modelnine{} Co-SFT, bottom).}
    \label{tab:cpt-sft-ablation}
    \centering
    \scriptsize
    \setlength{\tabcolsep}{4.0pt}
    \renewcommand{\arraystretch}{1.07}
    \resizebox{\textwidth}{!}{%
    \begin{tabular}{l c cc cc c c cc}
    \toprule
    \textbf{Pre-Training Backbone \& SFT Configuration} & \textbf{Joint CPT} & \multicolumn{2}{c}{\textbf{16-Bmk VLM (\%)}} & \multicolumn{2}{c}{\textbf{RoboDojo-2 (\%)}} & \textbf{LIBERO} & \textbf{RoboTwin} & \multicolumn{2}{c}{\textbf{RoboDojo Non-Zero (/54)}} \\
    \cmidrule(lr){3-4} \cmidrule(lr){5-6} \cmidrule(lr){9-10}
     & \textbf{Tokens$^\star$} & \textbf{Raw PT} & \textbf{Post-SFT} & \textbf{Overall} & \textbf{Unseen} & \textbf{2,000 (\%)} & \textbf{2.0 (\%)} & \textbf{Strat-432} & \textbf{Full-2.1K} \\
    \midrule
    \rowcolor{tblgroup}
    \multicolumn{10}{l}{\textit{\textbf{Controlled Continual Pre-Training Attribution (Fixed Core 12-Task Dual-Arm + 6-Suite Co-SFT Recipe, Non-Think)}}} \\
    Short Kinematic Annealing (+$\sim$4B Annealed Joint Mix) & $\sim$31\,B & 70.71 & 71.82 & 46.04 & 38.53 & 84.95 & 38.00 & \textbf{11/54} {\tiny(5.37\%)} & \textbf{14/54} {\tiny(3.70\%)} \\
    Unannealed Full-Pool CPT (+$\sim$17B Uniform Joint Mix) & $\sim$44\,B & \textbf{70.94} & 71.64 & 46.04 & 44.95 & 85.25 & 43.00 & 8/54 {\tiny(4.21\%)} & 12/54 {\tiny(3.88\%)} \\
    \rowcolor{tblours}
    \textbf{Two-Stage Kinematic Annealing (+$\sim$17B Annealed Joint Mix, Ours)} & \textbf{$\sim$44\,B} & 70.18 & \textbf{71.93} & \textbf{60.67} & \textbf{61.47} & \textbf{87.00} & \textbf{44.00} & 5/54 {\tiny(4.21\%)} & 12/54 {\tiny(\textbf{4.02\%})} \\
    \midrule
    \rowcolor{tblgroup}
    \multicolumn{10}{l}{\textit{\textbf{Controlled SFT Data Mixture, VLM Co-Supervision \& Cross-Embodiment Synergy Ablations (Non-Think)}}} \\
    Single-Domain RoboDojo SFT (No CPT, 0\% VLM) & 0\,B & 68.16 & --- & 4.57 & 3.05 & --- & --- & --- & 2/54 {\tiny(0.14\%)} \\
    Single-Domain LIBERO SFT (No CPT, 0\% VLM) & 0\,B & 68.16 & 52.11 & --- & --- & 84.55 & --- & --- & --- \\
    7-Suite Action-Only SFT (With CPT, 0\% VLM) & $\sim$33\,B & --- & 63.71 & 14.02 & 15.60 & 73.20 & 26.00 & 2/54 {\tiny(0.70\%)} & --- \\
    7-Suite Multimodal Co-SFT (With CPT, 8\% VLM) & $\sim$33\,B & --- & 71.55 & 9.15 & 12.84 & 83.85 & 31.00 & 3/54 {\tiny(1.40\%)} & --- \\
    Single-Domain RoboDojo Co-SFT (With CPT, With VLM) & $\sim$44\,B & 70.18 & 71.14 & 38.72 & 37.61 & --- & --- & 4/54 {\tiny(2.66\%)} & 11/54 {\tiny(2.79\%)} \\
    \midrule
    \rowcolor{tblgroup}
    \multicolumn{10}{l}{\textit{\textbf{Broad 46-Task Dual-Arm Co-SFT Expansion \& Pre-RL Weight Averaging ($\sim$550K Episodes, Non-Think)}}} \\
    Broad 46-Task Multi-Source Co-SFT (No CPT, Base Init) & 0\,B & 68.16 & 70.54 & 17.38 & 20.18 & 84.83 & 28.00 & 4/54 {\tiny(2.34\%)} & 8/54 {\tiny(1.81\%)} \\
    + Two-Stage Embodied CPT (Balanced 46-Task Co-SFT) & $\sim$44\,B & 70.18 & \underline{72.07} & 41.77 & 38.53 & \underline{90.65} & \textbf{46.00} & 9/54 {\tiny(5.61\%)} & 15/54 {\tiny(\textbf{6.71\%})} \\
    + Dual-Arm Density Boost Co-SFT (3.9$\times$ Bimanual Weight) & $\sim$44\,B & 70.18 & 71.63 & \textbf{42.38} & \textbf{44.04} & 86.25 & 33.00 & \textbf{13/54} {\tiny(\textbf{6.48\%})} & \underline{18/54} {\tiny(5.82\%)} \\
    \rowcolor{tblours}
    \textbf{+ 50/50 Pre-RL Weight Averaging (\modelnine{} Co-SFT, Ours)} & \textbf{$\sim$44\,B} & 70.18 & \textbf{73.09} & \underline{42.07} & 38.53 & \textbf{90.75} & \underline{45.00} & \textbf{13/54} {\tiny(\underline{6.02\%})} & \textbf{21/54} {\tiny(6.32\%)} \\
    \bottomrule
    \end{tabular}%
    }
    \vspace{2pt}
    \begin{minipage}{\textwidth}
    \scriptsize\color{black!75}
    $^\star$\,Joint CPT Tokens reports interleaved $35\text{--}40\%$ robot + $60\text{--}65\%$ VLM tokens ($\sim\!44.6\text{B}$ exact, rounded to $\sim\!45\text{B}$ in prose; $\sim\!16\text{B}$ unique real-robot pool, Table~\ref{tab:cpt-data}). All robotic columns are evaluated in zero-CoT \texttt{Non-Think} mode; \texttt{Raw PT} measures pre-SFT 16-benchmark VLM accuracy, and RoboDojo reports active non-zero tasks ($>0\%$ out of 54) and overall accuracy on \texttt{Strat-432} and \texttt{Full-2.1K} (suite splits follow \S\ref{sec:exp-setup}).
    \end{minipage}
    \vspace{-4pt}
\end{table*}

\begin{figure*}[t!]
    \centering
    \setlength{\abovecaptionskip}{2pt}
    \setlength{\belowcaptionskip}{-4pt}
    \includegraphics[width=0.94\textwidth]{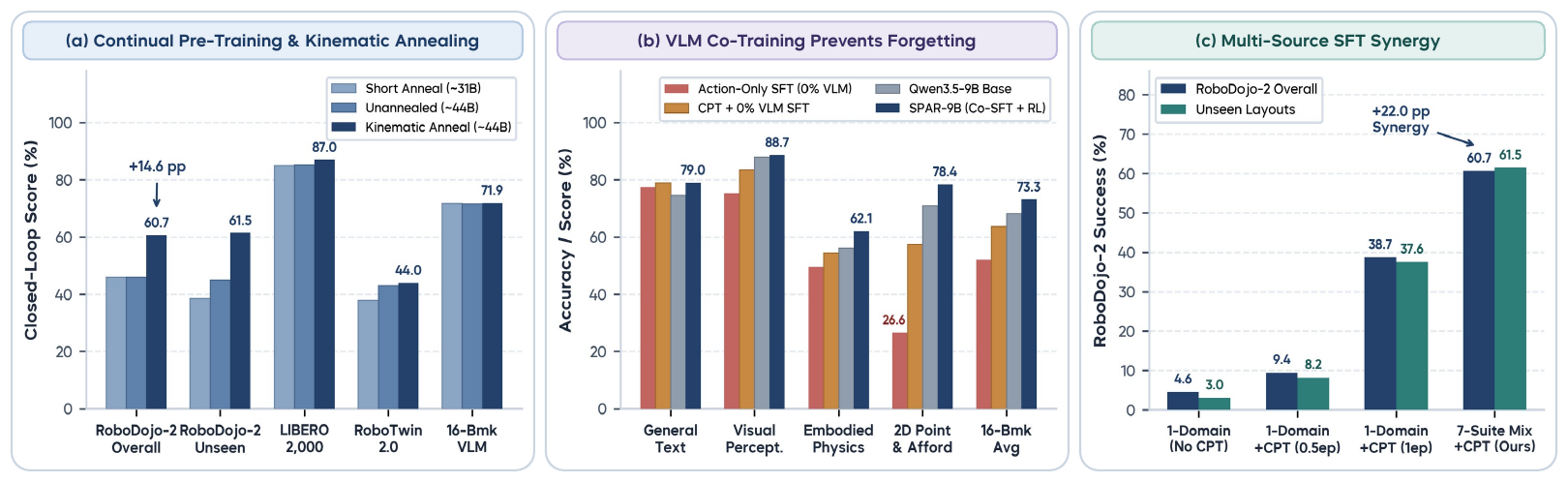}
    \caption{\textbf{Causal attribution of Embodied CPT, VLM Co-Supervision, and Multi-Source SFT.} \textbf{(a)} At a matched $\sim$44B joint CPT token budget, Stage-2 kinematic annealing toward aligned 3-camera dual-arm platforms drives a +14.6\,pp gain on RoboDojo-2 over uniform sampling. \textbf{(b)} Action-only SFT triggers severe 2D pointing forgetting ($-44.4$\,pp), whereas VLM Co-SFT + RL improves all four capability groups over Base. \textbf{(c)} Co-training across 7 suites yields +22.0\,pp positive transfer over single-domain SFT.}
    \label{fig:cpt-sft-scaling}
    \vspace{-4pt}
\end{figure*}

\paragraph{\normalfont\textbf{1. Embodied CPT strengthens raw VLM grounding, while kinematic annealing unlocks bimanual precision.}}
Before any SFT, interleaved 35\% robot + 65\% VLM continual pre-training already lifts 16-benchmark VLM accuracy from 68.16\% (Base) to 70.71\%--70.94\% (Table~\ref{tab:cpt-sft-ablation}, top), showing that physical 3D trajectory prediction reinforces general spatial perception. Downstream control, however, depends critically on curriculum structure rather than token volume alone: scaling uniform full-pool CPT from $\sim$31B to $\sim$44B joint tokens leaves RoboDojo-2 flat at 46.04\%, whereas annealing the robot stream during the second $\sim$17B joint tokens toward aligned 3-camera dual-arm platforms boosts RoboDojo-2 by 14.63\,pp to 60.67\% (61.47\% unseen layouts) while simultaneously improving LIBERO-2000 (87.00\%), RoboTwin~2.0 (44.00\%), and post-SFT VLM (71.93\%).

\begin{table*}[t!]
    \setlength{\abovecaptionskip}{3pt}
    \setlength{\belowcaptionskip}{2pt}
    \caption{\textbf{Per-benchmark breakdown across 16 multimodal, embodied spatial/physics, and 2D pointing evaluations (59,214 samples).} Action-only robotic SFT selectively collapses 2D pointing/affordance ($-44.4$\,pp), whereas \modelnine{} Co-SFT and RL surpass Qwen3.5-9B Base across capability groups with 0.0\% JSON action leakage.}
    \label{tab:vlm-16bmk}
    \centering
    \scriptsize
    \setlength{\tabcolsep}{4.0pt}
    \renewcommand{\arraystretch}{1.06}
    \resizebox{\textwidth}{!}{%
    \begin{tabular}{l l r c cc ccc >{\columncolor{tblavgcol}}c}
    \toprule
    \textbf{Capability Group} & \textbf{Benchmark} & \textbf{Samples} & \textbf{Qwen3.5-9B} & \textbf{Action-Only} & \textbf{Co-SFT} & \textbf{\modelnine{}} & \textbf{\modelnine{} RL} & \textbf{\modelnine{} RL} & \textbf{$\Delta$ vs.} \\
     &  &  & \textbf{Base} & \textbf{SFT (0\% VLM)} & \textbf{(8\% VLM)} & \textbf{Co-SFT} & \textbf{(Non-Think)} & \textbf{(Think)} & \textbf{Base} \\
    \midrule
    \multirow{2}{*}{General Text} & MMLU & 14,042 & 70.23 & 74.59 & 77.30 & \textbf{77.77} & 77.72 & \textbf{77.77} & $+7.54$ \\
     & CMMLU & 11,582 & 79.01 & \textbf{80.30} & 80.16 & 80.17 & 80.17 & \underline{80.18} & $+1.17$ \\
    \midrule
    \multirow{3}{*}{Visual Percept.} & CV-Bench & 2,638 & 87.19 & 73.62 & 86.35 & \textbf{88.25} & 88.10 & \underline{88.21} & $+1.02$ \\
     & CountBenchQA & 491 & 88.39 & 71.69 & 89.00 & \textbf{90.22} & \underline{89.61} & 89.41 & $+1.02$ \\
     & RefCOCOg & 9,602 & 88.29 & 80.52 & 86.59 & 88.33 & \textbf{88.47} & \underline{88.38} & $+0.09$ \\
    \midrule
    \multirow{7}{*}{Embodied \& Phys.} & EmbSpatial & 3,640 & 77.58 & 69.56 & 76.24 & \underline{80.30} & 80.16 & \textbf{80.36} & $+2.78$ \\
     & RoboSpatial & 350 & \textbf{66.03} & 57.43 & \underline{65.14} & 64.86 & 64.57 & 64.86 & $-1.17$ \\
     & Cosmos & 510 & 63.92 & 53.73 & 70.20 & \textbf{73.53} & 72.94 & \textbf{73.53} & $+9.61$ \\
     & PhysBench & 10,002 & 55.09 & 52.33 & 57.36 & 58.19 & \underline{58.26} & \textbf{58.41} & $+3.32$ \\
     & RoboVQA & 1,921 & 46.59 & 41.57 & 56.79 & \underline{58.43} & \textbf{58.52} & 58.36 & $+11.77$ \\
     & ERQA & 400 & 46.00 & 42.25 & \underline{51.50} & 50.50 & 50.75 & \textbf{52.00} & $+6.00$ \\
     & EgoPlan2 & 1,321 & 38.30 & 29.83 & 46.63 & \textbf{47.24} & \underline{47.01} & 46.93 & $+8.63$ \\
    \midrule
    \multirow{4}{*}{2D Pointing} & RoboRefIt & 2,000 & 86.42 & 21.55 {\tiny($-64.9$)} & 85.80 & 87.70 & \underline{88.00} & \textbf{88.15} & $+1.73$ \\
     & RoboAfford & 338 & 72.52 & 39.79 {\tiny($-32.7$)} & 80.77 & \underline{81.89} & 81.77 & \textbf{82.88} & $+10.36$ \\
     & Where2Place & 100 & 66.00 & 32.00 {\tiny($-34.0$)} & 76.00 & \underline{80.00} & \underline{80.00} & \textbf{82.00} & $+16.00$ \\
     & RefSpatial & 277 & 59.00 & 13.00 {\tiny($-46.0$)} & 59.00 & \textbf{62.00} & \textbf{62.00} & 60.50 & $+1.50$ \\
    \midrule
    \rowcolor{tblours}
    \multicolumn{2}{l}{\textbf{16-Benchmark Macro Average}} & \textbf{59,214} & 68.16 & 52.11 {\tiny($-16.1$)} & 71.55 & \underline{73.09} & 73.00 & \textbf{73.25} & \textbf{+5.09} \\
    \bottomrule
    \multicolumn{10}{l}{\tiny $\Delta$ vs.\ Base reports percentage-point gain of \modelnine{} RL (Think) over Qwen3.5-9B Base; \modelnine{} RL (Non-Think) gains $+4.84$\,pp and \modelnine{} Co-SFT gains $+4.93$\,pp.}
    \end{tabular}%
    }
\end{table*}

\paragraph{\normalfont\textbf{2. VLM co-supervision eliminates 2D pointing forgetting and reciprocally boosts motor control.}}
Granular evaluation across 59,214 VLM samples (Table~\ref{tab:vlm-16bmk}, Figure~\ref{fig:cpt-sft-scaling}b) pinpoints why naive robotic SFT degrades VLMs: action-only SFT (\texttt{0\% VLM}) preserves general text QA (MMLU/CMMLU rises slightly) but collapses 2D Pointing \& Affordance by 44.4\,pp (RoboRefIt $86.42\% \rightarrow 21.55\%$, RefSpatial $59.00\% \rightarrow 13.00\%$). Embodied CPT cushions over half of this drop ($52.11\% \rightarrow 63.71\%$), and co-supervising just 8\% VLM tokens completely eliminates forgetting (71.55\%) while \emph{simultaneously} improving closed-loop LIBERO-2000 by 10.65\,pp ($73.20\% \rightarrow 83.85\%$; Table~\ref{tab:cpt-sft-ablation}). Full \modelnine{} Co-SFT reaches 73.09\% (+4.93\,pp over Base) and post-RL \modelnine{} (Think) rises further to 73.25\% (+5.09\,pp over Base, outperforming Base on 15/16 individual benchmarks with 0.0\% JSON action leakage), led by large embodied spatial and affordance gains (Where2Place +16.0\,pp, RoboVQA +11.8\,pp, RoboAfford +10.4\,pp, Cosmos +9.6\,pp, EgoPlan2 +8.6\,pp).

\paragraph{\normalfont\textbf{3. Multi-source synergy, 46-task pre-RL scaling, and offline-loss rank inversion.}}
On dual-arm RoboDojo-2, single-domain SFT without CPT scores just 4.57\%; adding two-stage CPT jumps accuracy to 38.72\% ($8.5\times$), and co-training those exact episodes alongside 6 other manipulation suites adds +21.95\,pp to reach 60.67\% (Figure~\ref{fig:cpt-sft-scaling}c). Importantly, large-scale SFT cannot substitute for Embodied CPT: even when multi-source Co-SFT is expanded to 46 RoboDojo tasks ($\sim$550K total episodes; Table~\ref{tab:cpt-sft-ablation}, bottom), initializing from our $\sim$44B CPT backbone outperforms Base-initialized Co-SFT across every suite—more than doubling RoboDojo-2 ($17.38\% \rightarrow 41.77\%$), tripling full-suite RoboDojo ($1.81\% \rightarrow 6.32\%$ and $8/54 \rightarrow 21/54$ non-zero tasks), and lifting RoboTwin~2.0 by 18.0\,pp ($28.00\% \rightarrow 46.00\%$) and OOD LIBERO-Pro by 13.94\,pp ($57.31\% \rightarrow 71.25\%$, Think). Uniform 50/50 weight averaging between balanced and dual-arm-upweighted 46-task checkpoints yields our unified \modelnine{} Co-SFT model (73.09\% VLM, 90.75\% 0-CoT LIBERO, 45.00\% RoboTwin~2.0, 21/54 non-zero RoboDojo tasks). Finally, across SFT sweeps we observe a strict \emph{rank inversion between offline token loss and closed-loop rollout success}: single-domain RoboDojo SFT achieves lower validation loss (0.0728) than 7-suite Co-SFT (0.0870), yet trails by 21.95\,pp in live physics because single-domain imitation overfits action syntax whereas multi-domain co-training regularizes recovery behavior.

\FloatBarrier
\subsection{Edge Inference Latency and Real-World Robot Deployment}
\label{sec:exp-real}

Evaluating end-to-end camera-to-JSON execution on a consumer NVIDIA GeForce RTX~5090D (24\,GB GDDR7, 384-bit, 1.34\,TB/s bandwidth; Table~\ref{tab:latency-5090d}, Figure~\ref{fig:system-5090d}) reveals three results:

\begin{table*}[t!]
    \setlength{\abovecaptionskip}{3pt}
    \setlength{\belowcaptionskip}{2pt}
    \caption{\textbf{Cumulative single-action inference acceleration on consumer NVIDIA RTX~5090D (24\,GB GDDR7, \texttt{batch\_size=1}, zero-CoT).} Co-designing single-GPU hybrid prefix caching, suffix speculation, recurrent-protected mixed precision, and persistent megakernel fusion achieves $12.26\times$ latency speedup ($24.5\times$ per-GPU efficiency) with zero open-loop drift (\texttt{MAE = 0.000}).}
    \label{tab:latency-5090d}
    \centering
    \scriptsize
    \setlength{\tabcolsep}{4.2pt}
    \renewcommand{\arraystretch}{1.07}
    \resizebox{\textwidth}{!}{%
    \begin{tabular}{l c l l r r r r c c}
    \toprule
    \textbf{Inference Stack Stage} & \textbf{GPUs} & \textbf{Precision \& Memory} & \textbf{Key Mechanism Added} & \textbf{3-Suite} & \textbf{LIBERO} & \textbf{Dojo} & \textbf{Twin2} & \textbf{Speedup} & \textbf{Open-Loop} \\
     &  &  &  & \textbf{Avg (ms)} & \textbf{P50 (ms)} & \textbf{(ms)} & \textbf{(ms)} & \textbf{(Per-GPU)} & \textbf{MAE} \\
    \midrule
    Dual-GPU HTTP Baseline & 2 & BF16 & HTTP serving, no prefix cache & 1822.9 & 919.8 & 2054.4 & 2456.9 & $1.00\times$ ($1.0\times$) & Ref {\tiny(61\% JSON)} \\
    + Single-GPU \& Hybrid Cache & 1 & BF16 (17.6\,GiB) & Aligned GDN/KV cache + schema prefix & 1537.6 & 986.2 & 1484.9 & 1496.9 & $1.19\times$ ($2.4\times$) & \textbf{0.000} {\tiny(100\%)} \\
    + Learned MTP Drafter & 1 & Selective FP8 & 1-layer multi-token head ($k\!=\!4$) & 668.7 & 519.2 & 692.6 & 778.8 & $2.73\times$ ($5.5\times$) & \textbf{0.000} \\
    + Suffix Speculative Decoding & 1 & BF16 (17.6\,GiB) & Zero-weight suffix tree ($k\!=\!10$) & 328.8 & 259.8 & 364.0 & 348.5 & $5.54\times$ ($11.1\times$) & \textbf{0.000} \\
    + Selective FP8 Quantization & 1 & Sel.\ FP8 (11.4\,GiB) & Protected GDN + suffix ($k\!=\!20$) & 264.7 & 233.5 & 272.5 & 275.4 & $6.89\times$ ($13.8\times$) & \textbf{0.000} \\
    + Calibrated 4-Bit MLP & 1 & Mixed FP4/BF16 & 4-bit MLP + protected GDN/Attn & 247.4 & 212.2 & 270.1 & 240.5 & $7.37\times$ ($14.7\times$) & \textbf{0.000} \\
    + Vision Encoder CUDA Graph & 1 & Mixed FP4/FP8 & CUDA-graphed 27-layer ViT + suffix & 231.6 & 165.3 & 281.7 & 248.7 & $7.87\times$ ($15.7\times$) & \textbf{0.000} \\
    \rowcolor{tblours}
    \textbf{+ Persistent Megakernel (Ours)} & \textbf{1} & \textbf{Mixed FP4/FP8 (7.8\,GiB)} & \textbf{32-layer fused kernel + suffix ($k\!=\!7$)} & \textbf{148.7} & \textbf{92.0} & \textbf{176.0} & \textbf{175.0} & \textbf{12.26$\times$ (24.5$\times$)} & \textbf{0.000} \\
    \midrule
    27B Variant HTTP Baseline & 4 & BF16 (51.0\,GiB) & HTTP serving, no prefix cache & 1990.7 & 1322.3 & 2387.0 & 2421.9 & $1.00\times$ ($1.0\times$) & Ref {\tiny(100\% JSON)} \\
    27B + Dual-GPU Selective FP8 & 2 & Sel.\ FP8 (2$\times$24\,GB) & Aligned cache + suffix ($k\!=\!24$) & 761.6 & 574.0 & 800.6 & 972.2 & $2.61\times$ ($5.2\times$) & 0.250 \\
    \rowcolor{tblours}
    \textbf{27B + Single-GPU Megakernel (Ours)} & \textbf{1} & \textbf{Mixed FP4/FP8 (19.7\,GiB)} & \textbf{64L megakernel + compact state (1.8\,GiB)} & \underline{551.8} & \underline{421.3} & \underline{596.6} & \underline{629.3} & \underline{$3.61\times$} (\textbf{14.4$\times$}) & \underline{0.038} \\
    \rowcolor{tblours}
    \textbf{27B + Dual-GPU Mixed FP4/FP8 (Ours)} & \textbf{2} & \textbf{Mixed FP4/FP8 (21.4\,GiB)} & \textbf{ViT CUDA graph + BF16 KV + suffix ($k\!=\!24$)} & \textbf{444.2} & \textbf{345.7} & \textbf{492.7} & \textbf{519.1} & \textbf{4.48$\times$} (\underline{9.0$\times$}) & \textbf{0.016} \\
    \bottomrule
    \end{tabular}%
    }
    \vspace{2pt}
    \begin{minipage}{\textwidth}
    \scriptsize\color{black!75}
    \texttt{3-Suite Avg (ms)} reports the mean per-action latency across all turns of the three suites (including Turn-0 prefill), whereas \texttt{LIBERO}, \texttt{Dojo}, and \texttt{Twin2} report steady-state per-suite \texttt{P50} medians. \texttt{Speedup (Per-GPU)} reports wall-clock speedup and GPU-count-normalized efficiency relative to each model size's multi-GPU BF16 HTTP baseline; \texttt{Open-Loop MAE} measures L1 action deviation against lossless BF16.
    \end{minipage}
    \vspace{-10pt}
\end{table*}

\begin{figure*}[t!]
    \centering
    \setlength{\abovecaptionskip}{2pt}
    \setlength{\belowcaptionskip}{-4pt}
    \includegraphics[width=0.86\textwidth]{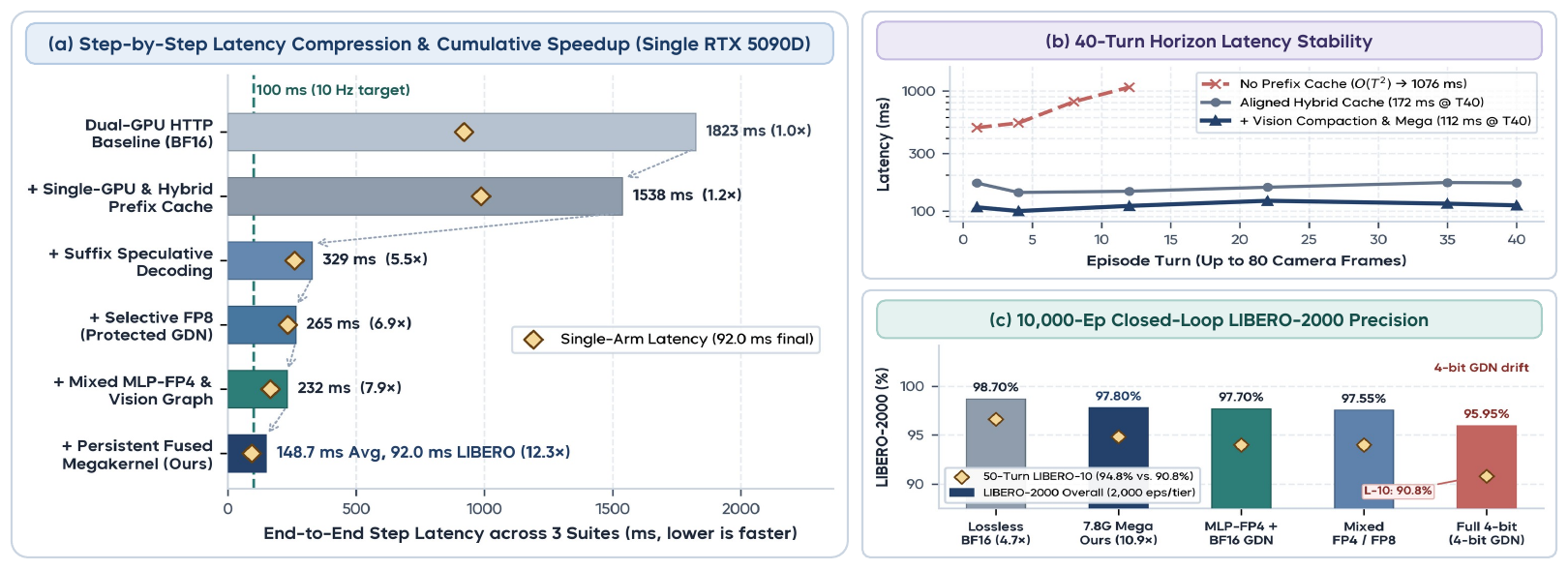}
    \caption{\textbf{Edge inference latency compression, 40-turn stability, and 10,000-episode closed-loop quantization audit on a single RTX~5090D (24\,GB).} \textbf{(a)} Progressive co-design compresses 3-suite latency by $12.3\times$ to 148.7\,ms (92.0\,ms on LIBERO). \textbf{(b)} Hybrid prefix caching and periodic vision compaction keep Turn-40 latency flat at 111.7\,ms. \textbf{(c)} Across 10,000 LIBERO-2000 rollouts ($5\text{ tiers}\times 2{,}000$ episodes, post-RL \modelnine{}), our 7.8\,GiB GDN-protected megakernel leads quantized tiers at 97.80\% (156.3\,ms P50, $10.9\times$ speedup), eliminating uniform 4-bit recurrent drift (95.95\% overall; 90.80\% vs.\ 94.80\% on 50-turn \texttt{LIBERO-10}).}
    \label{fig:system-5090d}
    \vspace{-12pt}
\end{figure*}

\begin{figure*}[p]
    \vspace*{-10pt}
    \setlength{\abovecaptionskip}{3pt}
    \centering
    \includegraphics[width=\textwidth]{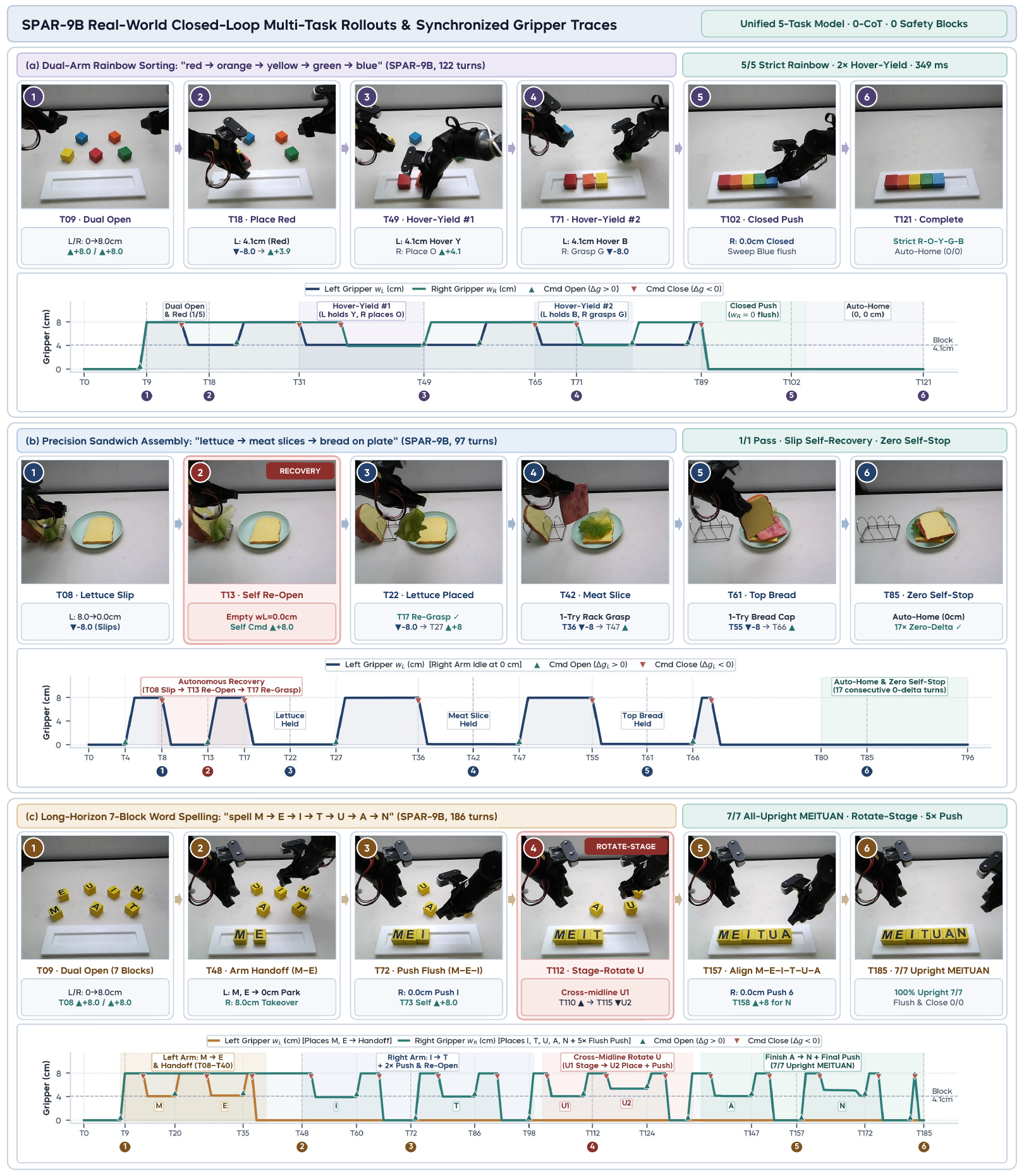}
    \caption{\textbf{Real-world closed-loop multi-task rollouts and synchronized 14-DoF gripper telemetry of unified zero-CoT \modelnine{} on physical dual-arm AgileX Piper.} \textbf{(a)} \emph{Rainbow Sorting} (122 turns, 349\,ms/turn): strict \texttt{R-O-Y-G-B} ordering with $2\times$ emergent bimanual \texttt{Hover-Yield} collision avoidance (\texttt{T49, T71}), closed-jaw sweep (\texttt{T102}), and auto-homing (\texttt{T121}). \textbf{(b)} \emph{Sandwich Assembly} (97 turns): autonomous slip recovery (\texttt{T08} slip $\rightarrow$ \texttt{T13} empty-jaw re-open $\rightarrow$ \texttt{T17} re-grasp) and $17\times$ zero-delta self-stop (\texttt{T80}--\texttt{T96}). \textbf{(c)} \emph{7-Block Word Spelling} (186 turns): bimanual \texttt{M, E} $\rightarrow$ \texttt{I, T, U, A, N} handoff (\texttt{T48}), cross-midline \texttt{Rotate-Stage} on tilted \texttt{U} (\texttt{T110}--\texttt{T124}), and $5\times$ flush pushes.}
    \label{fig:realworld-rollouts}
\end{figure*}

\begin{figure*}[p]
    \vspace*{-10pt}
    \setlength{\abovecaptionskip}{3pt}
    \centering
    \includegraphics[width=\textwidth]{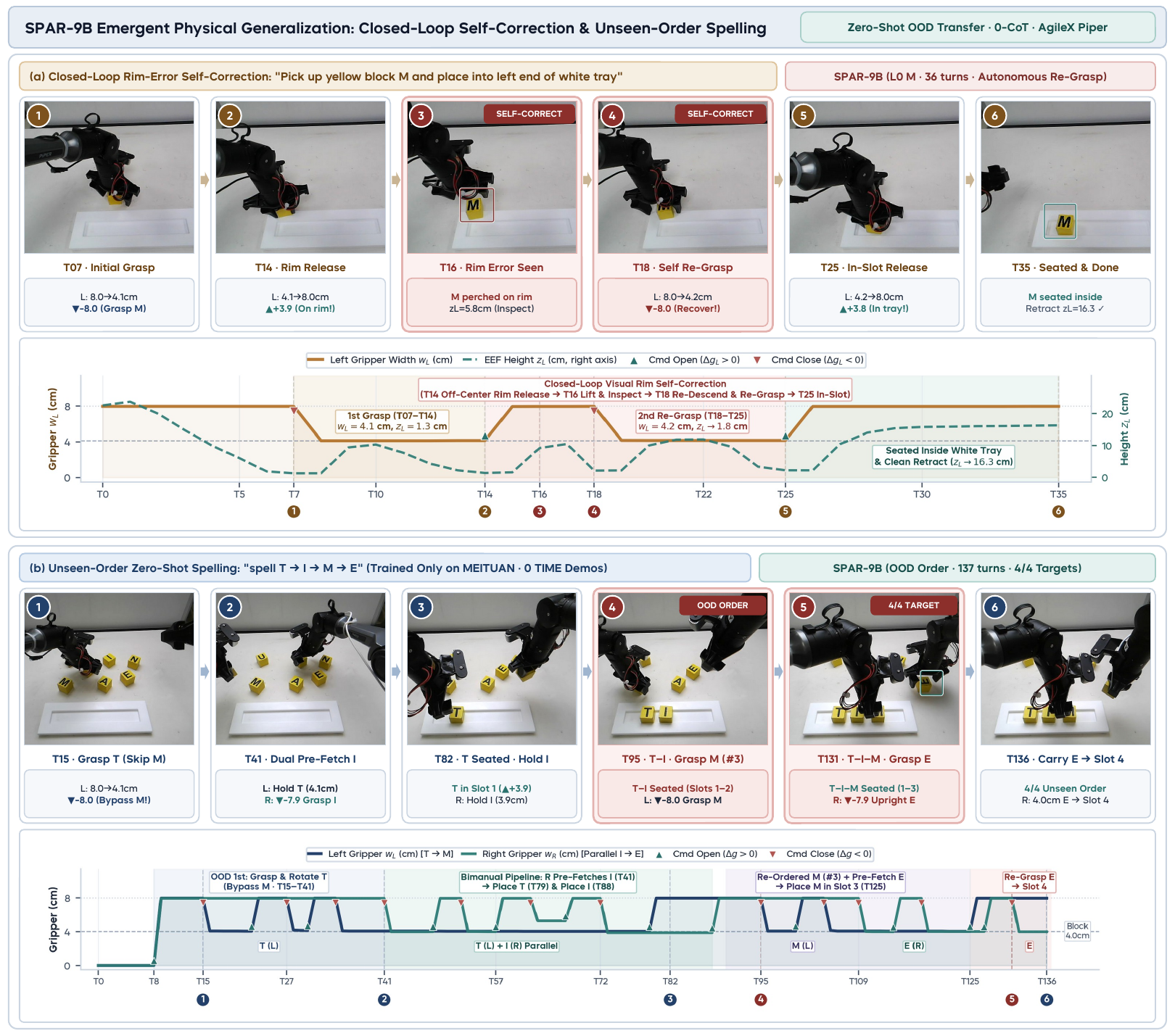}
    \caption{\textbf{Emergent physical generalization of zero-CoT \modelnine{} on AgileX Piper: closed-loop rim-error self-correction and zero-shot unseen-order spelling.} \textbf{(a)} \emph{Closed-loop placement-error recovery} (36 turns): when an off-center release leaves yellow block \texttt{M} perched on the raised white tray rim (\texttt{T14}), \modelnine{} visually detects the error upon lifting to $z_L=5.8$\,cm (\texttt{T16}), autonomously re-descends to re-grasp \texttt{M} (\texttt{T18}), and seats it flush inside the tray slot (\texttt{T25}) before retracting ($z_L \rightarrow 16.3$\,cm, \texttt{T35}). \textbf{(b)} \emph{Zero-shot unseen-order word spelling} (\texttt{T-I-M-E}, 137 turns; trained solely on \texttt{MEITUAN} with zero \texttt{TIME} demonstrations): breaking its training-order prior, \modelnine{} skips \texttt{M} to grasp and rotate \texttt{T} first (\texttt{T15}), pipelines right-arm pre-fetching of \texttt{I} (\texttt{T41}) while seating \texttt{T} in Slot~1 (\texttt{T82}), grasps the re-ordered \texttt{M} third after \texttt{T-I} are seated (\texttt{T95}), and picks upright \texttt{E} to transport toward Slot~4 (\texttt{T131}--\texttt{T136}).}
    \label{fig:realworld-self-correction}
\end{figure*}

\begin{itemize}[leftmargin=1.5em, itemsep=1.5pt, parsep=0pt, topsep=1pt]
    \item \textbf{Real-time single-GPU 9B and 27B control:} Relative to the dual-GPU BF16 HTTP baseline (1,822.9\,ms 3-suite mean), our 7.8\,GiB persistent megakernel and hybrid prefix-caching stack compresses end-to-end 9B latency by $12.26\times$ ($24.5\times$ per-GPU efficiency, \texttt{0.000} open-loop MAE) to 92.0\,ms P50 ($>10$\,Hz) on 2-camera LIBERO and 175.0--176.0\,ms on 3-camera dual-arm RoboTwin~2.0 and RoboDojo, while periodic vision compaction holds Turn-40 latency flat at 111.7\,ms ($<15\text{K}$ tokens, 97.50\% closed-loop accuracy). Extending the same engine to a 64-layer 27B Co-SFT backbone (100\% zero-CoT JSON validity) establishes two consumer RTX~5090D frontiers (Table~\ref{tab:latency-5090d}): dual-GPU mixed FP4/FP8 compresses 3-suite latency by $4.48\times$ ($9.0\times$ per-GPU) to 444.2\,ms (345.7\,ms LIBERO, \texttt{0.016} MAE), while $2.7\times$ Gated DeltaNet state compression ($4.87 \rightarrow 1.78$\,GiB) fits the entire 27B model (19.7\,GiB) onto a \emph{single} 24\,GB GPU at 551.8\,ms 3-suite mean (421.3\,ms LIBERO, $3.61\times$ speedup / $14.4\times$ per-GPU, \texttt{0.038} MAE).
    \item \textbf{10,000-episode closed-loop precision audit and double RL--inference synergy:} Across 10,000 full-suite LIBERO-2000 rollouts on RTX~5090D ($5\text{ tiers}\times 2{,}000$ episodes, 211.6K control steps at $T\!=\!0.2$ on post-RL \modelnine{}, Figure~\ref{fig:system-5090d}c), our 7.8\,GiB persistent megakernel achieves 97.80\% (\#1 among quantized tiers, within 0.90\,pp of 98.70\% cached BF16) at 156.3\,ms rollout P50 ($10.94\times$ faster than uncached and $2.32\times$ faster than cached BF16 in live simulation; single-step P50 is 92.0\,ms in Table~\ref{tab:latency-5090d}), edging out heavier MLP-FP4 (97.70\% @ 248.3\,ms) and standard Mixed FP4/FP8 (97.55\% @ 237.3\,ms). In contrast, uniform 4-bit quantization (including 4-bit Gated DeltaNet) looks benign on single-step open-loop MAE (0.026 vs.\ 0.024) yet suffers long-horizon recurrent rounding drift, dropping 50-turn \texttt{LIBERO-10} to 90.80\% ($-4.0$\,pp vs.\ megakernel; 95.95\% overall) and 86.0\% under greedy decoding. Finally, a 17-stage (3,400-episode) progressive sweep confirms a double \emph{training--inference synergy} from online RL: closed-loop visual recovery hardens policy resilience against quantization noise ($86.40\% \rightarrow 97.80\%$ on the 7.8\,GiB megakernel while GDN state protection cuts residual quantization error vs.\ BF16 by $2.06\times$), and post-RL action-entropy collapse eliminates pre-RL greedy stalling—enabling deterministic $T\!=\!0.0$ execution at 98.00\% (151.5\,ms P50, $11.24\times$ speedup).
    \item \textbf{Physical robot deployment, emergent self-correction, and zero-shot OOD composition:} Deployed across physical 14-DoF dual-arm AgileX Piper (267.9--292.9\,ms P50 across 3 cameras, $8.3\text{--}8.7\times$ speedup, $\le 0.52$\,mm MAE vs.\ BF16), dual-arm YAM, and single-arm SO-101 stations, turn-by-turn closed-loop execution unlocks reactive and compositional behaviors unattainable by open-loop chunked VLAs (Figures~\ref{fig:realworld-rollouts}--\ref{fig:realworld-self-correction}): (i) \emph{bimanual spatial negotiation and non-prehensile pushing}, including emergent \texttt{Hover-Yield} collision avoidance, cross-midline two-stage block re-orientation (\texttt{Rotate-Stage}), and closed-jaw flush sweeps across 122--186-turn rainbow sorting and 7-letter \texttt{MEITUAN} spelling; (ii) \emph{autonomous slip recovery} after deformable lettuce grasp misses during sandwich assembly (Figure~\ref{fig:realworld-rollouts}b); (iii) \emph{visual placement-error self-correction}, detecting upon retraction ($z_L=5.8$\,cm) that block \texttt{M} perched on the raised tray rim and autonomously re-descending to re-grasp and seat it inside the slot (Figure~\ref{fig:realworld-self-correction}a); and (iv) \emph{zero-shot unseen-order compositional generalization}, where the same policy trained solely on \texttt{MEITUAN} demonstrations executes a novel re-ordered instruction (``\texttt{spell T$\rightarrow$I$\rightarrow$M$\rightarrow$E}'') by bypassing \texttt{M} to grasp \texttt{T} first, pipelining dual-arm pre-fetches of \texttt{I} and \texttt{E}, and seating \texttt{T-I-M} in order before carrying \texttt{E} toward Slot~4 (Figure~\ref{fig:realworld-self-correction}b).
\end{itemize}

\renewcommand{\floatpagefraction}{0.65}

\section{Related Work}
\label{sec:related}

\paragraph{\normalfont\textbf{Vision-Language-Action (VLA) policies and World Action Models (WAMs).}}
End-to-end robot policies have primarily explored two continuous-control routes. First, VLA models—from discrete-bin RT-2~\citep{zitkovich2023rt2} and OpenVLA~\citep{kim2025openvla} to flow-matching, diffusion, parallel-regression, and MoT policies including $\pi_0$~\citep{black2025pi0}, $\pi_{0.5}$~\citep{black2025pi05}, Gemini Robotics~\citep{geminirobotics2025}, GR00T N1.6~\citep{nvidia2025gr00t}, ABot-M0~\citep{yang2026abotm0}, StarVLA~\citep{ye2026starvla}, Xiaomi-Robotics-0/1~\citep{cai2026xiaomi,team2026xiaomi}, LingBot-VLA~\citep{wu2026pragmatic,wu2026lingbotvla2}, HY-VLA-0.5~\citep{tencent2026hyembodied05,zhang2026hy}, and Qwen-VLA~\citep{wang2026qwenvla}—attach specialized action heads or experts trained on trajectory chunks. Second, World Action Models such as Cosmos~\citep{nvidia2026cosmos3} and DreamZero~\citep{ye2026dreamzero} adapt video diffusion models to jointly denoise future frames and actions. While continuous VLAs execute quickly in-distribution and WAMs model rich visual dynamics, action-head training without autoregressive multimodal co-supervision erodes general VLM reasoning and 2D spatial pointing while hitting a hard OOD ceiling under spatial swaps and task re-specification~\citep{zhou2025liberopro}, whereas video denoising incurs multi-second latency. Operating purely in the native token space of Qwen3.5-9B, \modelname{} matches continuous-VLA control rates (92.0\,ms on RTX~5090D) while substantially outperforming specialized VLAs on LIBERO-Pro and strengthening 16-benchmark VLM grounding.

\paragraph{\normalfont\textbf{Tool-harnessed and code-generating robotic agents.}}
A complementary direction uses frozen or post-trained VLMs as high-level planners inside modular tool harnesses. Frameworks such as ORA~\citep{yang2026ora}, ASPIRE~\citep{lu2026aspire}, Harness VLA~\citep{zhang2026harness}, CaPtain~\citep{fan2026captain}, AgenticRoboRL~\citep{liu2026agenticroborl}, and compositional simulation pipelines~\citep{pikus2026zap} invoke external perception APIs (e.g., SAM~3~\citep{carion2026sam3}, depth projection, grasp detectors), motion-primitive libraries, or code sandboxes. While harnesses simplify initial deployment, external perception failures and fixed skill boundaries cap dexterous contact-rich precision and add multi-second tool latency~\citep{leet2026bitter}. \modelname{} removes all external wrappers, mapping multi-camera RGB views directly to 6-DoF single-arm and 14-DoF bimanual setpoints.

\paragraph{\normalfont\textbf{Native Computer-Use and Robot-Use Agents (CUAs and RUAs).}}
Our work builds on native interface agents pioneered in digital GUIs by Computer-Using Agents~\citep{openai2025cua,anthropic2024computeruse} and multi-turn GUI RL systems such as UI-TARS-2~\citep{wang2025uitars2}. In robotics, zero-shot evaluations of GPT-6 Astra~\citep{openai2026astra,isola2026rua,yang2026astranomy,zhang2026unexpected,sensenova2026astra,chu2026openrua} motivated token-reduction prompting~\citep{si2026fewertokens} and open-weight RL studies. Most closely related to \modelname{}, PEAR~\citep{tang2026pear} trained a 27B reasoning VLM (Qwen3.8-27B) via online simulation RL~\citep{guo2025deepseekr1,yu2025dapo,sheng2025verl} without action heads or harnesses, Neso~\citep{molinx2026neso} studied progress-guided multi-turn advantages, and OpenETA~\citep{chen2026openeta} explored SFT-trained embodied task agents with depth-assisted visual queries. However, omitting embodied continual pre-training and VLM-co-supervised Co-SFT leaves RL-from-base RUAs capped at 74.4\% on LIBERO with a $-52.5$\,pp collapse at low reasoning effort, while SFT-only agents without VLM replay suffer monotonic multimodal forgetting and multi-minute episode latency. \modelname{} establishes the complete foundation-model lifecycle (\texttt{CPT $\rightarrow$ Co-SFT $\rightarrow$ FDPO RL $\rightarrow$ Real-Time Edge Engine}), achieving 99.55\% zero-CoT and 99.15\% Think accuracy at 9B with sub-100\,ms single-GPU latency and scaling cleanly to 27B (16.20\% across 26/54 RoboDojo tasks, 76.85\% VLM).

\begingroup
\setlength{\parskip}{3pt}
\titlespacing*{\paragraph}{0pt}{4.5pt}{0.6em}
\section{Conclusion and Future Outlook}
\label{sec:conclusion}

We have introduced \textbf{\modelname{}}, a full-lifecycle foundation-model paradigm and real-time inference system that scales native, harness-free robot use from continual pre-training to sub-100\,ms physical deployment. Rather than attaching continuous regression heads or external perception-and-skill harnesses, \modelname{} treats end-effector control as a native multimodal language capability acquired across five co-designed components: (1) a closed-loop physical setpoint data engine converting $\sim$500K real-robot trajectories and 7 simulation suites into replay-verified $\Delta\text{EEF}$ dialogues; (2) $\sim$45B-token joint robot--VLM Embodied Continual Pre-Training with Stage-2 kinematic curriculum annealing; (3) 278K-context multi-source and VLM Co-SFT that eliminates 2D spatial forgetting while driving cross-embodiment transfer; (4) KL-regularized multi-turn RL with Frontier-Discounted Policy Optimization (FDPO) unifying sharp binary credit and cycle-immune multi-stage progress shaping; and (5) a single-GPU consumer RTX~5090D inference engine combining hybrid recurrent--KV prefix caching, zero-weight suffix speculation, state-protected mixed precision, and persistent megakernel fusion.

Across single-arm, dual-arm, and out-of-distribution manipulation benchmarks as well as 16 multimodal evaluations, full-lifecycle training consistently strengthens foundation-model grounding while enabling real-time closed-loop execution and autonomous visual self-correction on a single consumer GPU across simulation and physical dual-arm robots. More broadly, our findings show that the apparent tradeoff between native VLM generality and fast reactive motor control is an artifact of incomplete training pipelines: scaling embodied pre-training and post-training internalizes ``System~2'' spatial reasoning directly into ``System~1'' foundation-model weights.

\paragraph{\normalfont\textbf{Limitations and ongoing directions.}}
Ongoing work builds directly on this foundation in two directions: (i) continuing to scale our full-lifecycle native control paradigm to larger foundation backbones, broader real-world multi-embodiment corpora, and wider physical robot deployments; and (ii) extending discrete physical setpoint tokenization to force/tactile feedback and whole-body mobile manipulation.

\vspace{-9pt}
\section*{Acknowledgments}
Our training, evaluation, and edge deployment infrastructure builds upon open-source systems from the community, including \texttt{verl}~\citep{sheng2025verl}, \texttt{vLLM}~\citep{kwon2023vllm}, \texttt{LMCache}~\citep{liu2025lmcache}, \texttt{FlashAttention}~\citep{shah2024flashattention3}, and components of the \texttt{PEAR} simulation rollout and hardware station framework~\citep{tang2026pear}, as well as public robotic datasets from Open X-Embodiment / DROID, Galaxea Open-World, AgiBot World, RoboCOIN, LIBERO, RoboDojo, RoboTwin~2.0, RoboCasa, BridgeData~V2, and CALVIN.

\vspace{-9pt}
\section*{Author Contributions}
\begin{itemize}[leftmargin=1.5em, itemsep=0.5pt, topsep=1pt]
    \item \textbf{Manyuan Zhang} (\emph{Project Lead \& Core Contributor}): Project conception, method design, and full-cycle development across data, infrastructure, training, evaluation, and project presentation.
    \item \textbf{Pingrui Zhang}: Real-world physical robot station setup, on-robot deployment, system integration, and hardware debugging.
    \item \textbf{Jinjia Lin}: Technical discussions.
    \item \textbf{Guanglu Wan, Jie Hu}: Project Advisors.
\end{itemize}
\endgroup
\renewcommand{\floatpagefraction}{0.86}

\clearpage
\bibliographystyle{plainnat}
\bibliography{references}

\clearpage
\appendix
\titleformat*{\paragraph}{\normalfont\bfseries}
\etocdepthtag.toc{appendix}
\begingroup
  \hypersetup{linkcolor=headingink}
  \etocsettagdepth{main}{none}
  \etocsettagdepth{appendix}{subsection}
  \etocsetnexttocdepth{subsection}
  \etocsettocstyle{\section*{Appendix Contents}}{}
  \tableofcontents
\endgroup
\vspace{0.8em}
{\color{slateborder}\hrule height 0.45pt}
\vspace{0.6em}
\begingroup
\setlength{\parskip}{3pt}
\setlength{\intextsep}{5pt}
\titlespacing*{\section}{0pt}{8pt}{4pt}
\titlespacing*{\paragraph}{0pt}{4pt}{0.5em}
\section{Training Hyperparameters and Infrastructure Summary}
\label{app:hyperparams}

Table~\ref{tab:app-hyperparams} summarizes the optimization hyperparameters, sequence packing configurations, precision guards, and parallelism topologies across Stage~1 (Embodied CPT), Stage~2 (Multi-Task + VLM Co-SFT), and Stage~3 (Asynchronous Multi-Turn Agentic RL) for \modelnine{}.

\begin{table*}[!htbp]
    \setlength{\abovecaptionskip}{2pt}
    \setlength{\belowcaptionskip}{1pt}
    \caption{\textbf{Full-lifecycle training hyperparameters for \modelnine{} (Qwen3.5-9B hybrid architecture).}}
    \label{tab:app-hyperparams}
    \centering
    \scriptsize
    \setlength{\tabcolsep}{5.2pt}
    \renewcommand{\arraystretch}{1.04}
    \resizebox{\textwidth}{!}{%
    \begin{tabular}{l l l l}
    \toprule
    \textbf{Hyperparameter / System Setting} & \textbf{Stage 1: Embodied CPT} & \textbf{Stage 2: Multi-Task Co-SFT} & \textbf{Stage 3: Multi-Turn Agentic RL} \\
    \midrule
    Parallelism Topology & FSDP2 + Block-Diagonal Packing & FSDP2 $\times$ 8-way Ulysses SP & Asynchronous Rollout + FSDP2 Learner \\
    Context / Sequence Length & $L_{\text{PT}} = 16\text{K}$ (BFD 98.4\% fill) & $L_{\text{SFT}} \approx 278\text{K}$ (Full Episode) & Up to $64\text{K}$ ($T_{\max}=60\text{--}180$ turns) \\
    Global Batch / Group Size & 1,280 seqs ($\approx 21\text{M}$ tok/step) & 128--256 packed episode bins & 32 prompts $\times$ $G=8$ rollouts $= 256$ eps \\
    Peak Learning Rate ($\eta_{\text{LLM}}$) & $1.5\times 10^{-5}$ (Cosine $\rightarrow 1.5\times 10^{-6}$) & $2.0\times 10^{-5}$ (Cosine, 3\% warmup) & $1.0\times 10^{-6}$ (Constant) \\
    Vision Tower LR Scale ($\eta_{\text{ViT}}/\eta_{\text{LLM}}$) & 0.25 ($3.75\times 10^{-6}$) & 0.25--0.50 & Frozen ViT or $0.1\times$ \\
    Optimizer \& Weight Decay & AdamW ($\beta_1\!=\!0.9, \beta_2\!=\!0.95$, wd $0.1$) & AdamW ($\beta_1\!=\!0.9, \beta_2\!=\!0.95$, wd $0.01$) & AdamW ($\beta_1\!=\!0.9, \beta_2\!=\!0.999$, wd $0.01$) \\
    Modality / Domain Stratification & Deterministic 35\% Robot : 65\% VLM & 7 Robot Suites + 8--16\% VLM Mix & Single- or Multi-Domain Env Pool \\
    Photometric / Geometric Aug & Aspect-preserved 3-tier ViT buckets & Photometric jitter ($p=0.5$), no crop/warp & Live Simulator Domain Randomization \\
    RL Clipping \& KL Penalty & --- & --- & $\epsilon_{-}=0.2, \epsilon_{+}=0.28$, score centering, $\beta_{\text{KL}}=0.01$ \\
    FDPO Credit Hyperparameters & --- & --- & $\gamma = 0.94$, $\beta = 0.5$, floor $0.5\,\sigma_{\text{batch}}$ \\
    Linear-Attention Precision & Recurrent state \& norm in FP32 & Recurrent state \& norm in FP32 & Recurrent state \& prefix cache in FP32 \\
    Sustained Training Throughput & 4,658 tok/s/worker ($0.271$ MFU) & 3,746 tok/s/worker ($+72.9\%$ MFU) & $2.5\times$ speedup via adaptive horizon \\
    \bottomrule
    \end{tabular}%
    }
\end{table*}

\paragraph{\normalfont\textbf{Long-context distributed training optimizations.}}
\label{sec:train-infra}
Training full-episode multi-camera SFT sequences up to $L_{\text{SFT}} \approx 278\text{K}$ tokens (8-way Ulysses sequence parallelism $\times$ FSDP2) initially incurred low compute utilization ($\text{mean MFU} = 0.157$) and $19.4\%$ straggler idle time due to mixed image resolutions and variable episode lengths. We incorporate four lossless infrastructure optimizations across CPT and Co-SFT: (i) \emph{device-resident multimodal sequence-parallel broadcast}, avoiding host-memory pixel copies during intra-node sequence distribution; (ii) \emph{quadratic-cost vision sharding}, balancing mixed-resolution camera frames across sequence-parallel ranks by attention cost rather than raw image count; (iii) \emph{exact visual token length pre-computation with Longest-Processing-Time (LPT) bin packing}, reducing cross-worker straggler waste from $19.37\%$ to $0.13\%$; and (iv) \emph{lock-free byte-offset episode indexing and selective gradient synchronization}, cutting host-RAM usage by $70\text{--}100$\,GiB per node while eliminating redundant gradient reductions during micro-batch accumulation. Together, these optimizations raise 278K-context SFT throughput by $62.8\%$ ($2,300 \rightarrow 3,746$\,tok/s/worker) and mean MFU by $72.9\%$ ($0.157 \rightarrow 0.271$), while sustaining $4,658$\,tok/s/worker during 16K-packed continual pre-training.

\section{Unified CUA-Style Robot Interaction Prompt and Schema}
\label{app:prompt}

To ensure seamless transfer across single-arm Franka (LIBERO, DROID), bimanual ARX, AgileX, YAM, Galaxea, and AgiBot platforms (RoboDojo, RoboTwin 2.0, physical stations), and general VLM tasks, \modelname{} uses a single self-contained multi-turn prompt template with zero embodiment-specific architectural heads:

\begin{tcolorbox}[colback=white, colframe=black!18, colbacktitle=tblgroup, coltitle=black!88, boxrule=0.55pt, arc=3pt, left=6pt, right=6pt, top=3pt, bottom=3pt, title={\footnotesize\sffamily\bfseries Canonical System \& Multi-Turn Interaction Template (\modelname{})}]
\scriptsize\ttfamily
[SYSTEM]\\
You are controlling a robot in an interactive environment. At each step you observe the robot's current measured physical quantities and camera images, and output the next relative setpoint changes as a single ```json ... ``` block.\\
ENVIRONMENT:\\
- Robot parts: left\_arm (6-DoF pose in right-handed base frame: +x forward, +y left, +z up; units: cm, rad), left\_gripper (width in cm: + open, - close), right\_arm, right\_gripper.\\
- Cameras: [head] global tabletop view; [left\_wrist] ego-centric left gripper view; [right\_wrist] ego-centric right gripper view.\\
- Task: Use the set square to push the three blocks into a straight, aligned row, then release and reset.\\[3pt]
[USER Turn t]\\
Measured state: \{"left\_arm": \{"x": 18.4, "y": 21.0, "z": 14.2, "roll": 3.14, "pitch": 0.02, "yaw": -0.05\}, "left\_gripper": \{"width": 8.8\}, "right\_arm": \{"x": 24.6, "y": -15.8, "z": 9.1, "roll": -3.12, "pitch": 0.04, "yaw": 1.56\}, "right\_gripper": \{"width": 8.8\}\}\\
Images: <image:head\_t> <image:left\_wrist\_t> <image:right\_wrist\_t>\\[3pt]
[ASSISTANT Turn t (Reasoning Think Mode / Fast Non-Think Mode)]\\
<think> \{optional spatial CoT in Think mode; empty \textbackslash n\textbackslash n in 0-CoT Non-Think mode\} </think>\\
```json\\
\{"left\_arm": \{"x": 0, "y": 0, "z": 0, "roll": 0, "pitch": 0, "yaw": 0\}, "left\_gripper": \{"width": 0\}, "right\_arm": \{"x": 0.4, "y": 1.2, "z": -6.7, "roll": 0, "pitch": 0, "yaw": 0\}, "right\_gripper": \{"width": -8.8\}\}\\
```
\end{tcolorbox}

On edge RTX~5090D deployment in \texttt{Non-Think} mode (\S\ref{sec:5090d}), the inference engine deterministically prefills up to the first coordinate colon (\texttt{<think>\textbackslash n\textbackslash n</think>\textbackslash n```json\textbackslash n\{"left\_arm": \{"x":}) without trailing whitespace, preserving exact BPE tokenization for negative numbers \texttt{(471, ' -')} while guaranteeing $100.0\%$ valid JSON parse rate.

\section{Representative Co-Training Examples}
\label{app:task-gallery}

Figure~\ref{fig:appendix-samples} illustrates concrete prompt--response pairs across all six robotic and multimodal co-training categories summarized in Figure~\ref{fig:vlm-cotrain}, drawn from public datasets spanning robot manipulation (BridgeData~V2~\citep{walke2023bridgev2} and LIBERO~\citep{liu2023libero}), egocentric and robotic embodied reasoning (EgoPlan-IT / EPIC-KITCHENS and RoboVQA), pixel-level 2D pointing and referring grounding (PixMo-Points and RefCOCOg / MS-COCO), 3D spatial depth (OpenSpatial), chart reading (ChartQA), and pure-text instruction anchors. All normalized 2D points (\texttt{point\_2d}) and bounding boxes (\texttt{<bbox>}) share the same $[0, 1000]$ coordinate convention across CPT and Co-SFT.

\begin{figure*}[p]
    \vspace*{-8pt}
    \setlength{\abovecaptionskip}{4pt}
    \centering
    \includegraphics[width=\textwidth]{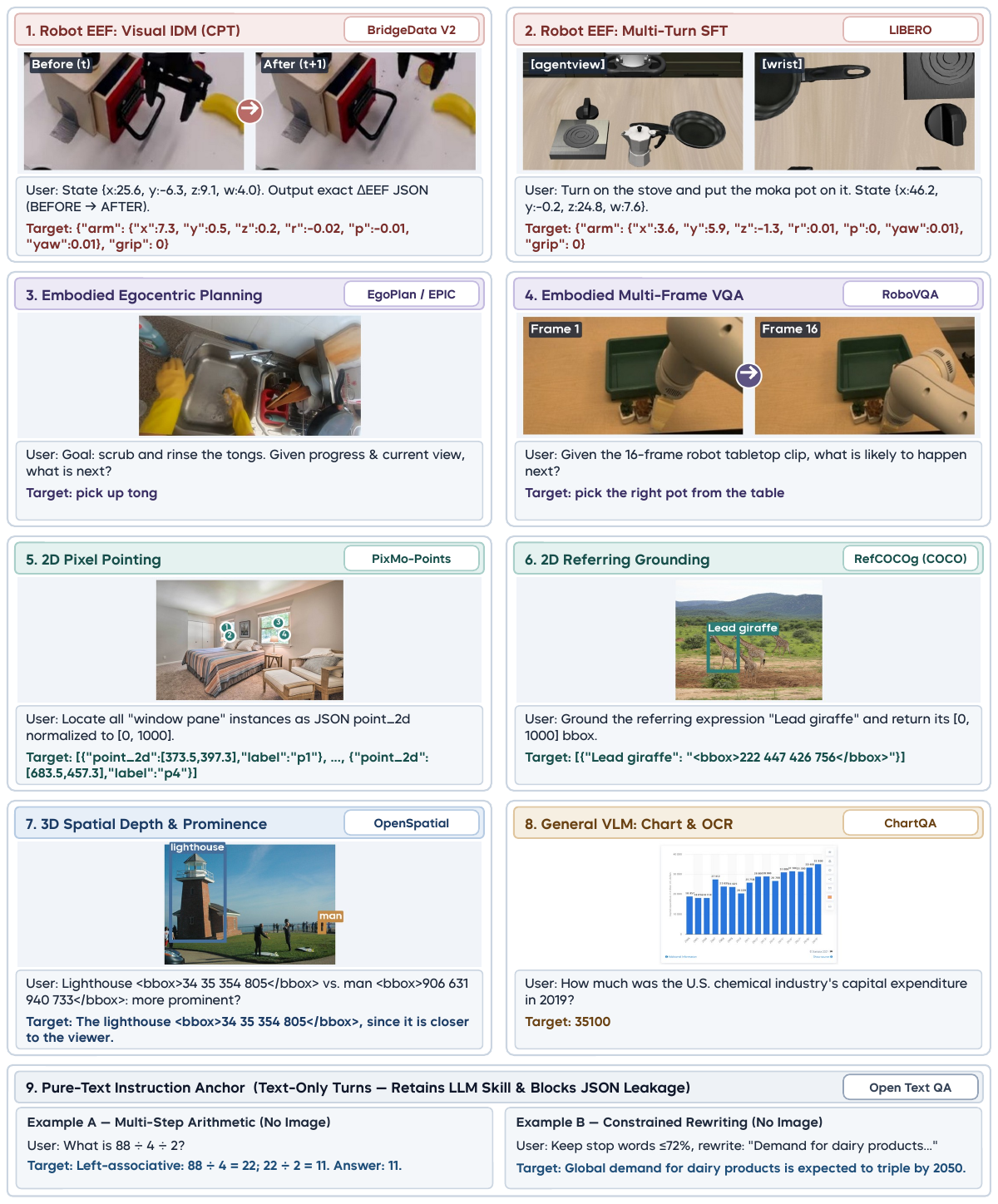}
    \caption{\textbf{Representative training samples across all six robotic and VLM co-training categories.} \textbf{(1--2)} Robot EEF visual IDM (BridgeData~V2) and multi-camera control (LIBERO). \textbf{(3--4)} Embodied egocentric planning (EgoPlan-IT) and multi-frame manipulation VQA (RoboVQA). \textbf{(5--6)} Normalized $[0, 1000]$ 2D pointing (PixMo-Points) and referring grounding (RefCOCOg). \textbf{(7--9)} 3D relative depth (OpenSpatial), chart reasoning (ChartQA), and pure-text anchors.}
    \label{fig:appendix-samples}
\end{figure*}

\section{Multi-Turn Short-CoT vs.\ Long-CoT Trajectory Gallery}
\label{app:cot-gallery}

Figure~\ref{fig:appendix-cot} expands the single-turn comparison in \S\ref{sec:exp-think} into multi-turn visual trajectories across representative benchmarks (LIBERO-Object, LIBERO-Goal, dual-arm RoboTwin~2.0, and real-robot BridgeData~V2). Panels~(a)--(b) contrast Verbose Visual Long CoT ($\sim\!70$ tokens/turn, dominating token-level supervision with qualitative descriptions and zero metric step sizes) against our deterministic Compact Kinematic Short CoT ($\sim\!22$ tokens/turn, grounding every turn in task phase, quantitative 3D $\Delta\text{EEF}$ displacement, orientation adjustments, and gripper transitions) on identical episodes. Panels~(c)--(d) illustrate how the same compact kinematic CoT schema extends to 14-DoF dual-arm coordination and physical WidowX manipulation.

\begin{figure*}[p]
    \vspace*{-8pt}
    \setlength{\abovecaptionskip}{4pt}
    \centering
    \includegraphics[width=\textwidth]{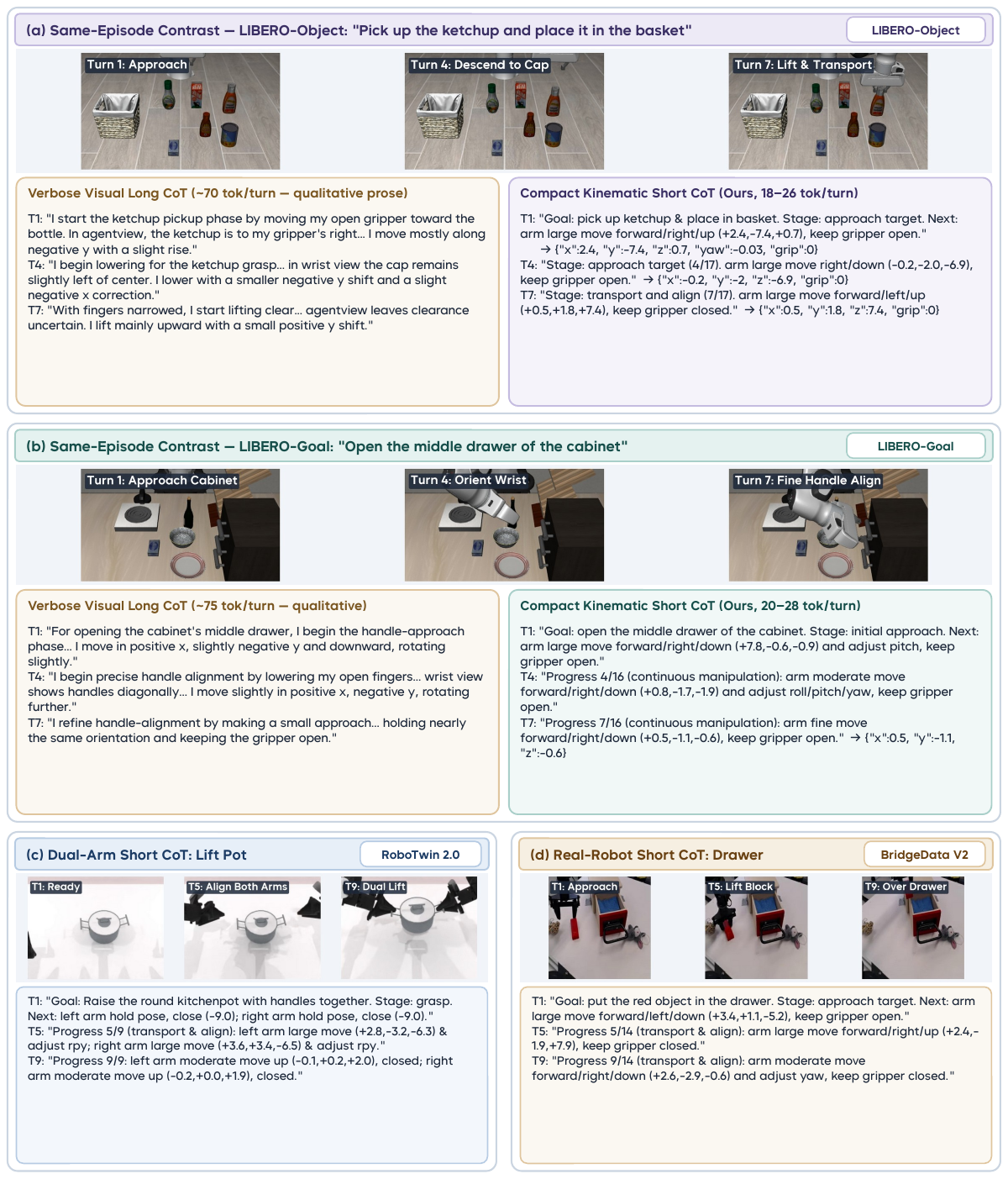}
    \caption{\textbf{Multi-turn comparison of Verbose Visual Long CoT vs.\ Compact Kinematic Short CoT.} \textbf{(a--b)} On identical LIBERO-Object and LIBERO-Goal episodes, verbose visual prose repeats qualitative descriptions without metric magnitudes, whereas compact kinematic CoT anchors phase, metric $\Delta\text{EEF}$ displacement, and orientation in $18\text{--}28$ tokens. \textbf{(c--d)} Identical compact schema on 14-DoF dual-arm RoboTwin~2.0 and real-robot BridgeData~V2.}
    \label{fig:appendix-cot}
\end{figure*}

\FloatBarrier
\endgroup
\begingroup
\setlength{\parskip}{4pt}
\setlength{\intextsep}{6pt}
\titlespacing*{\paragraph}{0pt}{5pt}{0.6em}
\everydisplay{\abovedisplayskip=5pt\belowdisplayskip=5pt\abovedisplayshortskip=3pt\belowdisplayshortskip=3pt}
\section{Theoretical Properties and Implementation Details of FDPO}
\label{app:fdpo-proof}

We summarize the mathematical properties and exact implementation settings of FDPO (\S\ref{sec:rl-fdpo}), comparing it against binary GRPO/DAPO and undiscounted progress-guided RL~\citep{molinx2026neso} in Table~\ref{tab:app-fdpo-compare}.

\paragraph{\normalfont\textbf{Proposition 1 (Strict Oscillation Immunity under $\gamma < 1$).}}
Suppose an episode starts at $p_0 \in [0,1]$ and executes any cyclic trajectory segment $(t_1, \dots, t_k)$ that drops a grasped object ($p$ decreases from $m$ to $p' < m$) and subsequently re-grasps it back to $p \le m$. Under naive discounted $\Delta p$ shaping $\tilde{r}_t = \beta(p_{t+1}-p_t)$, dropping at $t_1$ and re-grasping at $t_1+1$ contributes $(\gamma - 1)\beta(m - p') < 0$ from $t_1$, \emph{but} from turn $t_1+1$ onward the drop is in the past and the policy receives a spurious positive return $+\beta(m - p') > 0$, incentivizing endless drop--regrasp loops. Under Frontier-Gated Discounted Credit Assignment (Eq.~\ref{eq:fdpo-return}), the monotone frontier $m_t = \max_{0 \le s \le t} p_s$ satisfies $m_{t+1} - m_t = 0$ throughout recovery until $p$ strictly exceeds $m$, while the drop turn $t_1$ incurs immediate negative reward $\beta(p' - m) < 0$. Consequently, any cyclic oscillation has non-positive return from \emph{every} intermediate turn ($G_{i,t}^{\text{cycle}} \le 0$), and cumulative positive shaping across the entire episode is bounded by
\begin{equation}
    \sum_{t=0}^{T_i-1} \beta(m_{i,t+1} - m_{i,t}) = \beta(m_{i,T_i} - p_{i,0}) \le \beta.
\end{equation}

\paragraph{\normalfont\textbf{Proposition 2 (Exact Binary Sharpness and Failed-Rollout Prefix Preservation).}}
On any binary task where $p_{i,t} = 0$ for $t < T_i$ and $p_{i,T_i} = z_i \in \{0, 1\}$, we have $m_{i,T_i} - m_{i,T_i-1} = z_i$ and $r_{i,t} = 0$ for all $t < T_i - 1$. Thus Eq.~\eqref{eq:fdpo-return} reduces identically to $G_{i,t} = (1+\beta)\gamma^{T_i - 1 - t} z_i$: successful turns near grasping/placement receive sharp exponential credit ($\gamma^{0} > \gamma^{1} > \dots$), and a concise 12-turn completion achieves a higher trajectory-mean return than a sluggish 48-turn completion without length-penalty tuning. Conversely, on a multi-stage task where an agent completes Stage~1 at turn $t^\star$ ($\Delta m_{t^\star} = 0.5$) and stalls until timeout ($z_i = 0$), turns $t \le t^\star$ receive $G_{i,t} = 0.5\beta\gamma^{t^\star - t} > 0$ while post-$t^\star$ stalled turns receive $G_{i,t} = 0$ (yielding $\hat{A}_{i,t} < 0$ once $\mu_g > 0$).

\paragraph{\normalfont\textbf{Implementation details: variance-floored normalization and adaptive rollout horizon.}}
In Stage~3 experiments with FDPO, we set $\gamma = 0.94$ and $\beta = 0.5$, paired with group size $G = 8$, asymmetric clipping bounds $\epsilon_{-} = 0.2$ and $\epsilon_{+} = 0.28$, off-policy score centering~\citep{marek2026score}, and KL coefficient $\beta_{\text{KL}} = 0.01$. Rollout groups are retained whenever $\text{Var}(z_i + \beta m_{i,T_i}) > 0$. In Eq.~\eqref{eq:tb-norm}, the trajectory-balanced group standard deviation and batch-floored scale are
\begin{equation}
    \sigma_g = \sqrt{\frac{1}{G}\sum_{i=1}^{G} \frac{1}{T_i}\sum_{t=0}^{T_i-1}(G_{i,t} - \mu_g)^2}, \qquad
    \tilde{\sigma}_g = \max(\sigma_g,\; 0.5\,\sigma_{\text{batch}}),
\end{equation}
where $\sigma_{\text{batch}}$ is the standard deviation across active groups in the step, preventing advantage explosion on tiny progress increments. Under Self-Calibrating Adaptive Horizons (SCAH), progress-emitting tasks terminate early if $m_{i,t}$ fails to advance for $K = 24$ consecutive turns ($>2\times$ rollout throughput), whereas pure binary tasks bypass stagnation early stopping and instead update an online horizon cap $T_{\max}^{\text{adapt}} = \max\bigl(36, \lceil 1.5\, Q_{90}(T_{\text{succ}})\rceil\bigr)$ once at least 8 successes have been observed.

\begin{table*}[!htbp]
    \setlength{\abovecaptionskip}{2pt}
    \setlength{\belowcaptionskip}{1pt}
    \caption{\textbf{Structural comparison of multi-turn RL credit-assignment mechanisms for native robot agents.}}
    \label{tab:app-fdpo-compare}
    \centering
    \scriptsize
    \setlength{\tabcolsep}{4.8pt}
    \renewcommand{\arraystretch}{1.08}
    \resizebox{\textwidth}{!}{%
    \begin{tabular}{l c c c}
    \toprule
    \textbf{Property / Failure Mode} & \textbf{Binary GRPO / DAPO} & \textbf{Undiscounted Progress RL} & \textbf{FDPO (Ours, $\gamma\!=\!0.94, \beta\!=\!0.5$)} \\
    \midrule
    All-fail $0\%$ multi-stage groups & Discarded ($40.1\%$ group waste) & Retained via progress $\Delta p$ & Retained ($7.0\%$ waste, $\text{Var}>0$) \\
    Turn-level credit on binary tasks & Flat scalar ($G_{i,0} \equiv G_{i,T-1}$) & Degenerates to flat scalar ($\gamma=1$) & Sharp exponential $(1+\beta)\gamma^{T-1-t}z_i$ \\
    Drop--regrasp oscillation immunity & N/A (terminal only) & Telescoping ($\gamma=1$ only) & Provably $\le 0$ for all $\gamma \in (0, 1]$ \\
    Long stuck failure ($T=60$) vs.\ fast win ($T=10$) & Equal trajectory weight & Biases $\mu_G, \sigma_G$ by $6\times$ (token pool) & Exact $1/G$ trajectory weight (TB-Norm) \\
    Tiny progress noise ($\sigma_g \approx 0.03$) & Filtered out & Amplifies noise by $\sim\!33\times$ & Clamped by batch floor $0.5\,\sigma_{\text{batch}}$ \\
    Long-horizon binary early-stop safety & Full horizon ($1.0\times$ speed) & Truncates long binary tasks if $K$ fixed & Auto-exempts binary + quantile cap (SCAH) \\
    \bottomrule
    \end{tabular}%
    }
\end{table*}
\endgroup

\clearpage
\begingroup
\setlength{\parskip}{3pt}
\setlength{\intextsep}{4pt}
\titlespacing*{\section}{0pt}{4pt}{4pt}
\titlespacing*{\paragraph}{0pt}{4pt}{0.5em}
\section{Evaluation Benchmark Protocols and Split Specifications}
\label{app:eval-protocols}

To ensure transparent, reproducible cross-model comparisons across all manipulation and multimodal suites (\S\ref{sec:exp-setup}), Table~\ref{tab:app-eval-protocols} documents the exact split boundaries, episode counts, per-axis compositions, and sampling horizons used across every benchmark reported in this paper.

\begin{table*}[!htbp]
    \setlength{\abovecaptionskip}{2pt}
    \setlength{\belowcaptionskip}{1pt}
    \caption{\textbf{Exact evaluation splits, episode counts, and protocol specifications across embodied and multimodal suites.}}
    \label{tab:app-eval-protocols}
    \centering
    \scriptsize
    \setlength{\tabcolsep}{4.0pt}
    \renewcommand{\arraystretch}{1.04}
    \begin{tabularx}{\textwidth}{>{\raggedright\arraybackslash}p{2.20cm} >{\raggedright\arraybackslash}p{2.70cm} >{\raggedright\arraybackslash}X >{\raggedright\arraybackslash}p{4.35cm}}
    \toprule
    \textbf{Benchmark} & \textbf{Split \& Budget} & \textbf{Exact Task / Perturbation Breakdown} & \textbf{Protocol \& Cross-Model Scope} \\
    \midrule
    \rowcolor{tblgroup}
    \multicolumn{4}{l}{\textit{\textbf{Single-Arm Manipulation \& Out-of-Distribution Robustness (Franka Panda)}}} \\
    LIBERO-2000 \citep{liu2023libero} & Official 4 suites; $2{,}000$ episodes & 40 tasks $\times$ 50 trials across \texttt{Spatial} (500), \texttt{Object} (500), \texttt{Goal} (500), and \texttt{Long} (500). & $T\!=\!0.2$, $\text{top\_p}\!=\!0.95$; official physics step limits (220/280/300/520 steps); 2 cameras ($512\times 512$). \\
    LIBERO-Plus \citep{fei2026liberoplus} & Balanced stratified 7-axis subset; $1{,}400$ episodes & 200 episodes per perturbation axis across \texttt{background}, \texttt{robot}, \texttt{camera}, \texttt{language}, \texttt{noise}, \texttt{layout}, and \texttt{light}. & Identical 1,400-episode split across all directly evaluated baselines (StarVLA-*, ABot-M0, Xiaomi-Robotics-0, PEAR-27B) and \modelname{}; cited $\pi_{0.5}$ uses Flex-$\pi$'s full official split (Table~\ref{tab:libero-main}). \\
    LIBERO-Pro \citep{zhou2025liberopro} & 4-OOD perturbation subset; $1{,}510$ episodes & 10 episodes/task across four OOD axes matching PEAR: \texttt{language} (400), \texttt{object} (370), \texttt{swap} (380), and \texttt{task} (360); excludes unperturbed \texttt{none} and \texttt{env}. & Official 4-perturbation OOD macro-average; identical split across all evaluated VLAs, PEAR-27B, and \modelname{} ($T\!=\!0.2$, $\text{top\_p}\!=\!0.95$). \\
    CALVIN \citep{mees2022calvin} & In-domain \texttt{task\_D\_D} ($\text{D}\!\rightarrow\!\text{D}$); $100$ chains & 100 five-task sequential evaluation chains (average completed chain length out of 5; 360 physics steps and $T_{\max}\!=\!45$ macro turns per subtask). & Distinct from zero-shot $\text{ABC}\!\rightarrow\!\text{D}$; evaluated uniformly across all CoT-ablation checkpoints (Table~\ref{tab:cot-ablation}). \\
    \midrule
    \rowcolor{tblgroup}
    \multicolumn{4}{l}{\textit{\textbf{14-DoF Dual-Arm Manipulation (Isaac Sim \& SAPIEN)}}} \\
    RoboDojo-2 \citep{chen2026robodojo} & PEAR 2-task split; $328$ total / $109$ unseen & \texttt{Align Blocks} (165 eps) and \texttt{General Pickup} (163 eps) spanning \texttt{layout\_set}\,$\in\!\{0,1,2\}$; 109 episodes belong to held-out \texttt{layout\_set}\,$=\!0$. & Training demonstrations and RL environments sample \texttt{layout\_set}\,$\in\!\{1,2\}$; strictly zero-leakage cross-model comparisons use \texttt{layout\_set}\,$=\!0$ (\texttt{Unseen}, \texttt{7-Task}, \texttt{5-Hard}). \\
    Full RoboDojo \citep{chen2026robodojo} & 54 tasks, \texttt{layout\_set}\,$=\!0$; \texttt{Strat-432} / \texttt{Full-2.1K} & All 54 tasks evaluated strictly on held-out \texttt{layout\_set}\,$=\!0$: \texttt{Strat-432} (8 eps/task, 432 eps) and \texttt{Full-2.1K} ($\sim\!2{,}100$ eps across all unseen scenes). & Reports both overall success rate and active non-zero task count ($>0\%$ out of 54); $T\!=\!0.5$, $\text{top\_p}\!=\!0.95$, 3 cameras ($640\times 480$). \\
    RoboTwin~2.0 \citep{chen2025robotwin2} & 10-task diagnostic \texttt{demo\_clean}; $100$ episodes & 10 eps/task across \texttt{beat\_block\_hammer}, \texttt{blocks\_ranking\_rgb}, \texttt{click\_bell}, \texttt{handover\_block}, \texttt{move\_can\_pot}, \texttt{open\_laptop}, \texttt{pick\_diverse\_bottles}, \texttt{pick\_dual\_bottles}, \texttt{place\_empty\_cup}, \texttt{stack\_blocks\_two}. & Distinct from the full 50-task clean/randomized leaderboard; evaluated uniformly across all compared checkpoints ($T\!=\!0.2$, $T_{\max}\!=\!45$, 3 cameras). \\
    \midrule
    \rowcolor{tblgroup}
    \multicolumn{4}{l}{\textit{\textbf{Multimodal Retention \& 2D Spatial Pointing Audit}}} \\
    16-Bmk VLM Suite & 16 benchmarks; $59{,}214$ instances & 2 General Text (MMLU, CMMLU), 3 General Vision (CV-Bench, CountBenchQA, RefCOCOg), 7 Embodied Spatial/Physical, and 4 2D Pointing/Affordance benchmarks. & Greedy BF16 decoding (\texttt{enable\_thinking=False}, seed 42), 5-shot logprob A/B/C/D on text QA; tracks empty-output and JSON action leakage rates (Tables~\ref{tab:vla-vlm-collapse} and~\ref{tab:vlm-16bmk}). \\
    \bottomrule
    \end{tabularx}
\end{table*}

\paragraph{\normalfont\textbf{Zero-leakage layout partitioning and cross-model parity.}}
Because our RoboDojo Co-SFT demonstrations and RL environments use \texttt{layout\_set}\,$\in\!\{1,2\}$, all strictly zero-leakage cross-model comparisons rely exclusively on held-out \texttt{layout\_set}\,$=\!0$ (\texttt{Unseen} in Tables~\ref{tab:robodojo-rl} and~\ref{tab:cpt-sft-ablation}, plus \texttt{Strat-432}, \texttt{Full-2.1K}, \texttt{7-Task}, and \texttt{5-Hard}), while RoboDojo-2 \texttt{Overall} (328 eps, \texttt{layout\_set}\,$\in\!\{0,1,2\}$) is reported solely for comparability with PEAR. RoboTwin~2.0 (10-task \texttt{demo\_clean}, 100 eps) and CALVIN (\texttt{task\_D\_D}, 100 chains) are evaluated uniformly across compared checkpoints and should not be conflated with the full 50-task RoboTwin~2.0 leaderboard or zero-shot CALVIN $\text{ABC}\!\rightarrow\!\text{D}$; on LIBERO-Plus, all directly evaluated models share the balanced 1,400-episode split ($7 \times 200$), whereas the cited $\pi_{0.5}$ score ($85.7\%$) uses Flex-$\pi$'s full official split weighting.
\endgroup

\end{document}